%% file: main.tex
\documentclass[preprint,review,11pt,times]{elsarticle}
\usepackage[utf8]{inputenc}
\usepackage[T1]{fontenc}
\usepackage{textcomp}
\usepackage{amssymb,amsmath}
\usepackage{booktabs}
\usepackage{graphicx}
\usepackage{lineno}
\usepackage[hidelinks]{hyperref}
\usepackage{float}\usepackage{caption}\usepackage{comment}\usepackage{url}\usepackage{refcount}\usepackage{array}\usepackage{tocloft}\usepackage{pdflscape}\newsavebox{\tblbox}
\newcommand{\apppp}[2]{\ifnum\getpagerefnumber{#1}=\getpagerefnumber{#2}p~\pageref{#1}\else pp~\pageref{#1}, \pageref{#2}\fi}
\journal{Elsevier}
\newpageafter{author}
\biboptions{super,sort&compress}
\makeatletter\def\ps@pprintTitle{\let\@oddhead\@empty\let\@evenhead\@empty\def\@oddfoot{\hfil\thepage\hfil}\let\@evenfoot\@oddfoot}\makeatother

\makeatletter
\renewcommand\section{\@startsection{section}{1}{\z@}%
  {18\p@ \@plus 6\p@ \@minus 3\p@}{9\p@ \@plus 6\p@ \@minus 3\p@}{\large\bfseries\boldmath}}
\renewcommand\subsection{\@startsection{subsection}{2}{\z@}%
  {12\p@ \@plus 6\p@ \@minus 3\p@}{3\p@ \@plus 6\p@ \@minus 3\p@}{\normalfont\normalsize\bfseries\itshape}}
\abstracttitle{\large Abstract}
\makeatother

\begin{document}
\makeatletter
\let\origaddcontentsline\addcontentsline
\def\addcontentsline#1#2#3{}
\makeatother
\begin{frontmatter}

\title{Promptable interactive segmentation for 3D tumour delineation: a systematic benchmark and international multi-reader study}
\author[bonn]{Jaeyoung Cho}
\author[bonn]{Aditya Rastogi PhD}
\author[need]{Jingyu Liu}
\author[bonn]{Martha Foltyn-Dumitru MD}
\author[bonn]{Gianluca Brugnara MD}
\author[need]{Vincent Zhu}
\author[need]{Eric Lin}
\author[asan]{Dongjun Lee MD}
\author[heidelberg]{Matthias A. Fink MD}
\author[geneva]{Ioana Hutuca MD}
\author[catholic]{Suyon Chang MD}
\author[jhu]{Ji Eun Park MD}
\author[vanderbilt]{Harry Marshall MD}
\author[asan]{Yoojin Nam MD}
\author[asan]{Yae Won Park MD}
\author[cologne]{Fabian Bauer MD}
\author[3r]{Amine Korchi MD}
\author[aachen,cioaachen]{Denise Bernhardt MD}
\author[bonnnr,dzne,cdut]{Alexander Radbruch MD}
\author[bonn,thorax]{Kai Schlamp MD}
\author[dkfz]{Klaus H. Maier-Hein PhD}
\author[need]{William R. Polkinghorn MD}
\author[dkfz]{Fabian Isensee PhD}
\author[bonn,dkfz]{Philipp Vollmuth MD\corref{cor1}}
\cortext[cor1]{Corresponding author: Philipp Vollmuth, MD, Division for Computational Radiology \& Clinical AI (CCIBonn.ai), Clinic for Neuroradiology, University Hospital Bonn, Baunscheidtstr.\ 17, 53113 Bonn, Germany; and Division for Medical Image Computing (MIC), German Cancer Research Center (DKFZ), Im Neuenheimer Feld 223, 69120 Heidelberg, Germany. E-mail: philipp.vollmuth@ukbonn.de; p.vollmuth@dkfz-heidelberg.de.}
\affiliation[bonn]{organization={Division for Computational Radiology \& Clinical AI (CCIBonn.ai), Clinic for Neuroradiology, University Hospital Bonn}, city={Bonn}, country={Germany}}
\affiliation[need]{organization={Need Inc}, city={San Francisco, CA}, country={USA}}
\affiliation[asan]{organization={Department of Radiology, University of Ulsan College of Medicine, Asan Medical Center}, city={Seoul}, country={Republic of Korea}}
\affiliation[heidelberg]{organization={Clinic for Diagnostic and Interventional Radiology, University Hospital Heidelberg}, city={Heidelberg}, country={Germany}}
\affiliation[geneva]{organization={Division of Neuroradiology, Geneva University Hospitals}, city={Geneva}, country={Switzerland}}
\affiliation[catholic]{organization={Department of Radiology, Seoul St.\ Mary's Hospital, College of Medicine, The Catholic University of Korea}, city={Seoul}, country={Republic of Korea}}
\affiliation[jhu]{organization={Department of Radiology, Johns Hopkins University}, city={Baltimore, MD}, country={USA}}
\affiliation[vanderbilt]{organization={Department of Radiology and Radiological Sciences, Vanderbilt University Medical Center}, city={Nashville, TN}, country={USA}}
\affiliation[cologne]{organization={Institute for Diagnostic and Interventional Radiology, University Hospital Cologne}, city={Cologne}, country={Germany}}
\affiliation[3r]{organization={Imaging Center Onex, 3R Swiss Imaging Network}, city={Geneva}, country={Switzerland}}
\affiliation[aachen]{organization={Department of Radiation Oncology, University Hospital RWTH Aachen}, city={Aachen}, country={Germany}}
\affiliation[cioaachen]{organization={Center for Integrated Oncology Aachen-Bonn-Cologne-D\"usseldorf (CIO ABCD)}, city={Aachen}, country={Germany}}
\affiliation[bonnnr]{organization={Clinic for Neuroradiology, University Hospital Bonn}, city={Bonn}, country={Germany}}
\affiliation[dzne]{organization={Human Imaging Unit, German Center for Neurodegenerative Diseases (DZNE)}, city={Bonn}, country={Germany}}
\affiliation[cdut]{organization={Center for Data Usability and Translation, University of Bonn}, city={Bonn}, country={Germany}}
\affiliation[thorax]{organization={Diagnostic and Interventional Radiology with Nuclear Medicine, Heidelberg Thoracic Clinic, Heidelberg University}, city={Heidelberg}, country={Germany}}
\affiliation[dkfz]{organization={Division for Medical Image Computing (MIC), German Cancer Research Center (DKFZ)}, city={Heidelberg}, country={Germany}}

\begin{abstract}
\noindent\textbf{Background}\quad Segmentation of tumours on cross-sectional imaging underpins volumetric response assessment, radiotherapy planning, and quantitative imaging research. Although AI-based tumour segmentation has been developed extensively over the past decade, automated algorithms have seen limited clinical adoption owing to their narrow scope and absence of expert control. Here, we systematically benchmark promptable interactive segmentation, an emerging paradigm in which a few expert prompts guide AI-driven 3D delineation, and validate its clinical utility in an international multi-reader study.

\noindent\textbf{Methods}\quad In this multicentre study, we evaluated current interactive segmentation models (SAM2, SAM3, MedSAM2, and nnInteractive) on retrospectively collected CT and MRI examinations of 100 patients from 67 institutions, spanning 10 solid tumour entities (10 patients each). Using expert ground-truth segmentations, we simulated an interactive workflow of an initial and subsequent corrective prompts, and recorded spatial agreement with the ground truth (DICE similarity coefficient, range 0--1) and inference time. The best-performing approach was then validated by 12 radiologists from nine institutions in Europe, Asia, and the USA, who in two rounds on the same 100 cases compared AI-assisted interactive segmentation with manual measurement of the largest tumour diameters.

\noindent\textbf{Findings}\quad After a single prompt, nnInteractive achieved a median DICE of 0\textperiodcentered{}90 (IQR 0\textperiodcentered{}85--0\textperiodcentered{}94), significantly higher than all SAM-based models (0\textperiodcentered{}26--0\textperiodcentered{}66; p\textless0\textperiodcentered{}001 each). With iterative refinement, nnInteractive reached DICE \textgreater0\textperiodcentered{}90 in 92\% of cases, whereas SAM-based models reached this threshold in at most 25\% of cases despite at least 23-fold longer inference per prompt (p\textless0\textperiodcentered{}001). For nnInteractive, median peak DICE was 0\textperiodcentered{}92 or higher in every tumour entity and 0\textperiodcentered{}95 on both CT and MRI. In the multi-reader validation, the 12 radiologists achieved a median DICE of 0\textperiodcentered{}91 (IQR 0\textperiodcentered{}87--0\textperiodcentered{}95) in 15\textperiodcentered{}1 s per case (IQR 7\textperiodcentered{}4--33\textperiodcentered{}6) with a median of one corrective prompt. Across readers, AI-assisted volumes varied less than manual diameters (median per-case coefficient of variation 2\textperiodcentered{}7\% vs 5\textperiodcentered{}2\% on a common length scale), and differences between two readers measuring the same, unchanged tumour met the criterion for progression in 0\textperiodcentered{}5\% of reader pairs with volumetry versus 2\textperiodcentered{}8\% with diameters (difference 2\textperiodcentered{}3 percentage points, 95\% CI 1\textperiodcentered{}3--3\textperiodcentered{}3).

\noindent\textbf{Interpretation}\quad Human-in-the-loop interactive segmentation delivers accurate and reproducible 3D tumour delineation within seconds across tumour entities and imaging modalities, supporting broader evaluation in clinical practice and trials. To facilitate this, we provide an open-source extension of the widely used OHIF web-based DICOM viewer that integrates these capabilities into a unified platform for oncological imaging assessment (\url{https://github.com/CCI-Bonn/OHIF-AI}).

\noindent\textbf{Funding}\quad European Research Council, Else Kr\"oner Fresenius Foundation and BONFOR.

\end{abstract}

\end{frontmatter}


\clearpage
\section*{Research in context}
\noindent\textbf{Evidence before this study}\quad We searched PubMed on Nov 30, 2026, without date or language restrictions, using the terms (``interactive segmentation'' OR ``promptable segmentation'' OR ``segment anything'') AND (``tumour'' OR ``tumor'' OR ``oncology'') AND (``CT'' OR ``MRI'' OR ``3D''). Deterministic AI segmentation algorithms have been developed extensively for individual tumour entities, but their narrow scope and absence of expert control have limited clinical adoption, while manual delineation remains labour-intensive and subject to inter-observer variability. Promptable interactive segmentation has recently emerged as a human-in-the-loop alternative in which a single model generates a volumetric segmentation from a visual prompt and refines it iteratively without task-specific retraining. Several such models have been released in rapid succession (SAM2, SAM3, MedSAM2, nnInteractive), but their performance has been reported only alongside individual model releases, using heterogeneous public datasets and protocols. We identified no study that systematically compared these models for tumour segmentation under standardised conditions, and no multi-reader validation of their real-world clinical utility.

\noindent\textbf{Added value of this study}\quad In a multicentre benchmark of 100 CT and MRI examinations from 67 institutions spanning 10 solid tumour entities, we show that the 3D-native model nnInteractive achieves a median DICE of 0\textperiodcentered{}90 after a single prompt and 0\textperiodcentered{}95 after iterative refinement, reaching DICE \textgreater0\textperiodcentered{}90 in 92\% of cases after a median cumulative inference time of 0\textperiodcentered{}3 s, whereas the 2D slice-based models SAM2, SAM3, and MedSAM2 reached this level in at most 25\% of cases despite at least 23-fold longer inference per prompt. In an international multi-reader validation, 12 radiologists from nine institutions achieved a median DICE of 0\textperiodcentered{}91 in 15\textperiodcentered{}1 s per case with a median of one corrective prompt. Segmentations were highly reproducible across readers (median inter-reader DICE 0\textperiodcentered{}93, per-case volume coefficient of variation 8\textperiodcentered{}2\%), and performance did not differ from the simulation at matched prompt counts. In a second round on the same cases, AI-assisted volumes varied less across readers than manual diameters (median per-case coefficient of variation 2\textperiodcentered{}7\% vs 5\textperiodcentered{}2\% on a common length scale), and differences between two readers measuring the same, unchanged tumour met the criterion for progression in 0\textperiodcentered{}5\% of reader pairs with volumetry versus 2\textperiodcentered{}8\% with diameters. To our knowledge, this is the first standardised benchmark of promptable interactive segmentation in oncology and the first multi-reader validation of its clinical utility, including a direct comparison of volumetric and diametric tumour assessment.

\noindent\textbf{Implications of all the available evidence}\quad Human-in-the-loop interactive segmentation provides accurate, reproducible, and fast 3D tumour delineation across tumour entities and imaging modalities, supporting broader evaluation in clinical practice and trials. To facilitate this, we provide an open-source extension of the widely used OHIF web-based DICOM viewer that integrates these capabilities into a unified platform for oncological imaging assessment.

\clearpage
\section{Introduction}
Segmentation of tumour lesions on cross-sectional imaging is essential in oncology. It underpins volumetric quantification and response assessment, capturing disease burden more precisely than conventional uni- or bidimensional criteria such as RECIST or RANO,\cite{eisenhauer2009recist,wen2023rano2,grootlipman2026artimes,hayes2016ejrad,xiao2015oncollett} and is required for radiotherapy planning and quantitative research. Manual delineation, however, remains labour-intensive, time-consuming, and subject to substantial inter-observer variability. Deterministic AI segmentation algorithms have been developed and evaluated extensively across many tumour entities,\cite{isensee2021nnunet,wasserthal2023totalsegmentator,deverdier2024brats,kickingereder2019,villanuevameyer2024airano1,bakas2024airano2,garrucho2026mamamia,bilic2023lits} yet remain narrow in scope, typically trained for a single disease setting or imaging protocol, and offer no mechanism for expert guidance or correction when predictions are inaccurate. Such technology-centric tools, which deliver a fixed output rather than supporting and integrating the radiologist's judgement, have largely remained confined to research settings, exemplifying the translational gap in medical AI.\cite{kelly2019bmcmed,sokol2025}

Promptable interactive segmentation has recently emerged as a new paradigm that offers a human-in-the-loop alternative: a single model generates a volumetric segmentation from a visual prompt such as a point, bounding box, or scribble, and the expert refines it iteratively without task-specific retraining. The Segment Anything Model (SAM) established this paradigm for natural images,\cite{kirillov2023sam} and subsequent models have extended it in two directions: general-purpose successors such as SAM2 and SAM3,\cite{ravi2024sam2,carion2025sam3} and medical adaptations such as MedSAM and MedSAM2, fine-tuned on large annotated medical imaging datasets.\cite{ma2024medsam,ma2025medsam2} Evaluations of SAM on medical images have shown strong dependence on prompt type and task.\cite{mazurowski2023sam,huang2024sam} All SAM-based models, moreover, segment individual 2D slices and propagate masks across the volume rather than modelling it natively in 3D. nnInteractive was recently developed specifically for 3D medical images, operating directly on volumetric data.\cite{isensee2025nninteractive} Despite this rapid progress, performance has been reported only alongside individual model releases, typically on public datasets in which overlap with training data cannot be excluded, and no study has compared these models under standardised conditions or validated their use in a clinical setting with radiologists.

Here, we present a systematic benchmark of promptable interactive segmentation for 3D tumour delineation in oncology, followed by an international multi-reader validation of the best-performing approach. Using a standardised simulation framework based on expert ground-truth segmentations, we evaluated state-of-the-art models on a multicentre cohort of 100 CT and MRI examinations from 67 institutions spanning 10 tumour entities, quantifying accuracy and interaction efficiency across prompting and refinement strategies. To evaluate accuracy, efficiency, and reproducibility under realistic reading conditions, 12 radiologists from nine institutions segmented all cases on a purpose-built online platform and, in a second round, manually measured the largest tumour diameters for direct comparison with AI-assisted volumes. Finally, to facilitate clinical translation, we provide OHIF-AI, an open-source extension of the widely used OHIF web-based DICOM viewer that integrates these capabilities into a unified platform for oncological imaging assessment (\url{https://github.com/CCI-Bonn/OHIF-AI}).

\clearpage
\section{Methods}
\subsection*{Study design and participants}

\begin{figure}[H]
\centering
\includegraphics[width=\textwidth]{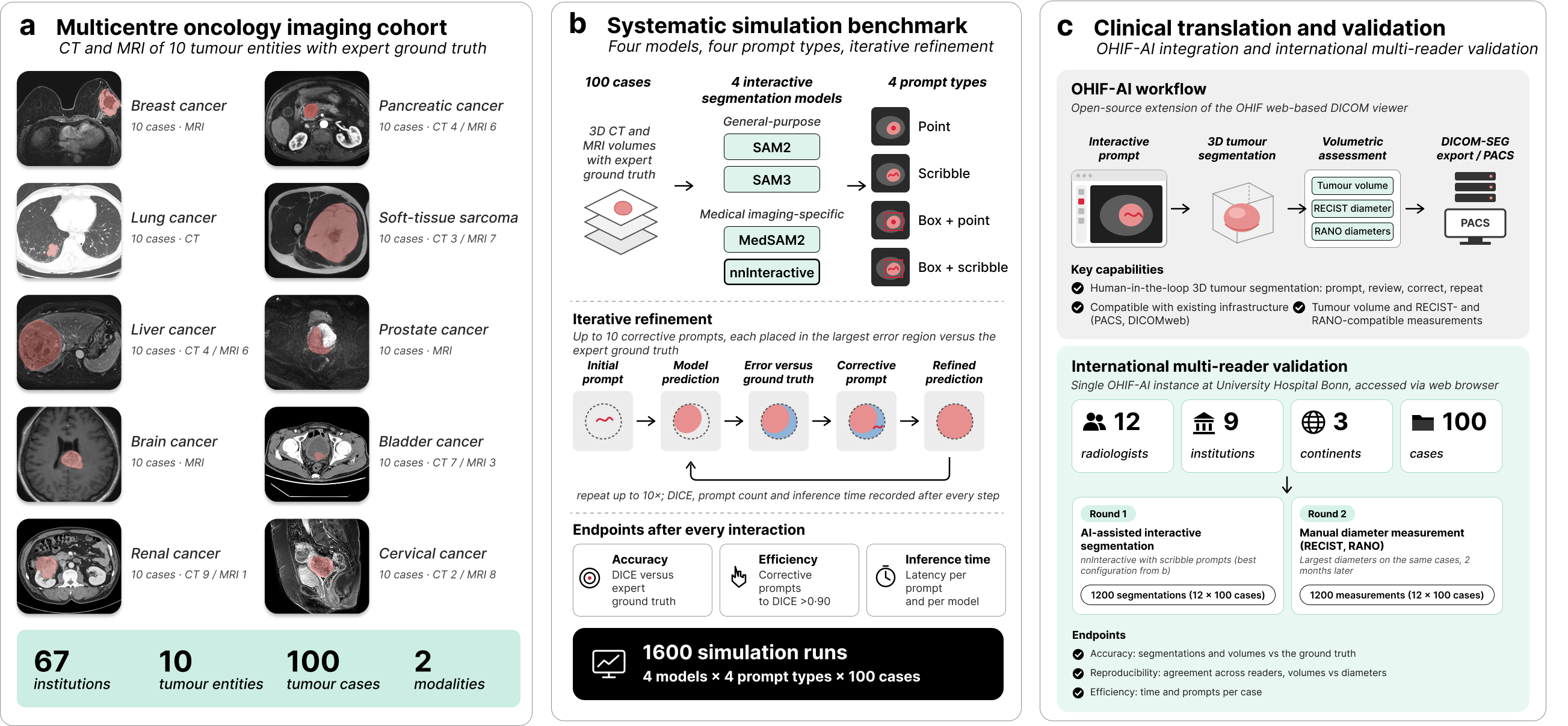}
\caption{Study design of the multicentre benchmark and international multi-reader validation of promptable interactive segmentation}\label{fig:1}
\par\smallskip\begin{minipage}{\linewidth}\normalsize (a) 100 oncological CT and MRI examinations from 67 institutions with expert ground-truth segmentations. (b) Standardised simulation benchmark of four models (SAM2, SAM3, MedSAM2, nnInteractive) and four prompt types with an initial prompt followed by up to 10 corrective prompts, each placed in the largest error region versus the ground truth. (c) The best-performing configuration was embedded in OHIF-AI, an open-source extension of the OHIF web-based DICOM viewer, and validated by 12 radiologists from nine institutions, who in two rounds on the same 100 cases compared AI-assisted segmentation with manual measurement of the largest tumour diameters.\end{minipage}
\end{figure}

In this multicentre benchmarking study, we analysed 100 retrospectively collected oncological CT and MRI examinations (100 patients), comprising 10 consecutive cases from each of 10 solid tumour entities, originating from 67 institutions in South Korea (\textbf{Figure~\ref{fig:1}, appendix p~\pageref{stab:cohort}}). The data were provided by Need Inc (San Francisco, CA, USA) and fully anonymised before transfer to University Hospital Bonn under a formal data-sharing agreement, and all patients had provided informed consent for the use of their anonymised health information for research purposes. The study was approved by the Ethics Committee of the Medical Faculty of the University of Bonn (reference 2026-548-BO). The cohort was imaged on CT (n=39) and MRI (n=61) and comprised breast cancer, lung cancer, liver cancer, renal cancer, pancreatic cancer, soft-tissue sarcoma, prostate cancer, bladder cancer, cervical cancer, and brain cancer. Median patient age was 61 years (IQR 53--68; range 28--83). Imaging parameters reflected real-world heterogeneity: slice thickness ranged from 1 to 5 mm (median 3 mm), acquisitions were predominantly axial (86/100, 86\%) with coronal (11/100, 11\%) and sagittal (3/100, 3\%) orientations, and 65/100 (65\%) examinations were contrast-enhanced. Median tumour volume was 15\textperiodcentered{}2 cm$^3$ (IQR 3\textperiodcentered{}4--73\textperiodcentered{}1; range 0\textperiodcentered{}3--3090 cm$^3$).

\subsection*{Procedures}

Ground-truth tumour segmentations were created by a board-certified radiologist with 15 years of experience (PV) using semi-automatic active-contour segmentation with manual refinement in ITK-SNAP,\cite{yushkevich2006itksnap} and were reviewed and, where necessary, corrected by a second board-certified radiologist with 20 years of experience (KS) in a consensus discussion. These consensus segmentations served as the ground truth for all experiments.

We benchmarked four promptable interactive segmentation models: two general-purpose vision foundation models (SAM2 and SAM3),\cite{ravi2024sam2,carion2025sam3} a medical adaptation of SAM2 fine-tuned on large annotated medical imaging datasets (MedSAM2),\cite{ma2025medsam2} and nnInteractive, a purpose-built 3D model that operates directly on volumetric data.\cite{isensee2025nninteractive} We restricted the benchmark to models that accept interactive prompts on both CT and MRI, because 61 of the 100 examinations were MRI. The 3D interactive models SegVol and VISTA3D were therefore not included, as both were developed for CT.\cite{du2024segvol,he2025vista3d} SAM-based models segment individual 2D slices in the acquisition orientation and propagate masks to adjacent slices, whereas nnInteractive segments the volume natively. Detailed model descriptions and the rationale for excluding CT-only 3D models are given in the appendix (\textbf{p~\pageref{supp:models}}).

To enable standardised and reproducible comparison, we developed a simulation framework that emulates an interactive segmentation workflow using the expert ground-truth segmentations. Each case was initialised with a single prompt derived from the ground truth: a point at the tumour centre of mass, a bounding box around the tumour on the slice with its largest cross-section, or a scribble through the centre point along the lesion's principal axis. Up to 10 corrective interactions followed. At each round, the current prediction was compared with the ground truth, the dominant error type (under-segmentation or over-segmentation) was identified, and a positive or negative corrective prompt (point or scribble) was placed within the error region at the location farthest from all previously placed prompts; the model was then re-run and DICE recomputed. The simulation was terminated when DICE exceeded 0\textperiodcentered{}95, a level above the agreement between radiologists (median inter-reader DICE 0\textperiodcentered{}93), beyond which corrective prompts cannot be placed reliably; the last value was carried forward. Four configurations per model (point, scribble, bounding box plus point, bounding box plus scribble) yielded 16 model--configuration combinations. Details of prompt generation, scribble simulation, and model-specific inference are given in the appendix (\textbf{p~\pageref{supp:simulation}}).

To facilitate transparent benchmarking and clinical translation, we integrated all four models into OHIF-AI (\url{https://github.com/CCI-Bonn/OHIF-AI}), our open-source extension of the Open Health Imaging Foundation (OHIF) web-based DICOM viewer.\cite{ziegler2020ohif} OHIF-AI combines the OHIF viewer, an Orthanc PACS, and a MONAI Label inference backend\cite{cardoso2022monai,diazpinto2024monailabel} in a containerised deployment, supports point, bounding-box, scribble, and lasso prompts on any slice orientation with iterative refinement, automatically derives RECIST- and RANO-compatible uni- and biperpendicular diameters from the segmentation mask alongside the tumour volume, and exports segmentations as DICOM-SEG (\textbf{appendix p~\pageref{supp:ohif}}).

To validate the best-performing approach identified in the simulation study, 12 radiology experts (MF-D, GB, DL, MAF, IH, SC, JEP, HM, YN, YWP, FB, AK) independently segmented all 100 cases using the nnInteractive scribble interaction mode. The platform was hosted on a server with a single NVIDIA H200 GPU at University Hospital Bonn and accessed by the radiologists through a web browser from their own workstations and network connections at their respective institutions. The radiologists received a brief introduction to the platform but no further training. To ensure that all radiologists segmented the same target, the target lesion was indicated to each radiologist before segmentation. The radiologists were instructed to refine each segmentation until they judged it as accurate, with no limit on corrective prompts. All segmentations were performed in OHIF-AI, which was developed to record all user interactions including prompts, timing (start, interaction, and completion timestamps), and segmentation state at each step. In a second round, performed 2 months after the first with re-coded case identifiers and a different case order, the 12 radiologists measured the largest diameters of each primary tumour on the same 100 cases in OHIF-AI. The target lesion was indicated as in the first round, and the radiologists placed a bidimensional measurement, consisting of the largest long axis and its perpendicular short axis, with the viewer's electronic calipers; if several measurements were saved for a case, the most recent was used. Manual diameters were compared with the tumour volume and with the diameters that OHIF-AI derives automatically from each reader's own segmentation of the first round.

\subsection*{Outcomes}

The primary outcome was the DICE similarity coefficient between the predicted and the expert ground-truth segmentation, defined as twice the intersection volume divided by the sum of both volumes (range 0--1), recorded after the initial prompt and after each corrective interaction. We report median DICE with IQR at each step, the fraction of cases reaching DICE \textgreater0\textperiodcentered{}90 (additional thresholds in \textbf{appendix p~\pageref{stab:performance}}), and peak DICE per case, defined as the maximum DICE across the initial prompt and all corrective interactions up to termination. Because it is selected with knowledge of the ground truth, peak DICE represents the upper bound of achievable accuracy. Secondary outcomes were sensitivity, precision, and per-interaction inference time, chosen in line with current recommendations for segmentation validation.\cite{maierhein2024metrics} Outcomes of the multi-reader validation were final DICE, number of corrective prompts, session time per case, and reproducibility of segmented tumour volumes across readers.

\subsection*{Statistical analysis}

Statistical analysis was performed with R version 4.6.0 (R Foundation for Statistical Computing, Vienna, Austria) by JC and PV. Segmentation performance was summarised as median (IQR) across the 100 cases. Models were compared with two-sided Wilcoxon signed-rank tests on paired per-case DICE values, with p values adjusted for multiple comparisons by the Benjamini--Hochberg procedure. CT and MRI were compared with the two-sided Mann--Whitney U test on per-case peak DICE, the association between tumour volume and DICE was assessed with Spearman rank correlation, differences across tumour entities were tested with the Kruskal--Wallis test, and inference time was compared between models with the paired Wilcoxon signed-rank test on per-case median inference times. Subgroup analyses by imaging modality, tumour volume, and tumour entity were exploratory. Analyses restricted to one configuration per model used each model's best-performing prompt configuration, defined as the highest median peak DICE (\textbf{appendix p~\pageref{stab:performance}}), with ties resolved by the fraction of cases reaching DICE \textgreater0\textperiodcentered{}90. For the multi-reader validation, reproducibility of segmented tumour volumes across readers was quantified with the intraclass correlation coefficient (ICC{[}2,1{]}; two-way random effects, absolute agreement, single measures) on log-transformed volumes, the per-case coefficient of variation of volume across readers, and the relative volume error versus the ground truth. Agreement between radiologists was quantified as the DICE between the final segmentations of each of the 66 possible pairs of radiologists ($12\times11/2$) in every case, summarised as the per-case median and compared with the per-case median DICE versus the ground truth by the paired Wilcoxon signed-rank test, and the variance of DICE versus the ground truth was decomposed into between-case, between-reader, and residual components. Human performance was compared with the corresponding simulation arm with the paired Wilcoxon signed-rank test at two points: after the initial prompt, and after the final interaction, using for each reader and case the simulation state after the same number of prompts that the reader had used. In the second round, inter-reader reproducibility was quantified as the per-case coefficient of variation and as the ratio of between-reader standard deviations on the log scale, with volumes expressed as equivalent-sphere diameters to place both measurements on a common length scale; 95\% CIs were obtained by a two-way (case $\times$ reader) cluster bootstrap. Volumes were derived from diameters with a sphere model for the RECIST long axis and an ellipsoid model for the RANO biperpendicular diameters. To estimate the effect on response classification, the measurements of each ordered pair of readers on the same tumour were compared as if they were consecutive assessments of an unchanged tumour, and the proportion of comparisons meeting the RECIST 1.1 or RANO threshold for progression, or its volumetric equivalent, was computed. P values less than 0\textperiodcentered{}05 were considered statistically significant.

\subsection*{Role of the funding source}

The funders of this study had no role in the study design, data collection, data analysis, data interpretation, or manuscript writing.

\clearpage
\section{Results}
\setlength{\parskip}{0.6\baselineskip}
The study design, comprising the simulation benchmark and the multi-reader validation, is summarised in \textbf{Figure~\ref{fig:1}}. After the initial prompt, nnInteractive yielded significantly higher segmentation performance than all SAM-based models across all prompt types (all FDR-corrected p\textless0\textperiodcentered{}001; \textbf{appendix p~\pageref{stab:performance}}, \textbf{Figure~\ref{fig:2}a}). nnInteractive achieved the highest initial DICE with bounding-box initialisation (median 0\textperiodcentered{}90, IQR 0\textperiodcentered{}85--0\textperiodcentered{}94), compared with 0\textperiodcentered{}66 (0\textperiodcentered{}43--0\textperiodcentered{}76) for MedSAM2, 0\textperiodcentered{}50 (0\textperiodcentered{}20--0\textperiodcentered{}73) for SAM3, and 0\textperiodcentered{}26 (0\textperiodcentered{}09--0\textperiodcentered{}65) for SAM2. Under iterative refinement, all four nnInteractive configurations converged to a median DICE of 0\textperiodcentered{}94--0\textperiodcentered{}95 after 10 corrective interactions, so that the initial advantage of bounding-box prompts disappeared, and the scribble configuration reached the highest peak performance (0\textperiodcentered{}95, IQR 0\textperiodcentered{}93--0\textperiodcentered{}96; \textbf{appendix p~\pageref{stab:performance}}). SAM-based models showed heterogeneous, frequently non-monotonic refinement trajectories, with DICE oscillating or declining after corrective prompts; the best SAM-based configuration (SAM3, bounding box plus point) reached a median DICE of 0\textperiodcentered{}75 (0\textperiodcentered{}58--0\textperiodcentered{}86) after 10 interactions, and MedSAM2 (bounding box plus point) declined from 0\textperiodcentered{}66 (0\textperiodcentered{}43--0\textperiodcentered{}76) after the initial prompt to 0\textperiodcentered{}60 (0\textperiodcentered{}32--0\textperiodcentered{}83) after five interactions, recovering only to 0\textperiodcentered{}69 (0\textperiodcentered{}45--0\textperiodcentered{}85) after 10. nnInteractive (scribble) reached a peak DICE \textgreater0\textperiodcentered{}90 in 92 (92\%) of 100 cases, including 44 (44\%) from the initial prompt alone and 82 (82\%) by interaction 5, whereas SAM-based models reached this level in at most 25 (25\%) of 100 cases (SAM3, bounding box plus point; \textbf{appendix \apppp{stab:performance}{stab:efficiency}}).

Sensitivity--precision analysis showed distinct error profiles (\textbf{appendix pp~\pageref{stab:sensprec}, \pageref{sfig:1}--\pageref{sfig:2}}). SAM2 oversegmented at the initial prompt, with high sensitivity (median 0\textperiodcentered{}90, IQR 0\textperiodcentered{}78--0\textperiodcentered{}96) but low precision (0\textperiodcentered{}16, 0\textperiodcentered{}05--0\textperiodcentered{}52); after 10 corrective interactions, precision improved to 0\textperiodcentered{}73 (0\textperiodcentered{}53--0\textperiodcentered{}83) while sensitivity fell to 0\textperiodcentered{}75 (0\textperiodcentered{}60--0\textperiodcentered{}85). SAM3 followed the same pattern, from a sensitivity of 0\textperiodcentered{}89 (0\textperiodcentered{}78--0\textperiodcentered{}96) and precision of 0\textperiodcentered{}34 (0\textperiodcentered{}11--0\textperiodcentered{}68) at the initial prompt to 0\textperiodcentered{}82 (0\textperiodcentered{}72--0\textperiodcentered{}91) and 0\textperiodcentered{}75 (0\textperiodcentered{}47--0\textperiodcentered{}86) after 10 interactions. MedSAM2 undersegmented, with a sensitivity of 0\textperiodcentered{}67 (0\textperiodcentered{}55--0\textperiodcentered{}82) and precision of 0\textperiodcentered{}81 (0\textperiodcentered{}36--0\textperiodcentered{}92) at the initial prompt and only modest gains from correction (0\textperiodcentered{}75 {[}0\textperiodcentered{}44--0\textperiodcentered{}84{]} and 0\textperiodcentered{}80 {[}0\textperiodcentered{}68--0\textperiodcentered{}88{]} after 10 interactions). nnInteractive was balanced from the outset (sensitivity 0\textperiodcentered{}94 {[}0\textperiodcentered{}85--0\textperiodcentered{}98{]}, precision 0\textperiodcentered{}93 {[}0\textperiodcentered{}80--0\textperiodcentered{}97{]}) and converged to 0\textperiodcentered{}95 (0\textperiodcentered{}93--0\textperiodcentered{}96) and 0\textperiodcentered{}94 (0\textperiodcentered{}93--0\textperiodcentered{}96) after 10 interactions.

Post-hoc subgroup analyses showed consistently high absolute performance for nnInteractive across clinical covariates, with only small residual associations reaching statistical significance. Its DICE was independent of tumour volume at the initial prompt (Spearman $\rho$=0\textperiodcentered{}12, p=0\textperiodcentered{}23), whereas peak DICE showed a weak positive association with volume ($\rho$=0\textperiodcentered{}29, p=0\textperiodcentered{}003) and marginally higher values on CT than on MRI (0\textperiodcentered{}95 {[}IQR 0\textperiodcentered{}95--0\textperiodcentered{}96{]} vs 0\textperiodcentered{}95 {[}0\textperiodcentered{}93--0\textperiodcentered{}96{]}, p=0\textperiodcentered{}038); although peak DICE differed between the 10 tumour entities (Kruskal--Wallis p\textless0\textperiodcentered{}001), medians ranged only from 0\textperiodcentered{}92 (prostate) to 0\textperiodcentered{}96 (sarcoma), and at least eight of 10 cases exceeded a DICE of 0\textperiodcentered{}90 in every entity except prostate cancer (six of 10) (\textbf{appendix pp~\pageref{sfig:3}--\pageref{sfig:6}}). Among the SAM-based models, initial-prompt DICE increased with tumour volume for SAM3 ($\rho$=0\textperiodcentered{}37, p\textless0\textperiodcentered{}001) but not for SAM2 ($\rho$=0\textperiodcentered{}19, p=0\textperiodcentered{}053) or MedSAM2 ($\rho$=0\textperiodcentered{}05, p=0\textperiodcentered{}62); after corrective interactions, this dependence resolved for SAM3 ($\rho$=0\textperiodcentered{}16, p=0\textperiodcentered{}10) and remained absent for SAM2 ($\rho$=0\textperiodcentered{}12, p=0\textperiodcentered{}24), whereas MedSAM2 showed a weak inverse association ($\rho$=--0\textperiodcentered{}22, p=0\textperiodcentered{}030; \textbf{appendix pp~\pageref{sfig:3}--\pageref{sfig:4}}). Peak DICE did not differ between CT and MRI for SAM3 (0\textperiodcentered{}84 {[}0\textperiodcentered{}78--0\textperiodcentered{}90{]} vs 0\textperiodcentered{}84 {[}0\textperiodcentered{}79--0\textperiodcentered{}89{]}, p=0\textperiodcentered{}78), MedSAM2 (0\textperiodcentered{}78 {[}0\textperiodcentered{}58--0\textperiodcentered{}87{]} vs 0\textperiodcentered{}82 {[}0\textperiodcentered{}72--0\textperiodcentered{}87{]}, p=0\textperiodcentered{}11), or SAM2 (0\textperiodcentered{}82 {[}0\textperiodcentered{}72--0\textperiodcentered{}88{]} vs 0\textperiodcentered{}82 {[}0\textperiodcentered{}77--0\textperiodcentered{}89{]}, p=0\textperiodcentered{}25; \textbf{appendix p~\pageref{sfig:5}}).

Inference time per prompt, the time the model needs to return a segmentation, determines whether a model can be used interactively during image reading. nnInteractive responded within a fraction of a second, with a median inference time of 0\textperiodcentered{}2 s (IQR 0\textperiodcentered{}1--0\textperiodcentered{}2) for the initial prompt and 0\textperiodcentered{}1 s (0\textperiodcentered{}1--0\textperiodcentered{}1) per correction, whereas the SAM-based models required a median of 3\textperiodcentered{}1 to 18\textperiodcentered{}1 s per interaction (all p\textless0\textperiodcentered{}001 vs nnInteractive; \textbf{Figure~\ref{fig:2}b}, \textbf{appendix p~\pageref{stab:latency}}). As a result, nnInteractive reached DICE \textgreater0\textperiodcentered{}90 after a median cumulative inference time of 0\textperiodcentered{}3 s (IQR 0\textperiodcentered{}2--0\textperiodcentered{}7), compared with 34\textperiodcentered{}6 s (13\textperiodcentered{}9--63\textperiodcentered{}8) for SAM3, 20\textperiodcentered{}1 s (6\textperiodcentered{}0--33\textperiodcentered{}6) for MedSAM2, and 22\textperiodcentered{}1 s (11\textperiodcentered{}0--32\textperiodcentered{}7) for SAM2 in the cases in which each model reached this level (\textbf{Figure~\ref{fig:2}c, appendix p~\pageref{stab:efficiency}}).

For the multi-reader validation, we selected the best-performing model and prompt configuration from the simulation study, nnInteractive with scribble prompts, which reached the highest peak DICE (0\textperiodcentered{}95, IQR 0\textperiodcentered{}93--0\textperiodcentered{}96) and DICE \textgreater0\textperiodcentered{}90 in the largest fraction of cases (92 {[}92\%{]} of 100; \textbf{appendix p~\pageref{stab:performance}}). Using OHIF-AI, our open-source extension of the OHIF web-based DICOM viewer (\textbf{appendix p~\pageref{sfig:7}}), which recorded every prompt and its timing, the 12 radiologists generated 1200 tumour segmentations with a median of one (IQR 0--3) corrective prompt per case; 480 (40\textperiodcentered{}0\%) of 1200 required only the initial prompt (\textbf{Figure~\ref{fig:3}}). Pooled median final DICE was 0\textperiodcentered{}91 (IQR 0\textperiodcentered{}87--0\textperiodcentered{}95), with 1146 (95\textperiodcentered{}5\%) of 1200 segmentations exceeding 0\textperiodcentered{}80 and 743 (61\textperiodcentered{}9\%) exceeding 0\textperiodcentered{}90; per-reader median DICE ranged from 0\textperiodcentered{}90 to 0\textperiodcentered{}93 (\textbf{appendix \apppp{stab:reproducibility}{stab:readers}}). Segmented tumour volumes were reproducible across readers (ICC{[}2,1{]} 0\textperiodcentered{}997; median per-case coefficient of variation 8\textperiodcentered{}2\%, IQR 4\textperiodcentered{}6--12\textperiodcentered{}3) and closely matched the ground truth (median relative volume error --1\textperiodcentered{}0\%, IQR --7\textperiodcentered{}6 to 6\textperiodcentered{}0). The final segmentations of the radiologists also agreed closely with each other: the median inter-reader DICE across the 66 pairs of radiologists was 0\textperiodcentered{}93 (IQR 0\textperiodcentered{}90--0\textperiodcentered{}96) per case, ranged from 0\textperiodcentered{}85 (prostate) to 0\textperiodcentered{}98 (sarcoma) by entity and from 0\textperiodcentered{}93 to 0\textperiodcentered{}94 by radiologist, and fell below 0\textperiodcentered{}80 in only two of 100 cases (\textbf{appendix \apppp{stab:reproducibility}{stab:readers}}). Inter-reader agreement exceeded agreement with the ground truth in 83 of 100 cases (median paired difference 0\textperiodcentered{}013, p<0\textperiodcentered{}001; \textbf{appendix p~\pageref{sfig:9}}), and between-reader variance accounted for less than 2\% of the total variance in DICE. Median session time, from the first prompt to acceptance of the final segmentation, was 15\textperiodcentered{}1 s (IQR 7\textperiodcentered{}4--33\textperiodcentered{}6) per case (\textbf{Figure~\ref{fig:3}b}, \textbf{appendix p~\pageref{stab:readers}}), with a median round-trip latency of 0\textperiodcentered{}4 s (IQR 0\textperiodcentered{}3--0\textperiodcentered{}6) per prompt in the deployed platform (\textbf{appendix p~\pageref{stab:timing}}). Human median DICE did not differ from the simulation after the initial prompt (0\textperiodcentered{}893 vs 0\textperiodcentered{}881; p=0\textperiodcentered{}23) or after the final interaction at the same number of prompts (0\textperiodcentered{}913 vs 0\textperiodcentered{}912; p=0\textperiodcentered{}50; \textbf{appendix p~\pageref{sfig:8}}); per-entity results are shown in \textbf{Figure~\ref{fig:3}d}.

In the second round (\textbf{Figure~\ref{fig:4}}), AI-assisted volumes varied less across readers than manual diameters (median per-case coefficient of variation 2\textperiodcentered{}7\% vs 5\textperiodcentered{}2\%, with volumes expressed as equivalent-sphere diameters; 2\textperiodcentered{}3-fold, 95\% CI 1\textperiodcentered{}5--3\textperiodcentered{}4; \textbf{Figure~\ref{fig:4}a}, \textbf{appendix p~\pageref{stab:diameter}}). Tumour volumes estimated from the manual diameters differed from the ground-truth volume by a median of 42\%, compared with 7\% for AI-assisted volumes (\textbf{Figure~\ref{fig:4}b}); even estimates from the diameters of the ground truth itself differed by a median of 22\% with an ellipsoid model and 56\% with a sphere model (\textbf{Figure~\ref{fig:4}d}). On the same, unchanged tumour, differences between readers alone met the RECIST or RANO criterion for progression in 2\textperiodcentered{}8\% of reader pairs with manual diameters and in 0\textperiodcentered{}5\% with AI-assisted volumes (difference 2\textperiodcentered{}3 percentage points, 95\% CI 1\textperiodcentered{}3--3\textperiodcentered{}3; \textbf{Figure~\ref{fig:4}c}).

\clearpage
\setlength{\parskip}{0pt}
\section{Discussion}
This study supports interactive segmentation as a clinically efficient and accurate approach for 3D tumour delineation across 10 tumour entities on CT and MRI, through a human-in-the-loop paradigm in which the expert guides and controls the segmentation at every step. Our standardised benchmark of four models on 100 examinations from 67 institutions identified substantial differences among current models and prompting strategies, with nnInteractive outperforming all SAM-based alternatives in both accuracy and speed. The subsequent validation with 12 radiologists from nine institutions in Europe, Asia, and the USA confirmed that high-quality segmentations (median DICE 0\textperiodcentered{}91) are obtained within seconds (median 15\textperiodcentered{}1 s per case) with a median of one corrective prompt, and that the resulting segmentations are highly reproducible across operators (median inter-reader DICE 0\textperiodcentered{}93, per-case volume coefficient of variation 8\textperiodcentered{}2\%).

Over the past decade, AI-based tumour segmentation has been developed extensively across tumour entities.\cite{deverdier2024brats,kickingereder2019,villanuevameyer2024airano1,bakas2024airano2,garrucho2026mamamia,bilic2023lits} These algorithms are, in principle, capable of segmenting tumours with expert-level accuracy in seconds, overcoming the labour and inter-observer variability of manual delineation and enabling volumetric response assessment, radiotherapy planning, and quantitative research at scale. Yet they have seen limited clinical adoption. This mirrors the translational gap of medical AI in general,\cite{kelly2019bmcmed} which Sokol and colleagues\cite{sokol2025} attribute to technology-centric design: tools that deliver a fixed output for a narrowly defined task, without supporting the clinician's reasoning or allowing the clinician to intervene, rarely fit clinical decision-making. Deterministic segmentation algorithms exemplify this problem, as they require task-specific training for each tumour entity and imaging protocol, and when predictions fail there is no mechanism to intervene short of manual re-annotation. Our findings demonstrate the potential of interactive segmentation to overcome these barriers: a single model generalises across entities and modalities, the expert retains control over the output through iterative prompting, sub-second inference returns each result within a few seconds, and, as the multi-reader validation on OHIF-AI shows, the approach works within a standard DICOM viewer. Where accurate task-specific automated models exist, the two approaches can be combined: because nnInteractive can be initialised with an existing segmentation, an automated prediction could serve as the starting point, with interaction reserved for cases that need correction.

The performance advantage of nnInteractive is consistent with its native 3D design. SAM-based models segment individual 2D slices and propagate masks to adjacent slices, a process susceptible to error accumulation and spatial inconsistency, whereas nnInteractive operates directly on the volume and uses spatial context in all three dimensions. This may explain the non-monotonic refinement trajectories of the SAM-based models, in which corrections on one slice failed to propagate consistently or conflicted with previously established memory states, and the sensitivity--precision analysis, in which SAM2 and SAM3 resolved their initial oversegmentation only by trading sensitivity for precision, whereas nnInteractive was balanced from the initial prompt. Notably, MedSAM2, despite fine-tuning on more than 455\,000 3D image--mask pairs, did not substantially outperform the general-purpose SAM3 and in some configurations performed worse than unmodified SAM2, indicating that domain-specific fine-tuning did not compensate for a 2D architecture. The 3D design may also contribute to the consistently high performance of nnInteractive across tumour volumes, imaging modalities, and tumour entities, and its speed: with sub-second inference per prompt, a complete refinement cycle of 10 corrections takes less time than a single prompt with any SAM-based model.

The multi-reader validation shows that these simulation results carry over to radiologists working in a realistic setting. 12 radiologists from nine institutions on three continents, using their own workstations and network connections and with no training beyond a brief introduction to the platform, segmented all 100 cases in a median of 15 s per case with a median of one corrective prompt, and 40\% of segmentations required no correction at all. The radiologists agreed with each other more closely than with the ground truth (median inter-reader DICE 0\textperiodcentered{}93 versus 0\textperiodcentered{}91), which indicates that the remaining deviations from the ground truth are consistent differences in expert judgement rather than operator-dependent noise. Accuracy did not differ from the simulation at matched prompt counts, and the resulting tumour volumes varied by a median of only 8\% across the 12 radiologists, without systematic deviation from the ground truth. In the second round, between-reader variability was approximately half as large for AI-assisted volumes as for manual diameters. This greater reproducibility translated into fewer instances in which measurements of the same, unchanged tumour by two readers differed sufficiently to meet the criterion for progression (0\textperiodcentered{}5\% vs 2\textperiodcentered{}8\% of reader pairs). Because all readers used the same segmentation model, this advantage reflects the AI-assisted workflow as a whole rather than reader performance alone. Our findings thus support AI-assisted interactive segmentation as a clinically efficient, accurate, and reproducible basis for tumour volumetry. This is relevant because previous evidence indicates that volumetric response is a stronger surrogate of overall survival than diameter-based criteria.\cite{kickingereder2019,grootlipman2026artimes}

Beyond the multi-reader validation, the standardised simulation framework is a contribution in itself. To date, the performance of interactive segmentation models has been reported only alongside individual model releases, each with different datasets, prompt strategies, interaction protocols, and metrics, precluding direct comparison, and mostly on public datasets, where overlap with training data cannot be excluded. Our framework applies an identical, deterministic interaction protocol to all models on private multicentre data with radiologist-curated ground truth that have never been released publicly and were held under a data-sharing agreement, which excludes overlap with the public benchmarks on which these models were developed. Because human performance did not differ from the simulation at matched prompt counts, the framework can serve as a surrogate for reader studies when new models are released. It also yields practical guidance: for nnInteractive, a single scribble was the most effective initial prompt and the initial advantage of bounding boxes disappeared after a few corrections, whereas SAM-based models depended on bounding-box initialisation throughout.

To facilitate clinical translation, we provide all evaluated models through OHIF-AI, our open-source extension of the widely used OHIF web-based DICOM viewer. It runs in the browser, connects to institutional PACS through standard DICOMweb interfaces, and requires no local installation. A single expert-controlled segmentation yields the tumour volume together with RECIST- and RANO-compatible diameters and can be exported as DICOM-SEG for radiotherapy planning and quantitative research. The human interaction that remains could be reduced further: recent work on general-purpose AI agents demonstrates the feasibility of placing and correcting prompts for nnInteractive directly from a plain-language request,\cite{isensee2026agent} which could shift the expert's role from prompting to review, with the radiology report or clinical indication as possible context for the agent.

Our study has some limitations. First, the imaging data were collected retrospectively, and no downstream clinical endpoint such as response classification was assessed. However, the benefit of volumetric assessment of tumour burden over conventional uni- or bidimensional measurements has been shown previously,\cite{kickingereder2019,vollmuth2023neuroonc} and the present work addresses the prerequisite of obtaining such volumes reliably and efficiently. Second, each entity was represented by 10 cases and only the primary tumour was segmented, so that performance in multifocal or metastatic disease, and in rare entities, remains to be established. Finally, the simulation framework uses deterministic geometric prompt placement rather than visual interpretation, although human performance did not differ from the simulation at matched prompt counts.

In conclusion, human-in-the-loop interactive segmentation delivers accurate and reproducible 3D tumour delineation within seconds across tumour entities and imaging modalities, supporting broader evaluation in clinical practice and trials. To facilitate this, we provide OHIF-AI, an open-source extension of the widely used OHIF web-based DICOM viewer that integrates these capabilities into a unified platform for oncological imaging assessment.

\clearpage
\section*{Data sharing}
We provide OHIF-AI, an open-source extension of the widely used OHIF web-based DICOM viewer that integrates the interactive segmentation models evaluated in this study into a unified platform for oncological imaging assessment, at \url{https://github.com/CCI-Bonn/OHIF-AI}. The imaging data were provided under a data-sharing agreement and cannot be shared publicly; de-identified results at the case level are available from the corresponding author on reasonable request.

\section*{Contributors}
PV conceived and supervised the study. JL, VZ, and EL provided the imaging data, and PV curated them. PV and KS created the ground-truth segmentations. JC and AdR developed the simulation framework, and JC developed OHIF-AI and the online platform for the reader study. MF-D, GB, DL, MAF, IH, SC, JEP, HM, YN, YWP, FB, and AK took part as readers in the multi-reader validation. DB, AR, KHM-H, WRP, and FI contributed to the study design and methodology. JC and PV did the statistical analysis and accessed and verified the underlying data. PV and JC wrote the first draft of the manuscript. All authors contributed to the interpretation of the data, critically revised the manuscript, had full access to all the data in the study, and had final responsibility for the decision to submit for publication.

\section*{Declaration of interests}
JL, VZ, EL, and WRP are employees of Need Inc, which provided the imaging data. JC, MAF, HM, DB, and PV report consulting fees from Need Inc, outside the submitted work. AK is founder and director of Singularity Consulting SARL; holds shares in Butterfly Network, Cerebriu, Domo Health, GE HealthCare, Gleamer, Hyperfine, Intuitive Surgical, Microsoft, Nvidia, Oracle, Primaa, RadNet, Sophia Genetics, ThinkSono, and Vocca; advises or consults for Aeon, Bonescreen, Cerebriu, Computer Vision AG, CSS, Future of Health Grants, Gleamer, HCK, Hyperfine, Kodia, Mediaire, the Swiss Federal Institute of Technology, and Innovation Park Foundation; and receives speaker fees from GE HealthCare. All other authors declare no competing interests.

\section*{Acknowledgements}
This work was supported by the European Research Council (ERC) Consolidator Grant AI-NEXT (project ID: 101171462). PV is partially funded by an Else Kr\"oner Clinician Scientist Endowed Professorship from the Else Kr\"oner Fresenius Foundation (reference number: 2022\_EKCS.17). AdR is supported by the Bonfor Startup Postdoc Fellowship (reference number: 2024-1B-10).

\clearpage
\bibliographystyle{vancouver}
\bibliography{refs}

\clearpage
\section*{Figures}
\clearpage
\begin{center}
\includegraphics[width=\textwidth]{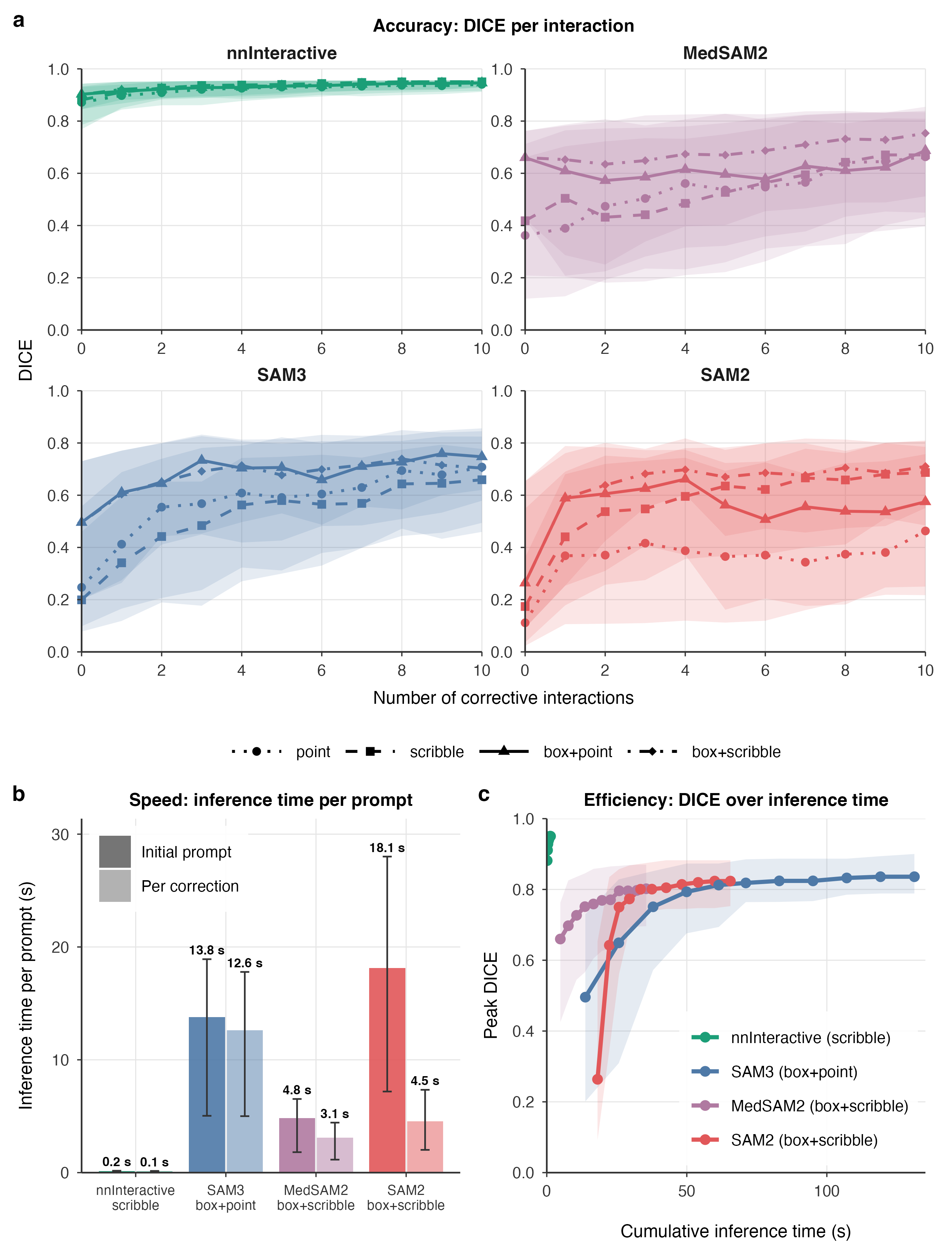}
\end{center}
\captionof{figure}{Accuracy, speed, and efficiency of the four interactive segmentation models in the simulation benchmark}\label{fig:2}
\par\smallskip\noindent {\normalsize DICE=Dice similarity coefficient. (a) DICE versus number of corrective interactions for the four models and four prompt types; interaction 0 is the initial prompt, line style encodes the prompt type (point, scribble, box+point, box+scribble), lines show the median of 100 cases, and shaded bands the IQR. (b) Median inference time per prompt for the best prompt type of each model, shown separately for the initial prompt (dark bars) and per corrective interaction (light bars); whiskers show the IQR; p\textless{}0\textperiodcentered{}001 for each SAM-based model versus nnInteractive (paired Wilcoxon signed-rank test on per-case medians). (c) Median peak DICE plotted against cumulative inference time for the best prompt type of each model; shaded areas show the IQR.}
\clearpage
\begin{center}
\includegraphics[width=\textwidth]{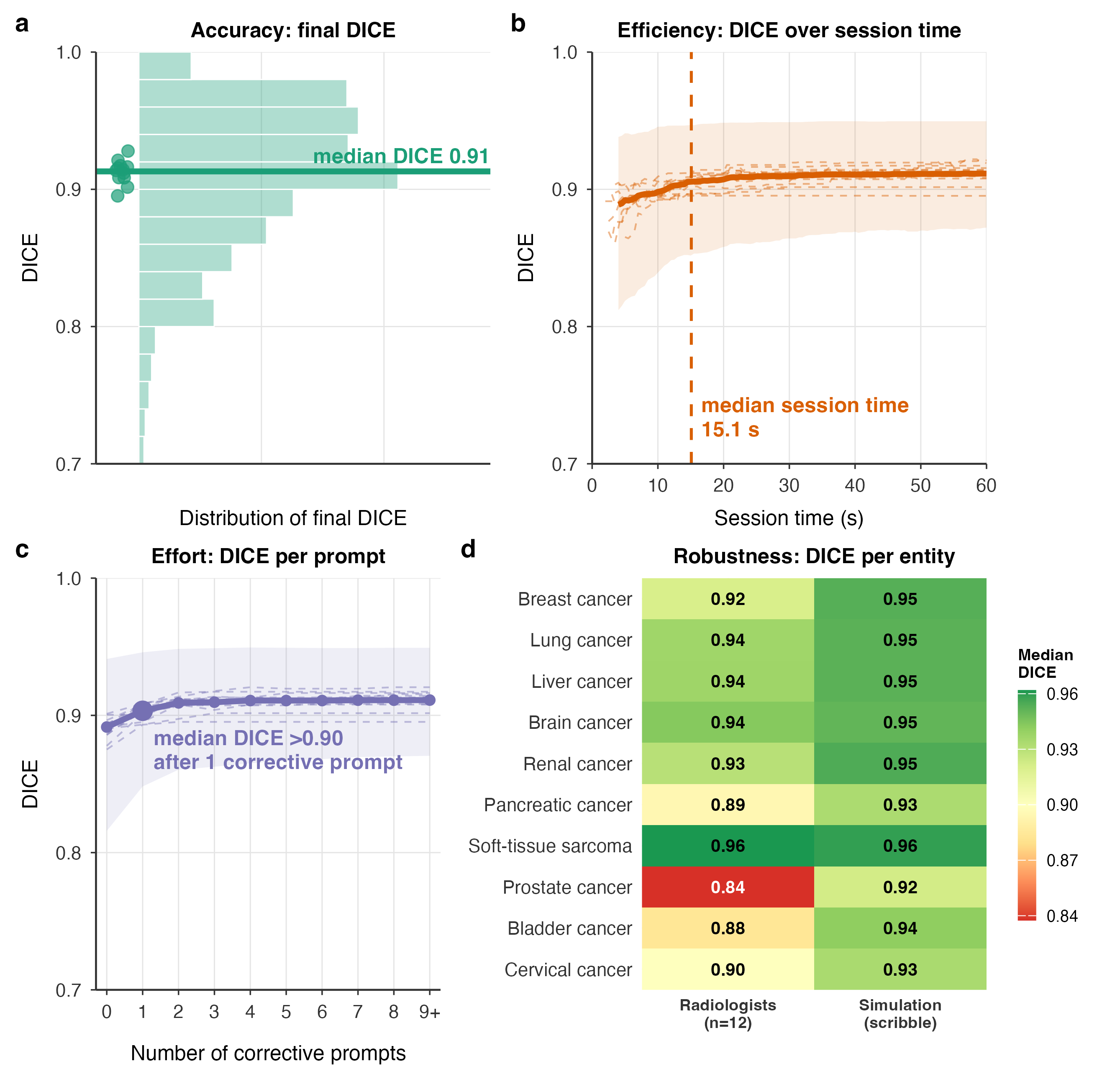}
\end{center}
\captionof{figure}{Accuracy and efficiency of AI-assisted interactive segmentation in the multi-reader validation}\label{fig:3}
\par\smallskip\noindent {\normalsize DICE=Dice similarity coefficient. (a) Distribution of final DICE for all 1200 segmentations; green dots left of the axis are the median of each radiologist (n=12) and the solid line the pooled median; 1\% of segmentations with DICE \textless{}0\textperiodcentered{}70 lie outside the displayed range. (b) DICE over session time (reader interaction plus model inference); the solid line and shaded band show the median and IQR, thin dashed lines the per-reader medians (n=12), and the vertical dashed line the median session time (15\textperiodcentered{}1 s). (c) DICE after the initial prompt (0) and after each corrective prompt, shown as in (b). (d) Median final DICE per tumour entity for the radiologists (n=12, pooled) and median peak DICE for the simulation with scribble prompts.}

\clearpage
\begin{center}
\includegraphics[width=\textwidth]{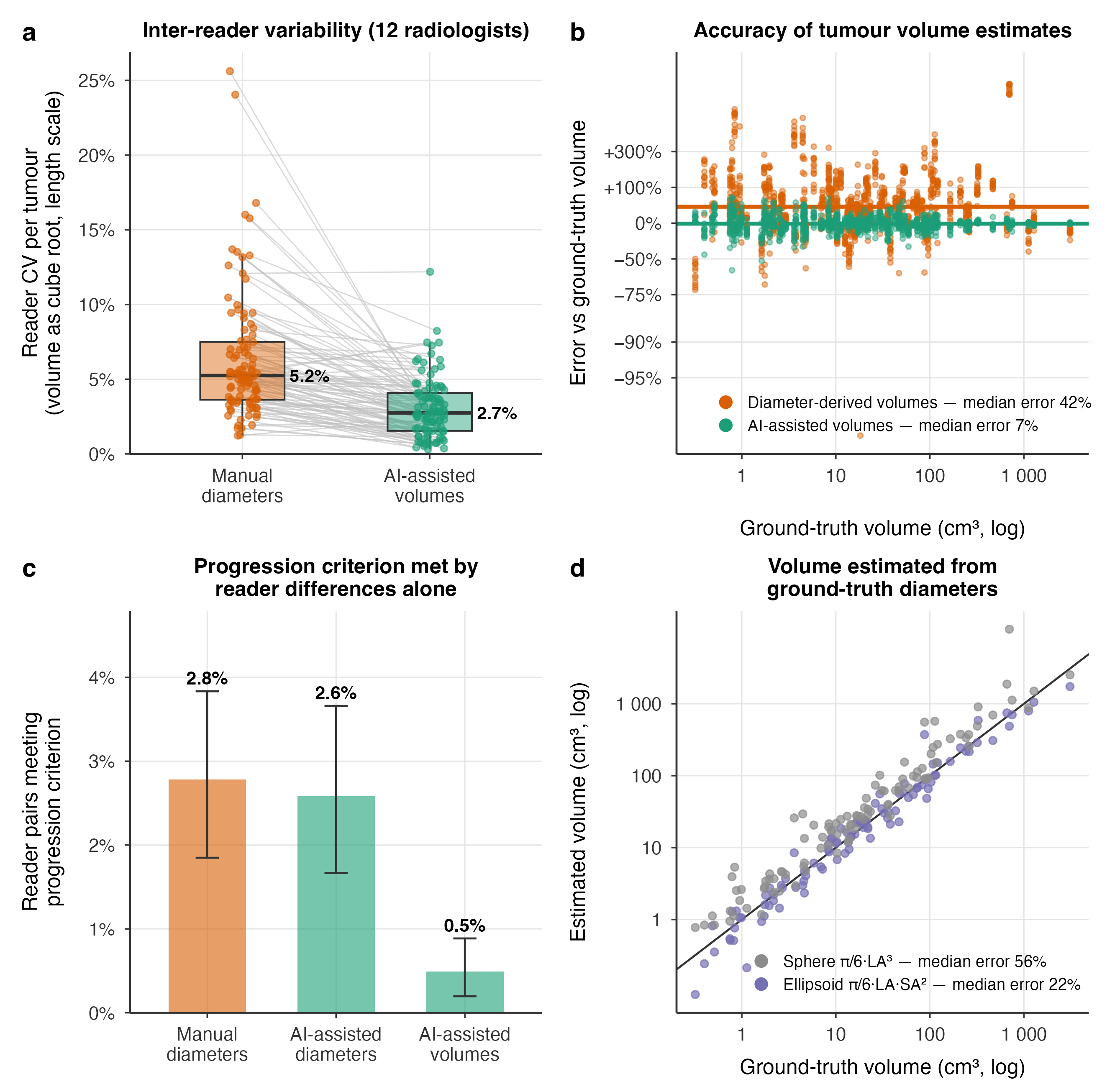}
\end{center}

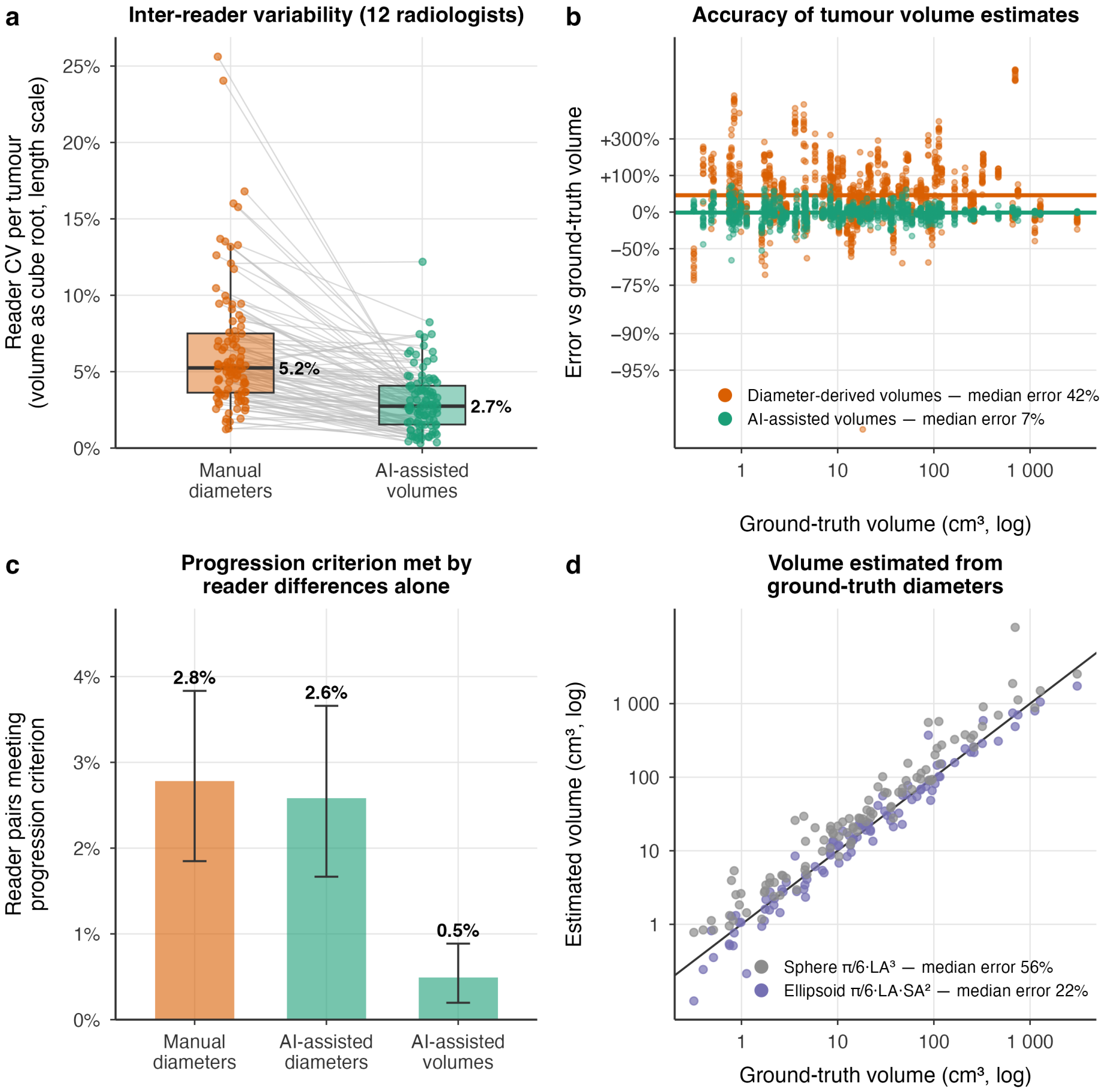
\captionof{figure}{Reproducibility of AI-assisted volumetric versus manual diametric tumour assessment}\label{fig:4}
\par\smallskip\noindent {\normalsize LA=long axis. SA=short axis. The 12 radiologists manually measured the largest tumour diameters on the same 100 cases (RECIST long axis for the 90 extracranial tumours, RANO biperpendicular diameters for the 10 brain tumours). (a) Inter-reader coefficient of variation per tumour (n=100) for manual diameters and AI-assisted volumes, the latter converted to a length scale as the cube root of volume; values next to the boxes are medians, and grey lines connect the same tumour. (b) Error of diameter-derived (sphere or ellipsoid model) and AI-assisted volumes relative to the ground-truth volume, one point per reader and tumour (n=1200 per arm); horizontal lines are medians. (c) Percentage of reader pairs whose measurements of the same, unchanged tumour differed enough to meet the RECIST 1.1 or RANO criterion for progression, or its volumetric equivalent, for manual diameters, and for diameters and volumes derived from the same AI-assisted segmentations; error bars are 95\% CIs from a tumour-level bootstrap. (d) Volume estimated from the ground truth's own diameters against the ground-truth volume; the solid line is the line of identity.}
\clearpage
\nolinenumbers
\captionsetup[table]{name=Supplementary Table}
\captionsetup[figure]{name=Supplementary Figure}
\setcounter{figure}{0}\setcounter{table}{0}
\makeatletter
\let\addcontentsline\origaddcontentsline
\makeatother
\input{supplementary}
\end{document}

%% file: supplementary.tex
\clearpage
\nolinenumbers
\renewcommand{\baselinestretch}{1}\selectfont
\setlength{\parskip}{0pt}
\begin{center}
{\LARGE\bfseries Supplementary appendix\par}
\vspace{6pt}
{\large\bfseries Promptable interactive segmentation for 3D tumour delineation: a systematic benchmark and international multi-reader study\par}
\end{center}
\vspace{12pt}
\makeatletter\renewcommand{\cftsecleader}{\cftdotfill{\cftdotsep}}\makeatother
\tableofcontents
\clearpage
\section{Supplementary methods}
\subsection{Evaluated models}\label{supp:models}
We evaluated four promptable interactive segmentation models representing the current state of the art. SAM2 (Segment Anything Model 2) is a general-purpose vision model developed by Meta AI that extends SAM to video and sequential data through a streaming architecture with memory attention, supporting point, box, and mask prompts; for 3D medical image segmentation, SAM2 processes the slices where the prompts are provided in the original scan orientation, and then propagates the segmentation to adjacent slices using its memory mechanism. SAM3 (Segment Anything Model 3) further extends SAM2 with concept-level prompting through text and image exemplars, employing a decoupled detector-tracker architecture; for 3D segmentation, it follows the same slice-wise processing and propagation strategy as SAM2. MedSAM2 is a medical imaging-specific adaptation of SAM2, fine-tuned on 455,133 3D medical image-mask pairs and 75,694 annotated video frames across CT, MRI, ultrasound, and PET modalities; it is tailored for diverse medical imaging modalities but retains the 2D-per-slice processing paradigm. nnInteractive is a medical imaging-specific, purpose-built 3D interactive segmentation framework based on a UNet architecture with ResNet backbone that operates directly on 3D volumes without slice-wise decomposition, supporting points, bounding boxes, scribbles, and lasso prompts; it was trained on over 120 diverse 3D datasets encompassing 64,518 volumes with 717,148 image--mask pairs. Other recently proposed 3D promptable foundation models, including Vista3D and SegVol, were considered but excluded from this benchmark because neither officially supports MRI: both are trained exclusively on CT data, and MRI accounts for 61 of 100 cases (61\%) in the present cohort, so an off-distribution evaluation would not constitute a fair comparison.

\subsection{Simulation framework}\label{supp:simulation}
To enable standardised and reproducible comparison, we developed a simulation framework that emulates an interactive segmentation workflow using pre-existing ground-truth annotations. For each case, the initial prompt was derived from the ground-truth label, with point and bounding-box initialisations defined separately, and scribble initialisation constructed from a point-based formulation.

For point initialisation, the centre of mass of the tumour was computed. If this location fell outside the ground-truth region (e.g., for hollow or irregularly shaped lesions), the nearest point within the ground-truth mask was used instead.

For bounding-box initialisation, the slice with the largest tumour cross-sectional area along the stacking direction was identified, and the tightest enclosing box around the ground-truth mask on that slice was computed.

Scribble initialisation was derived from the initial point and the corresponding ground-truth mask on the selected slice, where the principal orientation of the lesion was estimated and a line was drawn through the initial point along this direction.

Following the initial prompt, the simulation entered an iterative refinement loop of up to 10 corrective interactions (interactions 1--10). At each round: (i) the current prediction was compared with the ground truth to identify under-segmented (false-negative) and over-segmented (false-positive) regions; (ii) the dominant error type was determined; (iii) candidate error voxels were filtered by excluding slices with insufficient ground-truth presence (for positive prompts) or predicted label presence (for negative prompts) along the stacking direction, thereby avoiding edge slices, and by removing voxels that are not surrounded by a sufficiently populated local neighbourhood; (iv) from the resulting filtered error mask, a corrective prompt was placed at the location farthest from all previously placed prompts (with bounding boxes represented by their centre points); for computational efficiency, candidate locations were subsampled when necessary. Scribbles were simulated as straight lines centred on the selected prompt location, oriented along the principal axis of the local error region on the selected slice, determined by principal component analysis. Scribble half-length was set to 20 voxels with a thickness of 2 voxels. For SAM-based models, which do not natively support scribble inputs, 10 equidistant points were sampled along the scribble line. Bounding-box prompts were not used during refinement, as negative bounding boxes are not supported by SAM-based models and are less suitable for fine-grained corrections. Similarly, free-form lasso prompts available in nnInteractive were excluded to ensure a fair comparison across models. (v) the model was updated using all accumulated prompts for SAM-based models, as required by Meta's official SAM2 codebase, which updates the predicted mask based on the full prompt history rather than the newly added prompt, whereas nnInteractive was executed per prompt, reflecting its design for patch-wise, zoomed-in inference to improve computational efficiency; and (vi) the DICE similarity coefficient was recomputed.

Overall, this setup yielded four configurations per model (point, scribble, bounding-box+point, bounding-box+scribble), for a total of 16 model--configuration combinations. All simulations were run on a workstation equipped with an AMD Ryzen Threadripper PRO 5975WX CPU and a single NVIDIA RTX A6000 GPU; inference time was recorded per prompt as the wall-clock time of the model call.

\subsection{OHIF-AI platform}\label{supp:ohif}
In addition to the simulation framework, and to facilitate transparent benchmarking and clinical translation, we integrated all four evaluated models into OHIF-AI (\url{https://github.com/CCI-Bonn/OHIF-AI}), our open-source extension of the Open Health Imaging Foundation (OHIF) web-based DICOM viewer. OHIF-AI builds on our earlier work integrating SAM2 into OHIF via a MONAI Label backend and extends it into a unified platform for interactive 3D medical image segmentation supporting nnInteractive, SAM2, MedSAM2, and SAM3 within a single browser-based interface.

OHIF-AI comprises three containerised components interconnected through a Docker network and hosted under a single domain using Nginx as a reverse proxy: (1) the OHIF Viewer, which serves as the primary user interface for DICOM visualisation and interactive prompt placement; (2) Orthanc PACS, which provides DICOM storage and retrieval; and (3) a MONAI Label backend, which performs GPU-accelerated model inference. The MONAI Label backend receives prompt coordinates and selected image metadata from the OHIF Viewer, retrieves the corresponding image data directly from Orthanc PACS via API calls, and returns predicted segmentation masks to the viewer. The OHIF Viewer is responsible for exporting final segmentations to Orthanc PACS or enabling user download as DICOM-SEG files. Model checkpoints are automatically downloaded from Hugging Face at first launch, and the entire system can be deployed using Docker Compose with NVIDIA Container Toolkit support (CUDA 12.6).

Within OHIF-AI, the interactive segmentation workflow provides a unified interface for prompt-based interaction, while accommodating differences in model capabilities. nnInteractive supports four visual prompt types (points, scribbles, lassos, and bounding boxes), with both positive and negative polarity for inclusion and exclusion, respectively. In contrast, SAM-based models are limited by their native design to positive and negative point prompts and positive bounding box prompts.

Users can place prompts on any slice regardless of orientation (axial, coronal, or sagittal), including in multi-planar reconstruction (MPR) views. A single prompt on one slice produces a full 3D segmentation spanning the entire volume. SAM-based models perform a single inference using all accumulated prompts, whereas nnInteractive executes inference per prompt with low latency and maintains an internal session state that stores intermediate segmentations unless explicitly reset.

Iterative refinement is supported through a dedicated mode in which additional corrective prompts are incrementally incorporated. Users can create multiple labelled segments per study, manually refine segmentations using brush and eraser tools, and export final results as DICOM-SEG files or store them in PACS. From each segmentation mask, OHIF-AI automatically computes the tumour volume and the largest unidimensional and biperpendicular diameters on the axial slice of maximal extent, providing standardised RECIST- and RANO-compatible measurements directly from the volumetric segmentation. The web-based architecture eliminates local software installation requirements and enables deployment on institutional servers or cloud infrastructure, facilitating multi-site validation of interactive segmentation workflows.

\clearpage

\section{Supplementary Tables}
\begin{table}[htbp]
\centering
\caption{Characteristics of the 100 cases}\label{stab:cohort}\addcontentsline{toc}{subsection}{\tablename~\thetable: Characteristics of the 100 cases}
\footnotesize
\resizebox{\linewidth}{!}{\begin{tabular}{lc>{\raggedright\arraybackslash}p{5.0cm}ccccc}
\toprule
\textbf{Entity} & \textbf{Cases} & \textbf{Histological subtypes (n)} & \textbf{CT/MRI} & \textbf{Institutions} & \textbf{\shortstack[c]{Tumour volume (cm$^3$),\\median [IQR]}} & \textbf{\shortstack[c]{Range\\(cm$^3$)}} & \textbf{\shortstack[c]{Age (years),\\median [IQR]}} \\
\midrule
Breast cancer & 10 & Invasive ductal carcinoma (8), invasive lobular carcinoma (1), metaplastic carcinoma (1) & 0/10 & 10 & 3\textperiodcentered{}1 [1\textperiodcentered{}9--8\textperiodcentered{}1] & 0\textperiodcentered{}9--164 & 60 [53--62] \\
Lung cancer & 10 & Adenocarcinoma (7), small-cell carcinoma (3) & 10/0 & 10 & 10\textperiodcentered{}2 [3\textperiodcentered{}3--22\textperiodcentered{}5] & 0\textperiodcentered{}5--108 & 70 [64--75] \\
Liver cancer & 10 & Hepatocellular carcinoma (10) & 4/6 & 9 & 84\textperiodcentered{}8 [33\textperiodcentered{}0--559\textperiodcentered{}5] & 3\textperiodcentered{}8--1278 & 64 [59--71] \\
Brain cancer & 10 & Glioblastoma (6), lower-grade glioma (2), diffuse midline glioma (1), intracranial germ cell tumour (1) & 0/10 & 9 & 14\textperiodcentered{}1 [12\textperiodcentered{}7--16\textperiodcentered{}4] & 0\textperiodcentered{}3--88 & 58 [49--66] \\
Renal cancer & 10 & Clear cell renal cell carcinoma & 9/1 & 10 & 18\textperiodcentered{}2 [7\textperiodcentered{}9--35\textperiodcentered{}2] & 2\textperiodcentered{}2--242 & 58 [44--62] \\
Pancreatic cancer & 10 & Ductal adenocarcinoma (8), neuroendocrine tumour (2) & 4/6 & 9 & 28\textperiodcentered{}6 [10\textperiodcentered{}6--53\textperiodcentered{}2] & 0\textperiodcentered{}7--113 & 60 [51--64] \\
Soft-tissue sarcoma & 10 & Including liposarcoma and undifferentiated pleomorphic sarcoma & 3/7 & 9 & 322\textperiodcentered{}5 [228\textperiodcentered{}8--642\textperiodcentered{}0] & 1\textperiodcentered{}1--3090 & 58 [54--61] \\
Prostate cancer & 10 & Adenocarcinoma (10) & 0/10 & 10 & 1\textperiodcentered{}8 [0\textperiodcentered{}6--2\textperiodcentered{}4] & 0\textperiodcentered{}3--47 & 64 [61--68] \\
Bladder cancer & 10 & Urothelial carcinoma (9), urachal adenocarcinoma (1) & 7/3 & 10 & 10\textperiodcentered{}2 [2\textperiodcentered{}4--21\textperiodcentered{}7] & 0\textperiodcentered{}8--59 & 70 [62--73] \\
Cervical cancer & 10 & Squamous cell carcinoma (8), adenocarcinoma (2) & 2/8 & 10 & 28\textperiodcentered{}0 [10\textperiodcentered{}3--46\textperiodcentered{}0] & 8\textperiodcentered{}4--116 & 56 [45--62] \\
\textbf{All cases} & \textbf{100} &  & \textbf{39/61} & \textbf{67} & \textbf{15\textperiodcentered{}2 [3\textperiodcentered{}4--73\textperiodcentered{}1]} & \textbf{0\textperiodcentered{}3--3090} & \textbf{61 [53--68]} \\
\bottomrule
\end{tabular}}
\par\smallskip\begin{minipage}{\linewidth}\normalsize Volumes are those of the ground-truth segmentation. Numbers in parentheses are cases.\end{minipage}
\end{table}
\begin{table}[htbp]
\centering
\caption{Segmentation performance of all 16 model--configuration combinations in the simulation study}\label{stab:performance}\addcontentsline{toc}{subsection}{\tablename~\thetable: Segmentation performance of all 16 model--configuration combinations in the simulation study}
\footnotesize
\sbox\tblbox{\begin{tabular}{llllllccc}
\toprule
\textbf{Model} & \textbf{Prompt} & \textbf{DICE prompt} & \textbf{DICE 5} & \textbf{DICE 10} & \textbf{DICE peak} & \textbf{$\geq$0\textperiodcentered{}80 (\%)} & \textbf{$\geq$0\textperiodcentered{}90 (\%)} & \textbf{$\geq$0\textperiodcentered{}95 (\%)} \\
\midrule
nnInteractive & point & 0\textperiodcentered{}87 [0\textperiodcentered{}78--0\textperiodcentered{}93] & 0\textperiodcentered{}93 [0\textperiodcentered{}89--0\textperiodcentered{}95] & 0\textperiodcentered{}94 [0\textperiodcentered{}92--0\textperiodcentered{}95] & 0\textperiodcentered{}94 [0\textperiodcentered{}92--0\textperiodcentered{}95] & 93 & 85 & 44 \\
nnInteractive & scribble & 0\textperiodcentered{}88 [0\textperiodcentered{}77--0\textperiodcentered{}93] & 0\textperiodcentered{}94 [0\textperiodcentered{}91--0\textperiodcentered{}96] & 0\textperiodcentered{}95 [0\textperiodcentered{}93--0\textperiodcentered{}96] & 0\textperiodcentered{}95 [0\textperiodcentered{}93--0\textperiodcentered{}96] & 97 & 92 & 55 \\
nnInteractive & box+point & 0\textperiodcentered{}90 [0\textperiodcentered{}85--0\textperiodcentered{}94] & 0\textperiodcentered{}93 [0\textperiodcentered{}89--0\textperiodcentered{}95] & 0\textperiodcentered{}95 [0\textperiodcentered{}91--0\textperiodcentered{}95] & 0\textperiodcentered{}95 [0\textperiodcentered{}91--0\textperiodcentered{}95] & 95 & 85 & 45 \\
nnInteractive & box+scribble & 0\textperiodcentered{}90 [0\textperiodcentered{}85--0\textperiodcentered{}94] & 0\textperiodcentered{}93 [0\textperiodcentered{}90--0\textperiodcentered{}95] & 0\textperiodcentered{}95 [0\textperiodcentered{}93--0\textperiodcentered{}96] & 0\textperiodcentered{}95 [0\textperiodcentered{}93--0\textperiodcentered{}96] & 95 & 89 & 53 \\
SAM3 & point & 0\textperiodcentered{}25 [0\textperiodcentered{}08--0\textperiodcentered{}56] & 0\textperiodcentered{}59 [0\textperiodcentered{}30--0\textperiodcentered{}82] & 0\textperiodcentered{}71 [0\textperiodcentered{}49--0\textperiodcentered{}85] & 0\textperiodcentered{}83 [0\textperiodcentered{}66--0\textperiodcentered{}89] & 53 & 17 & 4 \\
SAM3 & scribble & 0\textperiodcentered{}20 [0\textperiodcentered{}10--0\textperiodcentered{}46] & 0\textperiodcentered{}58 [0\textperiodcentered{}31--0\textperiodcentered{}75] & 0\textperiodcentered{}66 [0\textperiodcentered{}46--0\textperiodcentered{}78] & 0\textperiodcentered{}77 [0\textperiodcentered{}64--0\textperiodcentered{}87] & 40 & 11 & 1 \\
SAM3 & box+point & 0\textperiodcentered{}50 [0\textperiodcentered{}20--0\textperiodcentered{}73] & 0\textperiodcentered{}71 [0\textperiodcentered{}43--0\textperiodcentered{}81] & 0\textperiodcentered{}75 [0\textperiodcentered{}58--0\textperiodcentered{}86] & 0\textperiodcentered{}84 [0\textperiodcentered{}79--0\textperiodcentered{}90] & 70 & 25 & 5 \\
SAM3 & box+scribble & 0\textperiodcentered{}50 [0\textperiodcentered{}20--0\textperiodcentered{}73] & 0\textperiodcentered{}68 [0\textperiodcentered{}53--0\textperiodcentered{}80] & 0\textperiodcentered{}70 [0\textperiodcentered{}62--0\textperiodcentered{}82] & 0\textperiodcentered{}83 [0\textperiodcentered{}79--0\textperiodcentered{}89] & 71 & 21 & 5 \\
MedSAM2 & point & 0\textperiodcentered{}36 [0\textperiodcentered{}12--0\textperiodcentered{}71] & 0\textperiodcentered{}54 [0\textperiodcentered{}26--0\textperiodcentered{}79] & 0\textperiodcentered{}66 [0\textperiodcentered{}40--0\textperiodcentered{}83] & 0\textperiodcentered{}73 [0\textperiodcentered{}50--0\textperiodcentered{}86] & 41 & 14 & 3 \\
MedSAM2 & scribble & 0\textperiodcentered{}42 [0\textperiodcentered{}21--0\textperiodcentered{}66] & 0\textperiodcentered{}53 [0\textperiodcentered{}22--0\textperiodcentered{}75] & 0\textperiodcentered{}67 [0\textperiodcentered{}43--0\textperiodcentered{}81] & 0\textperiodcentered{}71 [0\textperiodcentered{}57--0\textperiodcentered{}84] & 35 & 5 & 0 \\
MedSAM2 & box+point & 0\textperiodcentered{}66 [0\textperiodcentered{}43--0\textperiodcentered{}76] & 0\textperiodcentered{}60 [0\textperiodcentered{}32--0\textperiodcentered{}83] & 0\textperiodcentered{}69 [0\textperiodcentered{}45--0\textperiodcentered{}85] & 0\textperiodcentered{}78 [0\textperiodcentered{}60--0\textperiodcentered{}87] & 42 & 16 & 3 \\
MedSAM2 & box+scribble & 0\textperiodcentered{}66 [0\textperiodcentered{}43--0\textperiodcentered{}76] & 0\textperiodcentered{}67 [0\textperiodcentered{}40--0\textperiodcentered{}83] & 0\textperiodcentered{}75 [0\textperiodcentered{}51--0\textperiodcentered{}84] & 0\textperiodcentered{}80 [0\textperiodcentered{}70--0\textperiodcentered{}87] & 50 & 14 & 2 \\
SAM2 & point & 0\textperiodcentered{}11 [0\textperiodcentered{}02--0\textperiodcentered{}36] & 0\textperiodcentered{}37 [0\textperiodcentered{}11--0\textperiodcentered{}69] & 0\textperiodcentered{}46 [0\textperiodcentered{}22--0\textperiodcentered{}76] & 0\textperiodcentered{}69 [0\textperiodcentered{}38--0\textperiodcentered{}83] & 34 & 14 & 4 \\
SAM2 & scribble & 0\textperiodcentered{}17 [0\textperiodcentered{}04--0\textperiodcentered{}55] & 0\textperiodcentered{}64 [0\textperiodcentered{}37--0\textperiodcentered{}78] & 0\textperiodcentered{}69 [0\textperiodcentered{}48--0\textperiodcentered{}79] & 0\textperiodcentered{}77 [0\textperiodcentered{}67--0\textperiodcentered{}86] & 43 & 15 & 1 \\
SAM2 & box+point & 0\textperiodcentered{}26 [0\textperiodcentered{}09--0\textperiodcentered{}65] & 0\textperiodcentered{}56 [0\textperiodcentered{}16--0\textperiodcentered{}72] & 0\textperiodcentered{}58 [0\textperiodcentered{}25--0\textperiodcentered{}81] & 0\textperiodcentered{}80 [0\textperiodcentered{}73--0\textperiodcentered{}87] & 51 & 19 & 5 \\
SAM2 & box+scribble & 0\textperiodcentered{}26 [0\textperiodcentered{}09--0\textperiodcentered{}65] & 0\textperiodcentered{}67 [0\textperiodcentered{}44--0\textperiodcentered{}77] & 0\textperiodcentered{}71 [0\textperiodcentered{}55--0\textperiodcentered{}81] & 0\textperiodcentered{}82 [0\textperiodcentered{}75--0\textperiodcentered{}88] & 61 & 19 & 4 \\
\bottomrule
\end{tabular}}
\ifdim\wd\tblbox>\linewidth\resizebox{\linewidth}{!}{\usebox\tblbox}\else
\begin{tabular*}{\linewidth}{@{\extracolsep{\fill}}llllllccc@{}}
\toprule
\textbf{Model} & \textbf{Prompt} & \textbf{DICE prompt} & \textbf{DICE 5} & \textbf{DICE 10} & \textbf{DICE peak} & \textbf{$\geq$0\textperiodcentered{}80 (\%)} & \textbf{$\geq$0\textperiodcentered{}90 (\%)} & \textbf{$\geq$0\textperiodcentered{}95 (\%)} \\
\midrule
nnInteractive & point & 0\textperiodcentered{}87 [0\textperiodcentered{}78--0\textperiodcentered{}93] & 0\textperiodcentered{}93 [0\textperiodcentered{}89--0\textperiodcentered{}95] & 0\textperiodcentered{}94 [0\textperiodcentered{}92--0\textperiodcentered{}95] & 0\textperiodcentered{}94 [0\textperiodcentered{}92--0\textperiodcentered{}95] & 93 & 85 & 44 \\
nnInteractive & scribble & 0\textperiodcentered{}88 [0\textperiodcentered{}77--0\textperiodcentered{}93] & 0\textperiodcentered{}94 [0\textperiodcentered{}91--0\textperiodcentered{}96] & 0\textperiodcentered{}95 [0\textperiodcentered{}93--0\textperiodcentered{}96] & 0\textperiodcentered{}95 [0\textperiodcentered{}93--0\textperiodcentered{}96] & 97 & 92 & 55 \\
nnInteractive & box+point & 0\textperiodcentered{}90 [0\textperiodcentered{}85--0\textperiodcentered{}94] & 0\textperiodcentered{}93 [0\textperiodcentered{}89--0\textperiodcentered{}95] & 0\textperiodcentered{}95 [0\textperiodcentered{}91--0\textperiodcentered{}95] & 0\textperiodcentered{}95 [0\textperiodcentered{}91--0\textperiodcentered{}95] & 95 & 85 & 45 \\
nnInteractive & box+scribble & 0\textperiodcentered{}90 [0\textperiodcentered{}85--0\textperiodcentered{}94] & 0\textperiodcentered{}93 [0\textperiodcentered{}90--0\textperiodcentered{}95] & 0\textperiodcentered{}95 [0\textperiodcentered{}93--0\textperiodcentered{}96] & 0\textperiodcentered{}95 [0\textperiodcentered{}93--0\textperiodcentered{}96] & 95 & 89 & 53 \\
SAM3 & point & 0\textperiodcentered{}25 [0\textperiodcentered{}08--0\textperiodcentered{}56] & 0\textperiodcentered{}59 [0\textperiodcentered{}30--0\textperiodcentered{}82] & 0\textperiodcentered{}71 [0\textperiodcentered{}49--0\textperiodcentered{}85] & 0\textperiodcentered{}83 [0\textperiodcentered{}66--0\textperiodcentered{}89] & 53 & 17 & 4 \\
SAM3 & scribble & 0\textperiodcentered{}20 [0\textperiodcentered{}10--0\textperiodcentered{}46] & 0\textperiodcentered{}58 [0\textperiodcentered{}31--0\textperiodcentered{}75] & 0\textperiodcentered{}66 [0\textperiodcentered{}46--0\textperiodcentered{}78] & 0\textperiodcentered{}77 [0\textperiodcentered{}64--0\textperiodcentered{}87] & 40 & 11 & 1 \\
SAM3 & box+point & 0\textperiodcentered{}50 [0\textperiodcentered{}20--0\textperiodcentered{}73] & 0\textperiodcentered{}71 [0\textperiodcentered{}43--0\textperiodcentered{}81] & 0\textperiodcentered{}75 [0\textperiodcentered{}58--0\textperiodcentered{}86] & 0\textperiodcentered{}84 [0\textperiodcentered{}79--0\textperiodcentered{}90] & 70 & 25 & 5 \\
SAM3 & box+scribble & 0\textperiodcentered{}50 [0\textperiodcentered{}20--0\textperiodcentered{}73] & 0\textperiodcentered{}68 [0\textperiodcentered{}53--0\textperiodcentered{}80] & 0\textperiodcentered{}70 [0\textperiodcentered{}62--0\textperiodcentered{}82] & 0\textperiodcentered{}83 [0\textperiodcentered{}79--0\textperiodcentered{}89] & 71 & 21 & 5 \\
MedSAM2 & point & 0\textperiodcentered{}36 [0\textperiodcentered{}12--0\textperiodcentered{}71] & 0\textperiodcentered{}54 [0\textperiodcentered{}26--0\textperiodcentered{}79] & 0\textperiodcentered{}66 [0\textperiodcentered{}40--0\textperiodcentered{}83] & 0\textperiodcentered{}73 [0\textperiodcentered{}50--0\textperiodcentered{}86] & 41 & 14 & 3 \\
MedSAM2 & scribble & 0\textperiodcentered{}42 [0\textperiodcentered{}21--0\textperiodcentered{}66] & 0\textperiodcentered{}53 [0\textperiodcentered{}22--0\textperiodcentered{}75] & 0\textperiodcentered{}67 [0\textperiodcentered{}43--0\textperiodcentered{}81] & 0\textperiodcentered{}71 [0\textperiodcentered{}57--0\textperiodcentered{}84] & 35 & 5 & 0 \\
MedSAM2 & box+point & 0\textperiodcentered{}66 [0\textperiodcentered{}43--0\textperiodcentered{}76] & 0\textperiodcentered{}60 [0\textperiodcentered{}32--0\textperiodcentered{}83] & 0\textperiodcentered{}69 [0\textperiodcentered{}45--0\textperiodcentered{}85] & 0\textperiodcentered{}78 [0\textperiodcentered{}60--0\textperiodcentered{}87] & 42 & 16 & 3 \\
MedSAM2 & box+scribble & 0\textperiodcentered{}66 [0\textperiodcentered{}43--0\textperiodcentered{}76] & 0\textperiodcentered{}67 [0\textperiodcentered{}40--0\textperiodcentered{}83] & 0\textperiodcentered{}75 [0\textperiodcentered{}51--0\textperiodcentered{}84] & 0\textperiodcentered{}80 [0\textperiodcentered{}70--0\textperiodcentered{}87] & 50 & 14 & 2 \\
SAM2 & point & 0\textperiodcentered{}11 [0\textperiodcentered{}02--0\textperiodcentered{}36] & 0\textperiodcentered{}37 [0\textperiodcentered{}11--0\textperiodcentered{}69] & 0\textperiodcentered{}46 [0\textperiodcentered{}22--0\textperiodcentered{}76] & 0\textperiodcentered{}69 [0\textperiodcentered{}38--0\textperiodcentered{}83] & 34 & 14 & 4 \\
SAM2 & scribble & 0\textperiodcentered{}17 [0\textperiodcentered{}04--0\textperiodcentered{}55] & 0\textperiodcentered{}64 [0\textperiodcentered{}37--0\textperiodcentered{}78] & 0\textperiodcentered{}69 [0\textperiodcentered{}48--0\textperiodcentered{}79] & 0\textperiodcentered{}77 [0\textperiodcentered{}67--0\textperiodcentered{}86] & 43 & 15 & 1 \\
SAM2 & box+point & 0\textperiodcentered{}26 [0\textperiodcentered{}09--0\textperiodcentered{}65] & 0\textperiodcentered{}56 [0\textperiodcentered{}16--0\textperiodcentered{}72] & 0\textperiodcentered{}58 [0\textperiodcentered{}25--0\textperiodcentered{}81] & 0\textperiodcentered{}80 [0\textperiodcentered{}73--0\textperiodcentered{}87] & 51 & 19 & 5 \\
SAM2 & box+scribble & 0\textperiodcentered{}26 [0\textperiodcentered{}09--0\textperiodcentered{}65] & 0\textperiodcentered{}67 [0\textperiodcentered{}44--0\textperiodcentered{}77] & 0\textperiodcentered{}71 [0\textperiodcentered{}55--0\textperiodcentered{}81] & 0\textperiodcentered{}82 [0\textperiodcentered{}75--0\textperiodcentered{}88] & 61 & 19 & 4 \\
\bottomrule
\end{tabular*}\fi
\par\smallskip\begin{minipage}{\linewidth}\normalsize DICE=Dice similarity coefficient. Median [IQR] of 100 cases after the initial prompt (prompt) and after 5 and 10 corrective interactions; cases stopped early (DICE \textgreater{}0\textperiodcentered{}95) carry their last value forward. Peak is the maximum DICE per case; the last three columns give the percentage of cases whose peak DICE reached the threshold.\end{minipage}
\end{table}
\begin{table}[htbp]
\centering
\caption{Interaction efficiency of the best-performing prompt configuration per model}\label{stab:efficiency}\addcontentsline{toc}{subsection}{\tablename~\thetable: Interaction efficiency of the best-performing prompt configuration per model}
\footnotesize
\sbox\tblbox{\begin{tabular}{llccccc}
\toprule
\textbf{Model} & \textbf{Prompt} & \textbf{\shortstack[c]{Reaching DICE \textgreater{}0\textperiodcentered{}90,\\n/N (\%)}} & \textbf{\shortstack[c]{At initial prompt,\\n/N (\%)}} & \textbf{\shortstack[c]{By interaction 5,\\n/N (\%)}} & \textbf{\shortstack[c]{Mean\\interactions}} & \textbf{\shortstack[c]{Cumulative inference time (s),\\median [IQR]}} \\
\midrule
nnInteractive & scribble & 92/100 (92\%) & 44/100 (44\%) & 82/100 (82\%) & 2\textperiodcentered{}5 & 0\textperiodcentered{}3 [0\textperiodcentered{}2--0\textperiodcentered{}7] \\
SAM3 & box+point & 25/100 (25\%) & 6/100 (6\%) & 21/100 (21\%) & 9\textperiodcentered{}0 & 34\textperiodcentered{}6 [13\textperiodcentered{}9--63\textperiodcentered{}8] \\
MedSAM2 & box+scribble & 14/100 (14\%) & 4/100 (4\%) & 8/100 (8\%) & 10\textperiodcentered{}0 & 20\textperiodcentered{}1 [6\textperiodcentered{}0--33\textperiodcentered{}6] \\
SAM2 & box+scribble & 19/100 (19\%) & 7/100 (7\%) & 18/100 (18\%) & 9\textperiodcentered{}2 & 22\textperiodcentered{}1 [11\textperiodcentered{}0--32\textperiodcentered{}7] \\
\bottomrule
\end{tabular}}
\ifdim\wd\tblbox>\linewidth\resizebox{\linewidth}{!}{\usebox\tblbox}\else
\begin{tabular*}{\linewidth}{@{\extracolsep{\fill}}llccccc@{}}
\toprule
\textbf{Model} & \textbf{Prompt} & \textbf{\shortstack[c]{Reaching DICE \textgreater{}0\textperiodcentered{}90,\\n/N (\%)}} & \textbf{\shortstack[c]{At initial prompt,\\n/N (\%)}} & \textbf{\shortstack[c]{By interaction 5,\\n/N (\%)}} & \textbf{\shortstack[c]{Mean\\interactions}} & \textbf{\shortstack[c]{Cumulative inference time (s),\\median [IQR]}} \\
\midrule
nnInteractive & scribble & 92/100 (92\%) & 44/100 (44\%) & 82/100 (82\%) & 2\textperiodcentered{}5 & 0\textperiodcentered{}3 [0\textperiodcentered{}2--0\textperiodcentered{}7] \\
SAM3 & box+point & 25/100 (25\%) & 6/100 (6\%) & 21/100 (21\%) & 9\textperiodcentered{}0 & 34\textperiodcentered{}6 [13\textperiodcentered{}9--63\textperiodcentered{}8] \\
MedSAM2 & box+scribble & 14/100 (14\%) & 4/100 (4\%) & 8/100 (8\%) & 10\textperiodcentered{}0 & 20\textperiodcentered{}1 [6\textperiodcentered{}0--33\textperiodcentered{}6] \\
SAM2 & box+scribble & 19/100 (19\%) & 7/100 (7\%) & 18/100 (18\%) & 9\textperiodcentered{}2 & 22\textperiodcentered{}1 [11\textperiodcentered{}0--32\textperiodcentered{}7] \\
\bottomrule
\end{tabular*}\fi
\par\smallskip\begin{minipage}{\linewidth}\normalsize Cases reaching DICE \textgreater{}0\textperiodcentered{}90 within the initial prompt and 10 corrective interactions, at the initial prompt alone, and by the fifth interaction. Mean interactions is the mean number of corrective interactions to first reach DICE \textgreater{}0\textperiodcentered{}90, with cases not reaching it counted as 11. Cumulative inference time is the time to first reach DICE \textgreater{}0\textperiodcentered{}90, among the cases that reached it.\end{minipage}
\end{table}
\begin{table}[htbp]
\centering
\caption{Sensitivity and precision of all 16 model--configuration combinations in the simulation study}\label{stab:sensprec}\addcontentsline{toc}{subsection}{\tablename~\thetable: Sensitivity and precision of all 16 model--configuration combinations in the simulation study}
\footnotesize
\sbox\tblbox{\begin{tabular}{llcccccc}
\toprule
\textbf{Model} & \textbf{Prompt} & \textbf{Sensitivity prompt} & \textbf{Sensitivity 5} & \textbf{Sensitivity 10} & \textbf{Precision prompt} & \textbf{Precision 5} & \textbf{Precision 10} \\
\midrule
nnInteractive & point & 0\textperiodcentered{}93 [0\textperiodcentered{}82--0\textperiodcentered{}98] & 0\textperiodcentered{}95 [0\textperiodcentered{}91--0\textperiodcentered{}96] & 0\textperiodcentered{}94 [0\textperiodcentered{}92--0\textperiodcentered{}96] & 0\textperiodcentered{}93 [0\textperiodcentered{}77--0\textperiodcentered{}97] & 0\textperiodcentered{}93 [0\textperiodcentered{}88--0\textperiodcentered{}95] & 0\textperiodcentered{}93 [0\textperiodcentered{}91--0\textperiodcentered{}95] \\
nnInteractive & scribble & 0\textperiodcentered{}94 [0\textperiodcentered{}85--0\textperiodcentered{}98] & 0\textperiodcentered{}95 [0\textperiodcentered{}92--0\textperiodcentered{}96] & 0\textperiodcentered{}95 [0\textperiodcentered{}93--0\textperiodcentered{}96] & 0\textperiodcentered{}93 [0\textperiodcentered{}80--0\textperiodcentered{}97] & 0\textperiodcentered{}94 [0\textperiodcentered{}91--0\textperiodcentered{}96] & 0\textperiodcentered{}94 [0\textperiodcentered{}93--0\textperiodcentered{}96] \\
nnInteractive & box+point & 0\textperiodcentered{}95 [0\textperiodcentered{}89--0\textperiodcentered{}98] & 0\textperiodcentered{}95 [0\textperiodcentered{}92--0\textperiodcentered{}97] & 0\textperiodcentered{}94 [0\textperiodcentered{}92--0\textperiodcentered{}96] & 0\textperiodcentered{}91 [0\textperiodcentered{}83--0\textperiodcentered{}95] & 0\textperiodcentered{}93 [0\textperiodcentered{}89--0\textperiodcentered{}95] & 0\textperiodcentered{}94 [0\textperiodcentered{}90--0\textperiodcentered{}95] \\
nnInteractive & box+scribble & 0\textperiodcentered{}95 [0\textperiodcentered{}89--0\textperiodcentered{}98] & 0\textperiodcentered{}94 [0\textperiodcentered{}91--0\textperiodcentered{}97] & 0\textperiodcentered{}95 [0\textperiodcentered{}92--0\textperiodcentered{}97] & 0\textperiodcentered{}91 [0\textperiodcentered{}82--0\textperiodcentered{}95] & 0\textperiodcentered{}94 [0\textperiodcentered{}90--0\textperiodcentered{}96] & 0\textperiodcentered{}94 [0\textperiodcentered{}93--0\textperiodcentered{}96] \\
SAM3 & point & 0\textperiodcentered{}92 [0\textperiodcentered{}84--0\textperiodcentered{}98] & 0\textperiodcentered{}78 [0\textperiodcentered{}61--0\textperiodcentered{}92] & 0\textperiodcentered{}81 [0\textperiodcentered{}63--0\textperiodcentered{}89] & 0\textperiodcentered{}18 [0\textperiodcentered{}04--0\textperiodcentered{}50] & 0\textperiodcentered{}61 [0\textperiodcentered{}21--0\textperiodcentered{}83] & 0\textperiodcentered{}73 [0\textperiodcentered{}41--0\textperiodcentered{}85] \\
SAM3 & scribble & 0\textperiodcentered{}82 [0\textperiodcentered{}50--0\textperiodcentered{}96] & 0\textperiodcentered{}68 [0\textperiodcentered{}50--0\textperiodcentered{}85] & 0\textperiodcentered{}67 [0\textperiodcentered{}45--0\textperiodcentered{}81] & 0\textperiodcentered{}14 [0\textperiodcentered{}05--0\textperiodcentered{}53] & 0\textperiodcentered{}63 [0\textperiodcentered{}29--0\textperiodcentered{}83] & 0\textperiodcentered{}70 [0\textperiodcentered{}54--0\textperiodcentered{}84] \\
SAM3 & box+point & 0\textperiodcentered{}89 [0\textperiodcentered{}78--0\textperiodcentered{}96] & 0\textperiodcentered{}80 [0\textperiodcentered{}69--0\textperiodcentered{}90] & 0\textperiodcentered{}82 [0\textperiodcentered{}72--0\textperiodcentered{}91] & 0\textperiodcentered{}34 [0\textperiodcentered{}11--0\textperiodcentered{}68] & 0\textperiodcentered{}68 [0\textperiodcentered{}31--0\textperiodcentered{}85] & 0\textperiodcentered{}75 [0\textperiodcentered{}47--0\textperiodcentered{}86] \\
SAM3 & box+scribble & 0\textperiodcentered{}89 [0\textperiodcentered{}78--0\textperiodcentered{}96] & 0\textperiodcentered{}77 [0\textperiodcentered{}59--0\textperiodcentered{}88] & 0\textperiodcentered{}76 [0\textperiodcentered{}63--0\textperiodcentered{}84] & 0\textperiodcentered{}34 [0\textperiodcentered{}11--0\textperiodcentered{}68] & 0\textperiodcentered{}75 [0\textperiodcentered{}56--0\textperiodcentered{}87] & 0\textperiodcentered{}77 [0\textperiodcentered{}63--0\textperiodcentered{}85] \\
MedSAM2 & point & 0\textperiodcentered{}65 [0\textperiodcentered{}36--0\textperiodcentered{}84] & 0\textperiodcentered{}57 [0\textperiodcentered{}30--0\textperiodcentered{}83] & 0\textperiodcentered{}66 [0\textperiodcentered{}44--0\textperiodcentered{}83] & 0\textperiodcentered{}71 [0\textperiodcentered{}18--0\textperiodcentered{}96] & 0\textperiodcentered{}70 [0\textperiodcentered{}40--0\textperiodcentered{}88] & 0\textperiodcentered{}70 [0\textperiodcentered{}38--0\textperiodcentered{}87] \\
MedSAM2 & scribble & 0\textperiodcentered{}53 [0\textperiodcentered{}27--0\textperiodcentered{}70] & 0\textperiodcentered{}48 [0\textperiodcentered{}16--0\textperiodcentered{}72] & 0\textperiodcentered{}68 [0\textperiodcentered{}37--0\textperiodcentered{}78] & 0\textperiodcentered{}79 [0\textperiodcentered{}26--0\textperiodcentered{}95] & 0\textperiodcentered{}81 [0\textperiodcentered{}66--0\textperiodcentered{}89] & 0\textperiodcentered{}78 [0\textperiodcentered{}65--0\textperiodcentered{}87] \\
MedSAM2 & box+point & 0\textperiodcentered{}67 [0\textperiodcentered{}55--0\textperiodcentered{}82] & 0\textperiodcentered{}69 [0\textperiodcentered{}47--0\textperiodcentered{}84] & 0\textperiodcentered{}71 [0\textperiodcentered{}50--0\textperiodcentered{}86] & 0\textperiodcentered{}81 [0\textperiodcentered{}36--0\textperiodcentered{}92] & 0\textperiodcentered{}72 [0\textperiodcentered{}34--0\textperiodcentered{}85] & 0\textperiodcentered{}73 [0\textperiodcentered{}51--0\textperiodcentered{}87] \\
MedSAM2 & box+scribble & 0\textperiodcentered{}67 [0\textperiodcentered{}55--0\textperiodcentered{}82] & 0\textperiodcentered{}65 [0\textperiodcentered{}34--0\textperiodcentered{}82] & 0\textperiodcentered{}75 [0\textperiodcentered{}44--0\textperiodcentered{}84] & 0\textperiodcentered{}81 [0\textperiodcentered{}36--0\textperiodcentered{}92] & 0\textperiodcentered{}83 [0\textperiodcentered{}75--0\textperiodcentered{}90] & 0\textperiodcentered{}80 [0\textperiodcentered{}68--0\textperiodcentered{}88] \\
SAM2 & point & 0\textperiodcentered{}96 [0\textperiodcentered{}82--1\textperiodcentered{}00] & 0\textperiodcentered{}65 [0\textperiodcentered{}31--0\textperiodcentered{}81] & 0\textperiodcentered{}64 [0\textperiodcentered{}37--0\textperiodcentered{}84] & 0\textperiodcentered{}06 [0\textperiodcentered{}01--0\textperiodcentered{}30] & 0\textperiodcentered{}30 [0\textperiodcentered{}07--0\textperiodcentered{}75] & 0\textperiodcentered{}41 [0\textperiodcentered{}18--0\textperiodcentered{}75] \\
SAM2 & scribble & 0\textperiodcentered{}84 [0\textperiodcentered{}59--0\textperiodcentered{}96] & 0\textperiodcentered{}69 [0\textperiodcentered{}53--0\textperiodcentered{}85] & 0\textperiodcentered{}71 [0\textperiodcentered{}59--0\textperiodcentered{}83] & 0\textperiodcentered{}11 [0\textperiodcentered{}02--0\textperiodcentered{}51] & 0\textperiodcentered{}67 [0\textperiodcentered{}39--0\textperiodcentered{}80] & 0\textperiodcentered{}70 [0\textperiodcentered{}49--0\textperiodcentered{}84] \\
SAM2 & box+point & 0\textperiodcentered{}90 [0\textperiodcentered{}78--0\textperiodcentered{}96] & 0\textperiodcentered{}68 [0\textperiodcentered{}53--0\textperiodcentered{}86] & 0\textperiodcentered{}70 [0\textperiodcentered{}55--0\textperiodcentered{}85] & 0\textperiodcentered{}16 [0\textperiodcentered{}05--0\textperiodcentered{}52] & 0\textperiodcentered{}59 [0\textperiodcentered{}11--0\textperiodcentered{}78] & 0\textperiodcentered{}51 [0\textperiodcentered{}17--0\textperiodcentered{}81] \\
SAM2 & box+scribble & 0\textperiodcentered{}90 [0\textperiodcentered{}78--0\textperiodcentered{}96] & 0\textperiodcentered{}75 [0\textperiodcentered{}54--0\textperiodcentered{}85] & 0\textperiodcentered{}75 [0\textperiodcentered{}60--0\textperiodcentered{}85] & 0\textperiodcentered{}16 [0\textperiodcentered{}05--0\textperiodcentered{}52] & 0\textperiodcentered{}72 [0\textperiodcentered{}61--0\textperiodcentered{}84] & 0\textperiodcentered{}73 [0\textperiodcentered{}53--0\textperiodcentered{}83] \\
\bottomrule
\end{tabular}}
\ifdim\wd\tblbox>\linewidth\resizebox{\linewidth}{!}{\usebox\tblbox}\else
\begin{tabular*}{\linewidth}{@{\extracolsep{\fill}}llcccccc@{}}
\toprule
\textbf{Model} & \textbf{Prompt} & \textbf{Sensitivity prompt} & \textbf{Sensitivity 5} & \textbf{Sensitivity 10} & \textbf{Precision prompt} & \textbf{Precision 5} & \textbf{Precision 10} \\
\midrule
nnInteractive & point & 0\textperiodcentered{}93 [0\textperiodcentered{}82--0\textperiodcentered{}98] & 0\textperiodcentered{}95 [0\textperiodcentered{}91--0\textperiodcentered{}96] & 0\textperiodcentered{}94 [0\textperiodcentered{}92--0\textperiodcentered{}96] & 0\textperiodcentered{}93 [0\textperiodcentered{}77--0\textperiodcentered{}97] & 0\textperiodcentered{}93 [0\textperiodcentered{}88--0\textperiodcentered{}95] & 0\textperiodcentered{}93 [0\textperiodcentered{}91--0\textperiodcentered{}95] \\
nnInteractive & scribble & 0\textperiodcentered{}94 [0\textperiodcentered{}85--0\textperiodcentered{}98] & 0\textperiodcentered{}95 [0\textperiodcentered{}92--0\textperiodcentered{}96] & 0\textperiodcentered{}95 [0\textperiodcentered{}93--0\textperiodcentered{}96] & 0\textperiodcentered{}93 [0\textperiodcentered{}80--0\textperiodcentered{}97] & 0\textperiodcentered{}94 [0\textperiodcentered{}91--0\textperiodcentered{}96] & 0\textperiodcentered{}94 [0\textperiodcentered{}93--0\textperiodcentered{}96] \\
nnInteractive & box+point & 0\textperiodcentered{}95 [0\textperiodcentered{}89--0\textperiodcentered{}98] & 0\textperiodcentered{}95 [0\textperiodcentered{}92--0\textperiodcentered{}97] & 0\textperiodcentered{}94 [0\textperiodcentered{}92--0\textperiodcentered{}96] & 0\textperiodcentered{}91 [0\textperiodcentered{}83--0\textperiodcentered{}95] & 0\textperiodcentered{}93 [0\textperiodcentered{}89--0\textperiodcentered{}95] & 0\textperiodcentered{}94 [0\textperiodcentered{}90--0\textperiodcentered{}95] \\
nnInteractive & box+scribble & 0\textperiodcentered{}95 [0\textperiodcentered{}89--0\textperiodcentered{}98] & 0\textperiodcentered{}94 [0\textperiodcentered{}91--0\textperiodcentered{}97] & 0\textperiodcentered{}95 [0\textperiodcentered{}92--0\textperiodcentered{}97] & 0\textperiodcentered{}91 [0\textperiodcentered{}82--0\textperiodcentered{}95] & 0\textperiodcentered{}94 [0\textperiodcentered{}90--0\textperiodcentered{}96] & 0\textperiodcentered{}94 [0\textperiodcentered{}93--0\textperiodcentered{}96] \\
SAM3 & point & 0\textperiodcentered{}92 [0\textperiodcentered{}84--0\textperiodcentered{}98] & 0\textperiodcentered{}78 [0\textperiodcentered{}61--0\textperiodcentered{}92] & 0\textperiodcentered{}81 [0\textperiodcentered{}63--0\textperiodcentered{}89] & 0\textperiodcentered{}18 [0\textperiodcentered{}04--0\textperiodcentered{}50] & 0\textperiodcentered{}61 [0\textperiodcentered{}21--0\textperiodcentered{}83] & 0\textperiodcentered{}73 [0\textperiodcentered{}41--0\textperiodcentered{}85] \\
SAM3 & scribble & 0\textperiodcentered{}82 [0\textperiodcentered{}50--0\textperiodcentered{}96] & 0\textperiodcentered{}68 [0\textperiodcentered{}50--0\textperiodcentered{}85] & 0\textperiodcentered{}67 [0\textperiodcentered{}45--0\textperiodcentered{}81] & 0\textperiodcentered{}14 [0\textperiodcentered{}05--0\textperiodcentered{}53] & 0\textperiodcentered{}63 [0\textperiodcentered{}29--0\textperiodcentered{}83] & 0\textperiodcentered{}70 [0\textperiodcentered{}54--0\textperiodcentered{}84] \\
SAM3 & box+point & 0\textperiodcentered{}89 [0\textperiodcentered{}78--0\textperiodcentered{}96] & 0\textperiodcentered{}80 [0\textperiodcentered{}69--0\textperiodcentered{}90] & 0\textperiodcentered{}82 [0\textperiodcentered{}72--0\textperiodcentered{}91] & 0\textperiodcentered{}34 [0\textperiodcentered{}11--0\textperiodcentered{}68] & 0\textperiodcentered{}68 [0\textperiodcentered{}31--0\textperiodcentered{}85] & 0\textperiodcentered{}75 [0\textperiodcentered{}47--0\textperiodcentered{}86] \\
SAM3 & box+scribble & 0\textperiodcentered{}89 [0\textperiodcentered{}78--0\textperiodcentered{}96] & 0\textperiodcentered{}77 [0\textperiodcentered{}59--0\textperiodcentered{}88] & 0\textperiodcentered{}76 [0\textperiodcentered{}63--0\textperiodcentered{}84] & 0\textperiodcentered{}34 [0\textperiodcentered{}11--0\textperiodcentered{}68] & 0\textperiodcentered{}75 [0\textperiodcentered{}56--0\textperiodcentered{}87] & 0\textperiodcentered{}77 [0\textperiodcentered{}63--0\textperiodcentered{}85] \\
MedSAM2 & point & 0\textperiodcentered{}65 [0\textperiodcentered{}36--0\textperiodcentered{}84] & 0\textperiodcentered{}57 [0\textperiodcentered{}30--0\textperiodcentered{}83] & 0\textperiodcentered{}66 [0\textperiodcentered{}44--0\textperiodcentered{}83] & 0\textperiodcentered{}71 [0\textperiodcentered{}18--0\textperiodcentered{}96] & 0\textperiodcentered{}70 [0\textperiodcentered{}40--0\textperiodcentered{}88] & 0\textperiodcentered{}70 [0\textperiodcentered{}38--0\textperiodcentered{}87] \\
MedSAM2 & scribble & 0\textperiodcentered{}53 [0\textperiodcentered{}27--0\textperiodcentered{}70] & 0\textperiodcentered{}48 [0\textperiodcentered{}16--0\textperiodcentered{}72] & 0\textperiodcentered{}68 [0\textperiodcentered{}37--0\textperiodcentered{}78] & 0\textperiodcentered{}79 [0\textperiodcentered{}26--0\textperiodcentered{}95] & 0\textperiodcentered{}81 [0\textperiodcentered{}66--0\textperiodcentered{}89] & 0\textperiodcentered{}78 [0\textperiodcentered{}65--0\textperiodcentered{}87] \\
MedSAM2 & box+point & 0\textperiodcentered{}67 [0\textperiodcentered{}55--0\textperiodcentered{}82] & 0\textperiodcentered{}69 [0\textperiodcentered{}47--0\textperiodcentered{}84] & 0\textperiodcentered{}71 [0\textperiodcentered{}50--0\textperiodcentered{}86] & 0\textperiodcentered{}81 [0\textperiodcentered{}36--0\textperiodcentered{}92] & 0\textperiodcentered{}72 [0\textperiodcentered{}34--0\textperiodcentered{}85] & 0\textperiodcentered{}73 [0\textperiodcentered{}51--0\textperiodcentered{}87] \\
MedSAM2 & box+scribble & 0\textperiodcentered{}67 [0\textperiodcentered{}55--0\textperiodcentered{}82] & 0\textperiodcentered{}65 [0\textperiodcentered{}34--0\textperiodcentered{}82] & 0\textperiodcentered{}75 [0\textperiodcentered{}44--0\textperiodcentered{}84] & 0\textperiodcentered{}81 [0\textperiodcentered{}36--0\textperiodcentered{}92] & 0\textperiodcentered{}83 [0\textperiodcentered{}75--0\textperiodcentered{}90] & 0\textperiodcentered{}80 [0\textperiodcentered{}68--0\textperiodcentered{}88] \\
SAM2 & point & 0\textperiodcentered{}96 [0\textperiodcentered{}82--1\textperiodcentered{}00] & 0\textperiodcentered{}65 [0\textperiodcentered{}31--0\textperiodcentered{}81] & 0\textperiodcentered{}64 [0\textperiodcentered{}37--0\textperiodcentered{}84] & 0\textperiodcentered{}06 [0\textperiodcentered{}01--0\textperiodcentered{}30] & 0\textperiodcentered{}30 [0\textperiodcentered{}07--0\textperiodcentered{}75] & 0\textperiodcentered{}41 [0\textperiodcentered{}18--0\textperiodcentered{}75] \\
SAM2 & scribble & 0\textperiodcentered{}84 [0\textperiodcentered{}59--0\textperiodcentered{}96] & 0\textperiodcentered{}69 [0\textperiodcentered{}53--0\textperiodcentered{}85] & 0\textperiodcentered{}71 [0\textperiodcentered{}59--0\textperiodcentered{}83] & 0\textperiodcentered{}11 [0\textperiodcentered{}02--0\textperiodcentered{}51] & 0\textperiodcentered{}67 [0\textperiodcentered{}39--0\textperiodcentered{}80] & 0\textperiodcentered{}70 [0\textperiodcentered{}49--0\textperiodcentered{}84] \\
SAM2 & box+point & 0\textperiodcentered{}90 [0\textperiodcentered{}78--0\textperiodcentered{}96] & 0\textperiodcentered{}68 [0\textperiodcentered{}53--0\textperiodcentered{}86] & 0\textperiodcentered{}70 [0\textperiodcentered{}55--0\textperiodcentered{}85] & 0\textperiodcentered{}16 [0\textperiodcentered{}05--0\textperiodcentered{}52] & 0\textperiodcentered{}59 [0\textperiodcentered{}11--0\textperiodcentered{}78] & 0\textperiodcentered{}51 [0\textperiodcentered{}17--0\textperiodcentered{}81] \\
SAM2 & box+scribble & 0\textperiodcentered{}90 [0\textperiodcentered{}78--0\textperiodcentered{}96] & 0\textperiodcentered{}75 [0\textperiodcentered{}54--0\textperiodcentered{}85] & 0\textperiodcentered{}75 [0\textperiodcentered{}60--0\textperiodcentered{}85] & 0\textperiodcentered{}16 [0\textperiodcentered{}05--0\textperiodcentered{}52] & 0\textperiodcentered{}72 [0\textperiodcentered{}61--0\textperiodcentered{}84] & 0\textperiodcentered{}73 [0\textperiodcentered{}53--0\textperiodcentered{}83] \\
\bottomrule
\end{tabular*}\fi
\par\smallskip\begin{minipage}{\linewidth}\normalsize Median [IQR] of 100 cases after the initial prompt (prompt) and after 5 and 10 corrective interactions. Sensitivity falls with undersegmentation, precision with oversegmentation.\end{minipage}
\end{table}
\begin{table}[htbp]
\centering
\caption{Inference time per prompt and total inference time of all 16 model--configuration combinations in the simulation study}\label{stab:latency}\addcontentsline{toc}{subsection}{\tablename~\thetable: Inference time per prompt and total inference time of all 16 model--configuration combinations in the simulation study}
\footnotesize
\sbox\tblbox{\begin{tabular}{llccc}
\toprule
\textbf{Model} & \textbf{Prompt} & \textbf{Initial prompt (s)} & \textbf{Per correction (s)} & \textbf{Total, 10 interactions (s)} \\
\midrule
nnInteractive & point & 0\textperiodcentered{}2 [0\textperiodcentered{}1--0\textperiodcentered{}2] & 0\textperiodcentered{}1 [0\textperiodcentered{}1--0\textperiodcentered{}2] & 1\textperiodcentered{}4 \\
nnInteractive & scribble & 0\textperiodcentered{}2 [0\textperiodcentered{}1--0\textperiodcentered{}2] & 0\textperiodcentered{}1 [0\textperiodcentered{}1--0\textperiodcentered{}1] & 1\textperiodcentered{}3 \\
nnInteractive & box+point & 0\textperiodcentered{}2 [0\textperiodcentered{}1--0\textperiodcentered{}2] & 0\textperiodcentered{}1 [0\textperiodcentered{}1--0\textperiodcentered{}2] & 1\textperiodcentered{}4 \\
nnInteractive & box+scribble & 0\textperiodcentered{}2 [0\textperiodcentered{}1--0\textperiodcentered{}2] & 0\textperiodcentered{}1 [0\textperiodcentered{}1--0\textperiodcentered{}2] & 1\textperiodcentered{}3 \\
SAM3 & point & 13\textperiodcentered{}6 [5\textperiodcentered{}0--18\textperiodcentered{}9] & 12\textperiodcentered{}4 [4\textperiodcentered{}9--17\textperiodcentered{}6] & 130\textperiodcentered{}5 \\
SAM3 & scribble & 13\textperiodcentered{}7 [5\textperiodcentered{}1--19\textperiodcentered{}1] & 12\textperiodcentered{}7 [5\textperiodcentered{}0--17\textperiodcentered{}7] & 140\textperiodcentered{}5 \\
SAM3 & box+point & 13\textperiodcentered{}8 [5\textperiodcentered{}0--18\textperiodcentered{}9] & 12\textperiodcentered{}6 [5\textperiodcentered{}0--17\textperiodcentered{}8] & 131\textperiodcentered{}3 \\
SAM3 & box+scribble & 13\textperiodcentered{}8 [5\textperiodcentered{}1--19\textperiodcentered{}1] & 12\textperiodcentered{}8 [5\textperiodcentered{}1--18\textperiodcentered{}0] & 133\textperiodcentered{}1 \\
MedSAM2 & point & 15\textperiodcentered{}8 [8\textperiodcentered{}0--45\textperiodcentered{}9] & 3\textperiodcentered{}8 [1\textperiodcentered{}3--6\textperiodcentered{}7] & 55\textperiodcentered{}8 \\
MedSAM2 & scribble & 16\textperiodcentered{}7 [8\textperiodcentered{}5--44\textperiodcentered{}6] & 3\textperiodcentered{}9 [1\textperiodcentered{}3--6\textperiodcentered{}2] & 60\textperiodcentered{}8 \\
MedSAM2 & box+point & 4\textperiodcentered{}8 [1\textperiodcentered{}7--6\textperiodcentered{}7] & 3\textperiodcentered{}1 [1\textperiodcentered{}1--4\textperiodcentered{}4] & 35\textperiodcentered{}2 \\
MedSAM2 & box+scribble & 4\textperiodcentered{}8 [1\textperiodcentered{}8--6\textperiodcentered{}5] & 3\textperiodcentered{}1 [1\textperiodcentered{}2--4\textperiodcentered{}4] & 35\textperiodcentered{}5 \\
SAM2 & point & 5\textperiodcentered{}6 [2\textperiodcentered{}1--9\textperiodcentered{}7] & 3\textperiodcentered{}6 [1\textperiodcentered{}3--5\textperiodcentered{}5] & 42\textperiodcentered{}1 \\
SAM2 & scribble & 6\textperiodcentered{}2 [2\textperiodcentered{}0--22\textperiodcentered{}6] & 3\textperiodcentered{}8 [1\textperiodcentered{}2--5\textperiodcentered{}9] & 48\textperiodcentered{}0 \\
SAM2 & box+point & 17\textperiodcentered{}8 [8\textperiodcentered{}1--27\textperiodcentered{}3] & 4\textperiodcentered{}7 [2\textperiodcentered{}0--7\textperiodcentered{}4] & 65\textperiodcentered{}6 \\
SAM2 & box+scribble & 18\textperiodcentered{}1 [7\textperiodcentered{}2--28\textperiodcentered{}0] & 4\textperiodcentered{}5 [2\textperiodcentered{}0--7\textperiodcentered{}3] & 65\textperiodcentered{}6 \\
\bottomrule
\end{tabular}}
\ifdim\wd\tblbox>\linewidth\resizebox{\linewidth}{!}{\usebox\tblbox}\else
\begin{tabular*}{\linewidth}{@{\extracolsep{\fill}}llccc@{}}
\toprule
\textbf{Model} & \textbf{Prompt} & \textbf{Initial prompt (s)} & \textbf{Per correction (s)} & \textbf{Total, 10 interactions (s)} \\
\midrule
nnInteractive & point & 0\textperiodcentered{}2 [0\textperiodcentered{}1--0\textperiodcentered{}2] & 0\textperiodcentered{}1 [0\textperiodcentered{}1--0\textperiodcentered{}2] & 1\textperiodcentered{}4 \\
nnInteractive & scribble & 0\textperiodcentered{}2 [0\textperiodcentered{}1--0\textperiodcentered{}2] & 0\textperiodcentered{}1 [0\textperiodcentered{}1--0\textperiodcentered{}1] & 1\textperiodcentered{}3 \\
nnInteractive & box+point & 0\textperiodcentered{}2 [0\textperiodcentered{}1--0\textperiodcentered{}2] & 0\textperiodcentered{}1 [0\textperiodcentered{}1--0\textperiodcentered{}2] & 1\textperiodcentered{}4 \\
nnInteractive & box+scribble & 0\textperiodcentered{}2 [0\textperiodcentered{}1--0\textperiodcentered{}2] & 0\textperiodcentered{}1 [0\textperiodcentered{}1--0\textperiodcentered{}2] & 1\textperiodcentered{}3 \\
SAM3 & point & 13\textperiodcentered{}6 [5\textperiodcentered{}0--18\textperiodcentered{}9] & 12\textperiodcentered{}4 [4\textperiodcentered{}9--17\textperiodcentered{}6] & 130\textperiodcentered{}5 \\
SAM3 & scribble & 13\textperiodcentered{}7 [5\textperiodcentered{}1--19\textperiodcentered{}1] & 12\textperiodcentered{}7 [5\textperiodcentered{}0--17\textperiodcentered{}7] & 140\textperiodcentered{}5 \\
SAM3 & box+point & 13\textperiodcentered{}8 [5\textperiodcentered{}0--18\textperiodcentered{}9] & 12\textperiodcentered{}6 [5\textperiodcentered{}0--17\textperiodcentered{}8] & 131\textperiodcentered{}3 \\
SAM3 & box+scribble & 13\textperiodcentered{}8 [5\textperiodcentered{}1--19\textperiodcentered{}1] & 12\textperiodcentered{}8 [5\textperiodcentered{}1--18\textperiodcentered{}0] & 133\textperiodcentered{}1 \\
MedSAM2 & point & 15\textperiodcentered{}8 [8\textperiodcentered{}0--45\textperiodcentered{}9] & 3\textperiodcentered{}8 [1\textperiodcentered{}3--6\textperiodcentered{}7] & 55\textperiodcentered{}8 \\
MedSAM2 & scribble & 16\textperiodcentered{}7 [8\textperiodcentered{}5--44\textperiodcentered{}6] & 3\textperiodcentered{}9 [1\textperiodcentered{}3--6\textperiodcentered{}2] & 60\textperiodcentered{}8 \\
MedSAM2 & box+point & 4\textperiodcentered{}8 [1\textperiodcentered{}7--6\textperiodcentered{}7] & 3\textperiodcentered{}1 [1\textperiodcentered{}1--4\textperiodcentered{}4] & 35\textperiodcentered{}2 \\
MedSAM2 & box+scribble & 4\textperiodcentered{}8 [1\textperiodcentered{}8--6\textperiodcentered{}5] & 3\textperiodcentered{}1 [1\textperiodcentered{}2--4\textperiodcentered{}4] & 35\textperiodcentered{}5 \\
SAM2 & point & 5\textperiodcentered{}6 [2\textperiodcentered{}1--9\textperiodcentered{}7] & 3\textperiodcentered{}6 [1\textperiodcentered{}3--5\textperiodcentered{}5] & 42\textperiodcentered{}1 \\
SAM2 & scribble & 6\textperiodcentered{}2 [2\textperiodcentered{}0--22\textperiodcentered{}6] & 3\textperiodcentered{}8 [1\textperiodcentered{}2--5\textperiodcentered{}9] & 48\textperiodcentered{}0 \\
SAM2 & box+point & 17\textperiodcentered{}8 [8\textperiodcentered{}1--27\textperiodcentered{}3] & 4\textperiodcentered{}7 [2\textperiodcentered{}0--7\textperiodcentered{}4] & 65\textperiodcentered{}6 \\
SAM2 & box+scribble & 18\textperiodcentered{}1 [7\textperiodcentered{}2--28\textperiodcentered{}0] & 4\textperiodcentered{}5 [2\textperiodcentered{}0--7\textperiodcentered{}3] & 65\textperiodcentered{}6 \\
\bottomrule
\end{tabular*}\fi
\par\smallskip\begin{minipage}{\linewidth}\normalsize Median [IQR] inference time per prompt across 100 cases on a workstation equipped with an AMD Ryzen Threadripper PRO 5975WX CPU and a single NVIDIA RTX A6000 GPU; total is the median cumulative time for the initial prompt plus 10 corrective interactions.\end{minipage}
\end{table}
\begin{table}[htbp]
\centering
\caption{Inter-reader reproducibility in the multi-reader validation}\label{stab:reproducibility}\addcontentsline{toc}{subsection}{\tablename~\thetable: Inter-reader reproducibility in the multi-reader validation}
\footnotesize
\sbox\tblbox{\begin{tabular}{lc}
\toprule
\textbf{Metric} & \textbf{Value} \\
\midrule
Inter-reader DICE, per-case median of 66 reader pairs, median [IQR] & 0\textperiodcentered{}93 [0\textperiodcentered{}90--0\textperiodcentered{}96] \\
Inter-reader DICE, all 6600 reader pairs pooled, median [IQR] & 0\textperiodcentered{}93 [0\textperiodcentered{}89--0\textperiodcentered{}96] \\
Lowest per-case inter-reader DICE & 0\textperiodcentered{}68 \\
Cases with per-case inter-reader DICE \textless{}0\textperiodcentered{}80 & 2 of 100 \\
ICC(2,1), log-transformed tumour volume & 0\textperiodcentered{}997 \\
ICC(2,1), raw tumour volume & 0\textperiodcentered{}999 \\
Per-case coefficient of variation of volume across readers, median [IQR] & 8\textperiodcentered{}2\% [4\textperiodcentered{}6--12\textperiodcentered{}3] \\
Relative volume error versus ground truth, median [IQR] & --1\textperiodcentered{}0\% [--7\textperiodcentered{}6 to 6\textperiodcentered{}0] \\
Segmentations with absolute volume error \textless{}10\% & 63\textperiodcentered{}2\% \\
DICE SD between cases & 0\textperiodcentered{}054 \\
DICE SD between readers & 0\textperiodcentered{}008 \\
DICE SD residual (case $\times$ reader) & 0\textperiodcentered{}028 \\
Between-reader share of total DICE variance & 1\textperiodcentered{}7\% \\
\bottomrule
\end{tabular}}
\ifdim\wd\tblbox>\linewidth\resizebox{\linewidth}{!}{\usebox\tblbox}\else
\begin{tabular*}{\linewidth}{@{\extracolsep{\fill}}lc@{}}
\toprule
\textbf{Metric} & \textbf{Value} \\
\midrule
Inter-reader DICE, per-case median of 66 reader pairs, median [IQR] & 0\textperiodcentered{}93 [0\textperiodcentered{}90--0\textperiodcentered{}96] \\
Inter-reader DICE, all 6600 reader pairs pooled, median [IQR] & 0\textperiodcentered{}93 [0\textperiodcentered{}89--0\textperiodcentered{}96] \\
Lowest per-case inter-reader DICE & 0\textperiodcentered{}68 \\
Cases with per-case inter-reader DICE \textless{}0\textperiodcentered{}80 & 2 of 100 \\
ICC(2,1), log-transformed tumour volume & 0\textperiodcentered{}997 \\
ICC(2,1), raw tumour volume & 0\textperiodcentered{}999 \\
Per-case coefficient of variation of volume across readers, median [IQR] & 8\textperiodcentered{}2\% [4\textperiodcentered{}6--12\textperiodcentered{}3] \\
Relative volume error versus ground truth, median [IQR] & --1\textperiodcentered{}0\% [--7\textperiodcentered{}6 to 6\textperiodcentered{}0] \\
Segmentations with absolute volume error \textless{}10\% & 63\textperiodcentered{}2\% \\
DICE SD between cases & 0\textperiodcentered{}054 \\
DICE SD between readers & 0\textperiodcentered{}008 \\
DICE SD residual (case $\times$ reader) & 0\textperiodcentered{}028 \\
Between-reader share of total DICE variance & 1\textperiodcentered{}7\% \\
\bottomrule
\end{tabular*}\fi
\par\smallskip\begin{minipage}{\linewidth}\normalsize 12 radiologists, 100 cases, 1200 segmentations. Inter-reader DICE is the overlap between the final segmentations of two radiologists, computed for all 66 pairs of radiologists in every case. ICC=intraclass correlation coefficient (two-way random effects, absolute agreement, single measures). Variance components of DICE are from a two-way random-effects model.\end{minipage}
\end{table}
\begin{landscape}
\begin{table}[htbp]
\centering
\caption{Results per radiologist in the multi-reader validation}\label{stab:readers}\addcontentsline{toc}{subsection}{\tablename~\thetable: Results per radiologist in the multi-reader validation}
\footnotesize
\sbox\tblbox{\begin{tabular}{lcccccccccc}
\toprule
\textbf{Reader} & \textbf{Segmentations} & \textbf{Final DICE} & \textbf{Inter-reader DICE} & \textbf{DICE \textgreater{}0\textperiodcentered{}90 (\%)} & \textbf{DICE \textgreater{}0\textperiodcentered{}80 (\%)} & \textbf{Corrective prompts} & \textbf{Session time (s)} & \textbf{Reader interaction (s)} & \textbf{Inference per case (s)} & \textbf{Round-trip per prompt (s)} \\
\midrule
R1 & 100 & 0\textperiodcentered{}90 [0\textperiodcentered{}85--0\textperiodcentered{}95] & 0\textperiodcentered{}93 [0\textperiodcentered{}88--0\textperiodcentered{}96] & 50 & 88 & 0 [0--1] & 3\textperiodcentered{}7 [2\textperiodcentered{}8--6\textperiodcentered{}4] & 3\textperiodcentered{}2 [2\textperiodcentered{}4--4\textperiodcentered{}9] & 0\textperiodcentered{}5 [0\textperiodcentered{}3--0\textperiodcentered{}8] & 0\textperiodcentered{}3 [0\textperiodcentered{}2--0\textperiodcentered{}4] \\
R2 & 100 & 0\textperiodcentered{}90 [0\textperiodcentered{}86--0\textperiodcentered{}95] & 0\textperiodcentered{}93 [0\textperiodcentered{}88--0\textperiodcentered{}96] & 48 & 99 & 0 [0--1] & 6\textperiodcentered{}1 [4\textperiodcentered{}7--10\textperiodcentered{}2] & 4\textperiodcentered{}8 [3\textperiodcentered{}8--8\textperiodcentered{}2] & 0\textperiodcentered{}9 [0\textperiodcentered{}7--1\textperiodcentered{}6] & 0\textperiodcentered{}6 [0\textperiodcentered{}6--0\textperiodcentered{}8] \\
R3 & 100 & 0\textperiodcentered{}91 [0\textperiodcentered{}88--0\textperiodcentered{}95] & 0\textperiodcentered{}94 [0\textperiodcentered{}89--0\textperiodcentered{}96] & 60 & 97 & 0 [0--2] & 6\textperiodcentered{}3 [3\textperiodcentered{}8--10\textperiodcentered{}4] & 6\textperiodcentered{}0 [3\textperiodcentered{}5--9\textperiodcentered{}7] & 0\textperiodcentered{}4 [0\textperiodcentered{}2--0\textperiodcentered{}8] & 0\textperiodcentered{}2 [0\textperiodcentered{}2--0\textperiodcentered{}2] \\
R4 & 100 & 0\textperiodcentered{}91 [0\textperiodcentered{}88--0\textperiodcentered{}95] & 0\textperiodcentered{}93 [0\textperiodcentered{}88--0\textperiodcentered{}96] & 63 & 97 & 0 [0--2] & 12\textperiodcentered{}3 [5\textperiodcentered{}8--22\textperiodcentered{}6] & 11\textperiodcentered{}7 [4\textperiodcentered{}8--20\textperiodcentered{}6] & 0\textperiodcentered{}9 [0\textperiodcentered{}4--1\textperiodcentered{}6] & 0\textperiodcentered{}3 [0\textperiodcentered{}3--0\textperiodcentered{}5] \\
R5 & 100 & 0\textperiodcentered{}92 [0\textperiodcentered{}87--0\textperiodcentered{}94] & 0\textperiodcentered{}93 [0\textperiodcentered{}89--0\textperiodcentered{}96] & 67 & 97 & 1 [0--2] & 13\textperiodcentered{}5 [8\textperiodcentered{}8--22\textperiodcentered{}3] & 11\textperiodcentered{}7 [7\textperiodcentered{}4--19\textperiodcentered{}1] & 1\textperiodcentered{}5 [0\textperiodcentered{}8--2\textperiodcentered{}6] & 0\textperiodcentered{}7 [0\textperiodcentered{}6--0\textperiodcentered{}8] \\
R6 & 100 & 0\textperiodcentered{}91 [0\textperiodcentered{}87--0\textperiodcentered{}95] & 0\textperiodcentered{}93 [0\textperiodcentered{}89--0\textperiodcentered{}96] & 65 & 100 & 1 [0--2] & 15\textperiodcentered{}5 [9\textperiodcentered{}0--25\textperiodcentered{}1] & 13\textperiodcentered{}6 [8\textperiodcentered{}3--22\textperiodcentered{}2] & 1\textperiodcentered{}5 [0\textperiodcentered{}9--3\textperiodcentered{}1] & 0\textperiodcentered{}7 [0\textperiodcentered{}6--0\textperiodcentered{}9] \\
R7 & 100 & 0\textperiodcentered{}91 [0\textperiodcentered{}87--0\textperiodcentered{}94] & 0\textperiodcentered{}93 [0\textperiodcentered{}88--0\textperiodcentered{}96] & 55 & 92 & 0 [0--2] & 17\textperiodcentered{}3 [9\textperiodcentered{}4--36\textperiodcentered{}4] & 16\textperiodcentered{}7 [8\textperiodcentered{}9--34\textperiodcentered{}7] & 0\textperiodcentered{}7 [0\textperiodcentered{}3--1\textperiodcentered{}5] & 0\textperiodcentered{}2 [0\textperiodcentered{}2--0\textperiodcentered{}4] \\
R8 & 100 & 0\textperiodcentered{}92 [0\textperiodcentered{}87--0\textperiodcentered{}95] & 0\textperiodcentered{}93 [0\textperiodcentered{}88--0\textperiodcentered{}96] & 61 & 95 & 2 [0--5] & 22\textperiodcentered{}5 [10\textperiodcentered{}6--45\textperiodcentered{}0] & 20\textperiodcentered{}1 [9\textperiodcentered{}6--39\textperiodcentered{}5] & 2\textperiodcentered{}1 [0\textperiodcentered{}9--5\textperiodcentered{}4] & 0\textperiodcentered{}2 [0\textperiodcentered{}2--0\textperiodcentered{}5] \\
R9 & 100 & 0\textperiodcentered{}91 [0\textperiodcentered{}88--0\textperiodcentered{}95] & 0\textperiodcentered{}93 [0\textperiodcentered{}89--0\textperiodcentered{}97] & 61 & 94 & 2 [0--4] & 23\textperiodcentered{}4 [13\textperiodcentered{}3--38\textperiodcentered{}9] & 22\textperiodcentered{}5 [12\textperiodcentered{}8--35\textperiodcentered{}7] & 1\textperiodcentered{}1 [0\textperiodcentered{}5--2\textperiodcentered{}7] & 0\textperiodcentered{}3 [0\textperiodcentered{}2--0\textperiodcentered{}4] \\
R10 & 100 & 0\textperiodcentered{}92 [0\textperiodcentered{}87--0\textperiodcentered{}96] & 0\textperiodcentered{}93 [0\textperiodcentered{}88--0\textperiodcentered{}96] & 60 & 92 & 2 [1--4] & 24\textperiodcentered{}0 [18\textperiodcentered{}5--35\textperiodcentered{}4] & 20\textperiodcentered{}8 [15\textperiodcentered{}4--28\textperiodcentered{}5] & 3\textperiodcentered{}1 [1\textperiodcentered{}9--6\textperiodcentered{}3] & 0\textperiodcentered{}6 [0\textperiodcentered{}6--0\textperiodcentered{}8] \\
R11 & 100 & 0\textperiodcentered{}92 [0\textperiodcentered{}90--0\textperiodcentered{}96] & 0\textperiodcentered{}94 [0\textperiodcentered{}90--0\textperiodcentered{}97] & 75 & 99 & 2 [0--5] & 24\textperiodcentered{}9 [14\textperiodcentered{}1--41\textperiodcentered{}3] & 22\textperiodcentered{}3 [13\textperiodcentered{}2--36\textperiodcentered{}2] & 2\textperiodcentered{}2 [1\textperiodcentered{}0--5\textperiodcentered{}5] & 0\textperiodcentered{}4 [0\textperiodcentered{}4--0\textperiodcentered{}5] \\
R12 & 100 & 0\textperiodcentered{}93 [0\textperiodcentered{}90--0\textperiodcentered{}96] & 0\textperiodcentered{}93 [0\textperiodcentered{}88--0\textperiodcentered{}96] & 78 & 96 & 8 [4--15] & 63\textperiodcentered{}8 [42\textperiodcentered{}5--105\textperiodcentered{}5] & 57\textperiodcentered{}7 [35\textperiodcentered{}7--87\textperiodcentered{}9] & 6\textperiodcentered{}4 [3\textperiodcentered{}0--14\textperiodcentered{}8] & 0\textperiodcentered{}4 [0\textperiodcentered{}3--0\textperiodcentered{}5] \\
\textbf{All} & \textbf{1200} & \textbf{0\textperiodcentered{}91 [0\textperiodcentered{}87--0\textperiodcentered{}95]} & \textbf{0\textperiodcentered{}93 [0\textperiodcentered{}89--0\textperiodcentered{}96]} & \textbf{61\textperiodcentered{}9} & \textbf{95\textperiodcentered{}5} & \textbf{1 [0--3]} & \textbf{15\textperiodcentered{}1 [7\textperiodcentered{}4--33\textperiodcentered{}6]} & \textbf{13\textperiodcentered{}5 [6\textperiodcentered{}4--29\textperiodcentered{}5]} & \textbf{1\textperiodcentered{}3 [0\textperiodcentered{}6--3\textperiodcentered{}1]} & \textbf{0\textperiodcentered{}4 [0\textperiodcentered{}3--0\textperiodcentered{}6]} \\
\bottomrule
\end{tabular}}
\ifdim\wd\tblbox>\linewidth\resizebox{\linewidth}{!}{\usebox\tblbox}\else
\begin{tabular*}{\linewidth}{@{\extracolsep{\fill}}lcccccccccc@{}}
\toprule
\textbf{Reader} & \textbf{Segmentations} & \textbf{Final DICE} & \textbf{Inter-reader DICE} & \textbf{DICE \textgreater{}0\textperiodcentered{}90 (\%)} & \textbf{DICE \textgreater{}0\textperiodcentered{}80 (\%)} & \textbf{Corrective prompts} & \textbf{Session time (s)} & \textbf{Reader interaction (s)} & \textbf{Inference per case (s)} & \textbf{Round-trip per prompt (s)} \\
\midrule
R1 & 100 & 0\textperiodcentered{}90 [0\textperiodcentered{}85--0\textperiodcentered{}95] & 0\textperiodcentered{}93 [0\textperiodcentered{}88--0\textperiodcentered{}96] & 50 & 88 & 0 [0--1] & 3\textperiodcentered{}7 [2\textperiodcentered{}8--6\textperiodcentered{}4] & 3\textperiodcentered{}2 [2\textperiodcentered{}4--4\textperiodcentered{}9] & 0\textperiodcentered{}5 [0\textperiodcentered{}3--0\textperiodcentered{}8] & 0\textperiodcentered{}3 [0\textperiodcentered{}2--0\textperiodcentered{}4] \\
R2 & 100 & 0\textperiodcentered{}90 [0\textperiodcentered{}86--0\textperiodcentered{}95] & 0\textperiodcentered{}93 [0\textperiodcentered{}88--0\textperiodcentered{}96] & 48 & 99 & 0 [0--1] & 6\textperiodcentered{}1 [4\textperiodcentered{}7--10\textperiodcentered{}2] & 4\textperiodcentered{}8 [3\textperiodcentered{}8--8\textperiodcentered{}2] & 0\textperiodcentered{}9 [0\textperiodcentered{}7--1\textperiodcentered{}6] & 0\textperiodcentered{}6 [0\textperiodcentered{}6--0\textperiodcentered{}8] \\
R3 & 100 & 0\textperiodcentered{}91 [0\textperiodcentered{}88--0\textperiodcentered{}95] & 0\textperiodcentered{}94 [0\textperiodcentered{}89--0\textperiodcentered{}96] & 60 & 97 & 0 [0--2] & 6\textperiodcentered{}3 [3\textperiodcentered{}8--10\textperiodcentered{}4] & 6\textperiodcentered{}0 [3\textperiodcentered{}5--9\textperiodcentered{}7] & 0\textperiodcentered{}4 [0\textperiodcentered{}2--0\textperiodcentered{}8] & 0\textperiodcentered{}2 [0\textperiodcentered{}2--0\textperiodcentered{}2] \\
R4 & 100 & 0\textperiodcentered{}91 [0\textperiodcentered{}88--0\textperiodcentered{}95] & 0\textperiodcentered{}93 [0\textperiodcentered{}88--0\textperiodcentered{}96] & 63 & 97 & 0 [0--2] & 12\textperiodcentered{}3 [5\textperiodcentered{}8--22\textperiodcentered{}6] & 11\textperiodcentered{}7 [4\textperiodcentered{}8--20\textperiodcentered{}6] & 0\textperiodcentered{}9 [0\textperiodcentered{}4--1\textperiodcentered{}6] & 0\textperiodcentered{}3 [0\textperiodcentered{}3--0\textperiodcentered{}5] \\
R5 & 100 & 0\textperiodcentered{}92 [0\textperiodcentered{}87--0\textperiodcentered{}94] & 0\textperiodcentered{}93 [0\textperiodcentered{}89--0\textperiodcentered{}96] & 67 & 97 & 1 [0--2] & 13\textperiodcentered{}5 [8\textperiodcentered{}8--22\textperiodcentered{}3] & 11\textperiodcentered{}7 [7\textperiodcentered{}4--19\textperiodcentered{}1] & 1\textperiodcentered{}5 [0\textperiodcentered{}8--2\textperiodcentered{}6] & 0\textperiodcentered{}7 [0\textperiodcentered{}6--0\textperiodcentered{}8] \\
R6 & 100 & 0\textperiodcentered{}91 [0\textperiodcentered{}87--0\textperiodcentered{}95] & 0\textperiodcentered{}93 [0\textperiodcentered{}89--0\textperiodcentered{}96] & 65 & 100 & 1 [0--2] & 15\textperiodcentered{}5 [9\textperiodcentered{}0--25\textperiodcentered{}1] & 13\textperiodcentered{}6 [8\textperiodcentered{}3--22\textperiodcentered{}2] & 1\textperiodcentered{}5 [0\textperiodcentered{}9--3\textperiodcentered{}1] & 0\textperiodcentered{}7 [0\textperiodcentered{}6--0\textperiodcentered{}9] \\
R7 & 100 & 0\textperiodcentered{}91 [0\textperiodcentered{}87--0\textperiodcentered{}94] & 0\textperiodcentered{}93 [0\textperiodcentered{}88--0\textperiodcentered{}96] & 55 & 92 & 0 [0--2] & 17\textperiodcentered{}3 [9\textperiodcentered{}4--36\textperiodcentered{}4] & 16\textperiodcentered{}7 [8\textperiodcentered{}9--34\textperiodcentered{}7] & 0\textperiodcentered{}7 [0\textperiodcentered{}3--1\textperiodcentered{}5] & 0\textperiodcentered{}2 [0\textperiodcentered{}2--0\textperiodcentered{}4] \\
R8 & 100 & 0\textperiodcentered{}92 [0\textperiodcentered{}87--0\textperiodcentered{}95] & 0\textperiodcentered{}93 [0\textperiodcentered{}88--0\textperiodcentered{}96] & 61 & 95 & 2 [0--5] & 22\textperiodcentered{}5 [10\textperiodcentered{}6--45\textperiodcentered{}0] & 20\textperiodcentered{}1 [9\textperiodcentered{}6--39\textperiodcentered{}5] & 2\textperiodcentered{}1 [0\textperiodcentered{}9--5\textperiodcentered{}4] & 0\textperiodcentered{}2 [0\textperiodcentered{}2--0\textperiodcentered{}5] \\
R9 & 100 & 0\textperiodcentered{}91 [0\textperiodcentered{}88--0\textperiodcentered{}95] & 0\textperiodcentered{}93 [0\textperiodcentered{}89--0\textperiodcentered{}97] & 61 & 94 & 2 [0--4] & 23\textperiodcentered{}4 [13\textperiodcentered{}3--38\textperiodcentered{}9] & 22\textperiodcentered{}5 [12\textperiodcentered{}8--35\textperiodcentered{}7] & 1\textperiodcentered{}1 [0\textperiodcentered{}5--2\textperiodcentered{}7] & 0\textperiodcentered{}3 [0\textperiodcentered{}2--0\textperiodcentered{}4] \\
R10 & 100 & 0\textperiodcentered{}92 [0\textperiodcentered{}87--0\textperiodcentered{}96] & 0\textperiodcentered{}93 [0\textperiodcentered{}88--0\textperiodcentered{}96] & 60 & 92 & 2 [1--4] & 24\textperiodcentered{}0 [18\textperiodcentered{}5--35\textperiodcentered{}4] & 20\textperiodcentered{}8 [15\textperiodcentered{}4--28\textperiodcentered{}5] & 3\textperiodcentered{}1 [1\textperiodcentered{}9--6\textperiodcentered{}3] & 0\textperiodcentered{}6 [0\textperiodcentered{}6--0\textperiodcentered{}8] \\
R11 & 100 & 0\textperiodcentered{}92 [0\textperiodcentered{}90--0\textperiodcentered{}96] & 0\textperiodcentered{}94 [0\textperiodcentered{}90--0\textperiodcentered{}97] & 75 & 99 & 2 [0--5] & 24\textperiodcentered{}9 [14\textperiodcentered{}1--41\textperiodcentered{}3] & 22\textperiodcentered{}3 [13\textperiodcentered{}2--36\textperiodcentered{}2] & 2\textperiodcentered{}2 [1\textperiodcentered{}0--5\textperiodcentered{}5] & 0\textperiodcentered{}4 [0\textperiodcentered{}4--0\textperiodcentered{}5] \\
R12 & 100 & 0\textperiodcentered{}93 [0\textperiodcentered{}90--0\textperiodcentered{}96] & 0\textperiodcentered{}93 [0\textperiodcentered{}88--0\textperiodcentered{}96] & 78 & 96 & 8 [4--15] & 63\textperiodcentered{}8 [42\textperiodcentered{}5--105\textperiodcentered{}5] & 57\textperiodcentered{}7 [35\textperiodcentered{}7--87\textperiodcentered{}9] & 6\textperiodcentered{}4 [3\textperiodcentered{}0--14\textperiodcentered{}8] & 0\textperiodcentered{}4 [0\textperiodcentered{}3--0\textperiodcentered{}5] \\
\textbf{All} & \textbf{1200} & \textbf{0\textperiodcentered{}91 [0\textperiodcentered{}87--0\textperiodcentered{}95]} & \textbf{0\textperiodcentered{}93 [0\textperiodcentered{}89--0\textperiodcentered{}96]} & \textbf{61\textperiodcentered{}9} & \textbf{95\textperiodcentered{}5} & \textbf{1 [0--3]} & \textbf{15\textperiodcentered{}1 [7\textperiodcentered{}4--33\textperiodcentered{}6]} & \textbf{13\textperiodcentered{}5 [6\textperiodcentered{}4--29\textperiodcentered{}5]} & \textbf{1\textperiodcentered{}3 [0\textperiodcentered{}6--3\textperiodcentered{}1]} & \textbf{0\textperiodcentered{}4 [0\textperiodcentered{}3--0\textperiodcentered{}6]} \\
\bottomrule
\end{tabular*}\fi
\par\smallskip\begin{minipage}{\linewidth}\normalsize Median [IQR] unless stated otherwise. Radiologists (R1--R12) are ordered by median session time. Inter-reader DICE is the median overlap of the final segmentations of one radiologist with those of the 11 other radiologists across the 100 cases. Corrective prompts exclude the initial prompt. Session time runs from the first prompt to acceptance of the final segmentation and is the sum of reader interaction time (reviewing the image and placing prompts) and inference time; round-trip latency is the time from placing a prompt to display of the result.\end{minipage}
\end{table}
\end{landscape}
\begin{table}[htbp]
\centering
\caption{Reader interaction time per prompt in the multi-reader validation}\label{stab:timing}\addcontentsline{toc}{subsection}{\tablename~\thetable: Reader interaction time per prompt in the multi-reader validation}
\footnotesize
\sbox\tblbox{\begin{tabular}{lccc}
\toprule
\textbf{Prompt} & \textbf{Prompts (n)} & \textbf{Time since previous result, median [IQR] (s)} & \textbf{Mean (s)} \\
\midrule
1st (initial)* & 1195 & 2\textperiodcentered{}8 [1\textperiodcentered{}9--4\textperiodcentered{}1] & 3\textperiodcentered{}4 \\
2nd & 696 & 5\textperiodcentered{}7 [4\textperiodcentered{}0--8\textperiodcentered{}3] & 6\textperiodcentered{}6 \\
3rd--5th & 1066 & 4\textperiodcentered{}3 [2\textperiodcentered{}6--7\textperiodcentered{}0] & 5\textperiodcentered{}2 \\
6th--10th & 779 & 3\textperiodcentered{}4 [2\textperiodcentered{}1--5\textperiodcentered{}5] & 4\textperiodcentered{}3 \\
11th--20th & 572 & 3\textperiodcentered{}0 [1\textperiodcentered{}9--4\textperiodcentered{}7] & 3\textperiodcentered{}8 \\
21st or later & 481 & 2\textperiodcentered{}8 [1\textperiodcentered{}9--4\textperiodcentered{}1] & 3\textperiodcentered{}4 \\
\midrule
All corrective prompts (pooled) & 3594 & 3\textperiodcentered{}9 [2\textperiodcentered{}3--6\textperiodcentered{}2] & 4\textperiodcentered{}8 \\
\bottomrule
\end{tabular}}
\ifdim\wd\tblbox>\linewidth\resizebox{\linewidth}{!}{\usebox\tblbox}\else
\begin{tabular*}{\linewidth}{@{\extracolsep{\fill}}lccc@{}}
\toprule
\textbf{Prompt} & \textbf{Prompts (n)} & \textbf{Time since previous result, median [IQR] (s)} & \textbf{Mean (s)} \\
\midrule
1st (initial)* & 1195 & 2\textperiodcentered{}8 [1\textperiodcentered{}9--4\textperiodcentered{}1] & 3\textperiodcentered{}4 \\
2nd & 696 & 5\textperiodcentered{}7 [4\textperiodcentered{}0--8\textperiodcentered{}3] & 6\textperiodcentered{}6 \\
3rd--5th & 1066 & 4\textperiodcentered{}3 [2\textperiodcentered{}6--7\textperiodcentered{}0] & 5\textperiodcentered{}2 \\
6th--10th & 779 & 3\textperiodcentered{}4 [2\textperiodcentered{}1--5\textperiodcentered{}5] & 4\textperiodcentered{}3 \\
11th--20th & 572 & 3\textperiodcentered{}0 [1\textperiodcentered{}9--4\textperiodcentered{}7] & 3\textperiodcentered{}8 \\
21st or later & 481 & 2\textperiodcentered{}8 [1\textperiodcentered{}9--4\textperiodcentered{}1] & 3\textperiodcentered{}4 \\
\midrule
All corrective prompts (pooled) & 3594 & 3\textperiodcentered{}9 [2\textperiodcentered{}3--6\textperiodcentered{}2] & 4\textperiodcentered{}8 \\
\bottomrule
\end{tabular*}\fi
\par\smallskip\begin{minipage}{\linewidth}\normalsize 12 radiologists, 100 cases. Each value is a single interval from the display of the previous result to the placement of the prompt and is not cumulative; undo actions are excluded. The interval is longest for the second prompt, when the reader first inspects a result and locates the residual error, and decreases thereafter as later corrections address progressively smaller errors. Weighting each session equally, the median corrective interval was 4\textperiodcentered{}9 s [IQR 3\textperiodcentered{}3--7\textperiodcentered{}1] across 719 sessions with at least one correction; the median of the 12 per-reader medians was 3\textperiodcentered{}9 s [3\textperiodcentered{}2--4\textperiodcentered{}6]. *For the initial prompt, time since the start of the case.\end{minipage}
\end{table}
\begin{table}[htbp]
\centering
\caption{Reproducibility and accuracy of diametric and volumetric tumour assessment in the second round}\label{stab:diameter}\addcontentsline{toc}{subsection}{\tablename~\thetable: Reproducibility and accuracy of diametric and volumetric tumour assessment in the second round}
\footnotesize
\sbox\tblbox{\begin{tabular}{lcccc}
\toprule
\textbf{Measurement} & \textbf{Inter-reader CV, median [IQR]} & \textbf{ICC(2,1)} & \textbf{Bias vs GT} & \textbf{Median error vs GT} \\
\midrule
Manual long-axis diameter (mm) & 5\textperiodcentered{}3\% [3\textperiodcentered{}7--7\textperiodcentered{}7] & 0\textperiodcentered{}985 & --2\textperiodcentered{}3\% & 4\textperiodcentered{}7\% \\
AI-assisted long-axis diameter (mm) & 4\textperiodcentered{}2\% [2\textperiodcentered{}0--7\textperiodcentered{}1] & 0\textperiodcentered{}990 & +0\textperiodcentered{}5\% & 3\textperiodcentered{}1\% \\
\midrule
Diameter-derived volume (cm$^3$) & 15\textperiodcentered{}3\% [10\textperiodcentered{}7--21\textperiodcentered{}9] & 0\textperiodcentered{}985 & +37\textperiodcentered{}5\% & 41\textperiodcentered{}6\% \\
\quad as equivalent-sphere diameter (mm) & 5\textperiodcentered{}2\% [3\textperiodcentered{}6--7\textperiodcentered{}5] & 0\textperiodcentered{}985 & +11\textperiodcentered{}2\% & 13\textperiodcentered{}0\% \\
AI-assisted volume (cm$^3$) & 8\textperiodcentered{}2\% [4\textperiodcentered{}6--12\textperiodcentered{}3] & 0\textperiodcentered{}997 & --1\textperiodcentered{}0\% & 7\textperiodcentered{}0\% \\
\quad as equivalent-sphere diameter (mm) & 2\textperiodcentered{}7\% [1\textperiodcentered{}5--4\textperiodcentered{}1] & 0\textperiodcentered{}997 & --0\textperiodcentered{}3\% & 2\textperiodcentered{}3\% \\
\bottomrule
\end{tabular}}
\ifdim\wd\tblbox>\linewidth\resizebox{\linewidth}{!}{\usebox\tblbox}\else
\begin{tabular*}{\linewidth}{@{\extracolsep{\fill}}lcccc@{}}
\toprule
\textbf{Measurement} & \textbf{Inter-reader CV, median [IQR]} & \textbf{ICC(2,1)} & \textbf{Bias vs GT} & \textbf{Median error vs GT} \\
\midrule
Manual long-axis diameter (mm) & 5\textperiodcentered{}3\% [3\textperiodcentered{}7--7\textperiodcentered{}7] & 0\textperiodcentered{}985 & --2\textperiodcentered{}3\% & 4\textperiodcentered{}7\% \\
AI-assisted long-axis diameter (mm) & 4\textperiodcentered{}2\% [2\textperiodcentered{}0--7\textperiodcentered{}1] & 0\textperiodcentered{}990 & +0\textperiodcentered{}5\% & 3\textperiodcentered{}1\% \\
\midrule
Diameter-derived volume (cm$^3$) & 15\textperiodcentered{}3\% [10\textperiodcentered{}7--21\textperiodcentered{}9] & 0\textperiodcentered{}985 & +37\textperiodcentered{}5\% & 41\textperiodcentered{}6\% \\
\quad as equivalent-sphere diameter (mm) & 5\textperiodcentered{}2\% [3\textperiodcentered{}6--7\textperiodcentered{}5] & 0\textperiodcentered{}985 & +11\textperiodcentered{}2\% & 13\textperiodcentered{}0\% \\
AI-assisted volume (cm$^3$) & 8\textperiodcentered{}2\% [4\textperiodcentered{}6--12\textperiodcentered{}3] & 0\textperiodcentered{}997 & --1\textperiodcentered{}0\% & 7\textperiodcentered{}0\% \\
\quad as equivalent-sphere diameter (mm) & 2\textperiodcentered{}7\% [1\textperiodcentered{}5--4\textperiodcentered{}1] & 0\textperiodcentered{}997 & --0\textperiodcentered{}3\% & 2\textperiodcentered{}3\% \\
\bottomrule
\end{tabular*}\fi
\par\smallskip\begin{minipage}{\linewidth}\normalsize 12 radiologists, 100 cases. CV=coefficient of variation across readers per case; ICC=intraclass correlation coefficient (two-way random effects, absolute agreement, single measures) on log-transformed values, and therefore identical for a volume and its equivalent-sphere diameter; GT=ground truth, for diameters the axes derived automatically from the ground-truth segmentation. AI-assisted diameters and volumes were derived automatically from each reader's own segmentation of the first round. Because volume scales with the cube of length, values in mm and in cm$^3$ are not directly comparable; each volume is therefore also expressed as its equivalent-sphere diameter, the diameter of a sphere of equal volume. For extracranial tumours, the equivalent-sphere diameter of the diameter-derived volume equals the long axis. On this common length scale the between-reader standard deviation was 2\textperiodcentered{}3-fold lower for AI-assisted volumes than for the manual clinical diameter (median per-case CV 2\textperiodcentered{}7\% vs 5\textperiodcentered{}2\%; 95\% CI 1\textperiodcentered{}5--3\textperiodcentered{}4), and on the volume scale 2\textperiodcentered{}3-fold lower (1\textperiodcentered{}6--3\textperiodcentered{}5). The clinical diameter is the RECIST long axis for extracranial tumours and $\sqrt{\text{long}\times\text{short axis}}$ for brain tumours (RANO); diameter-derived volume uses a sphere from the RECIST long axis for extracranial tumours and an ellipsoid from the RANO biperpendicular diameters for brain tumours. Applied to the diameters of the ground-truth segmentation itself, the sphere and ellipsoid models differed from the ground-truth volume by a median of 56\textperiodcentered{}5\% and 21\textperiodcentered{}9\% (n=100 tumours). Differences between two readers measuring the same, unchanged tumour met the RECIST 1.1 or RANO criterion for progression, or its volumetric equivalent, in 2\textperiodcentered{}8\% [1\textperiodcentered{}8--3\textperiodcentered{}8] of reader pairs with manual diameters, and in 2\textperiodcentered{}6\% [1\textperiodcentered{}7--3\textperiodcentered{}7] with diameters and 0\textperiodcentered{}5\% [0\textperiodcentered{}2--0\textperiodcentered{}9] with volumes derived from the same AI-assisted segmentations (difference between manual diameters and AI-assisted volumes 2\textperiodcentered{}3 percentage points [1\textperiodcentered{}3--3\textperiodcentered{}3]).\end{minipage}
\end{table}
\clearpage
\section{Supplementary Figures}
\begin{figure}[htbp]
\centering
\includegraphics[width=\textwidth]{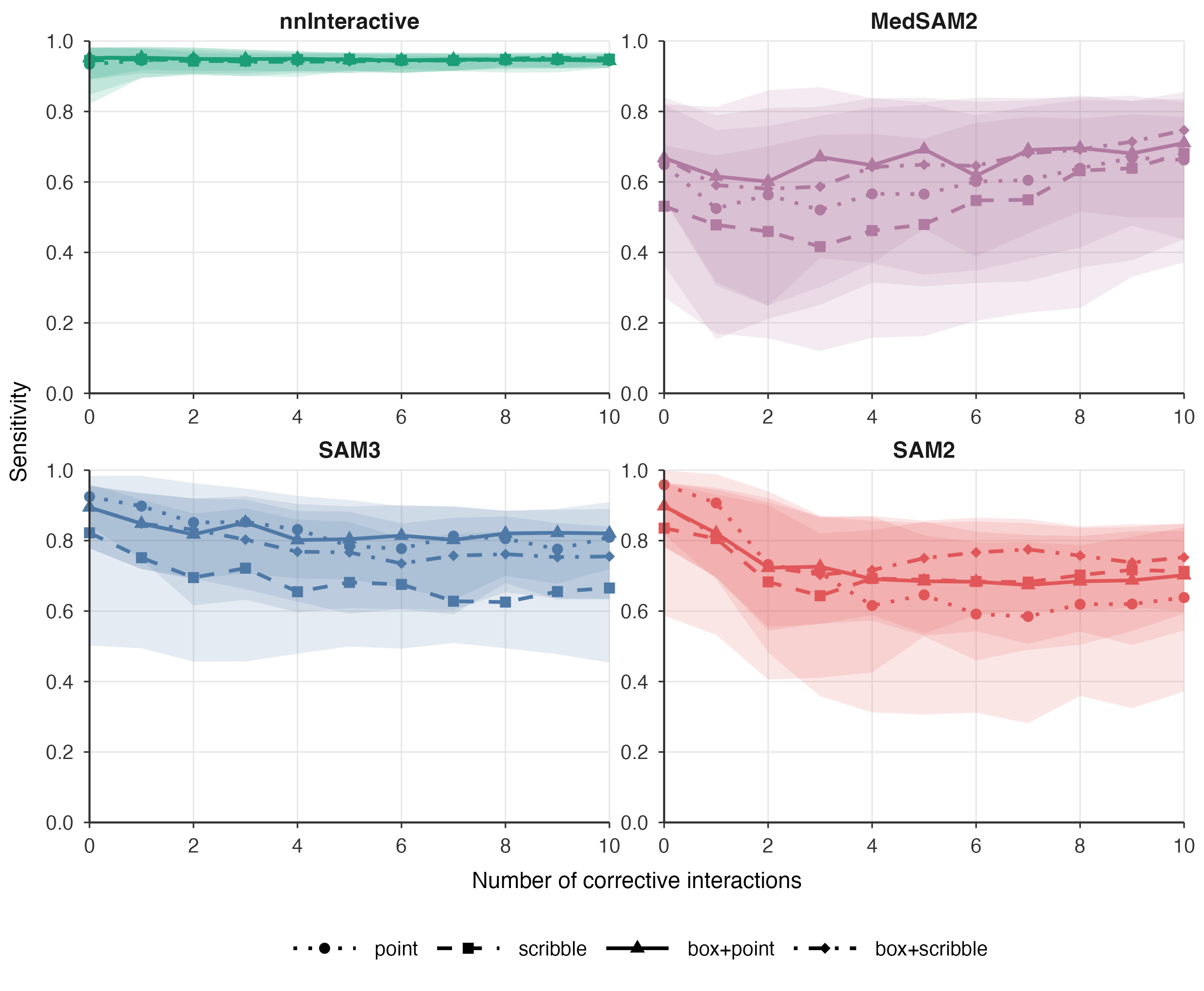}
\caption{Sensitivity versus number of corrective interactions for four models and four prompt types}\label{sfig:1}\addcontentsline{toc}{subsection}{\figurename~\thefigure: Sensitivity versus number of corrective interactions for four models and four prompt types}
\par\smallskip\begin{minipage}{\linewidth}\normalsize Interaction 0 is the initial prompt. Lines show the median of 100 cases; shaded bands show the IQR.\end{minipage}
\end{figure}
\begin{figure}[htbp]
\centering
\includegraphics[width=\textwidth]{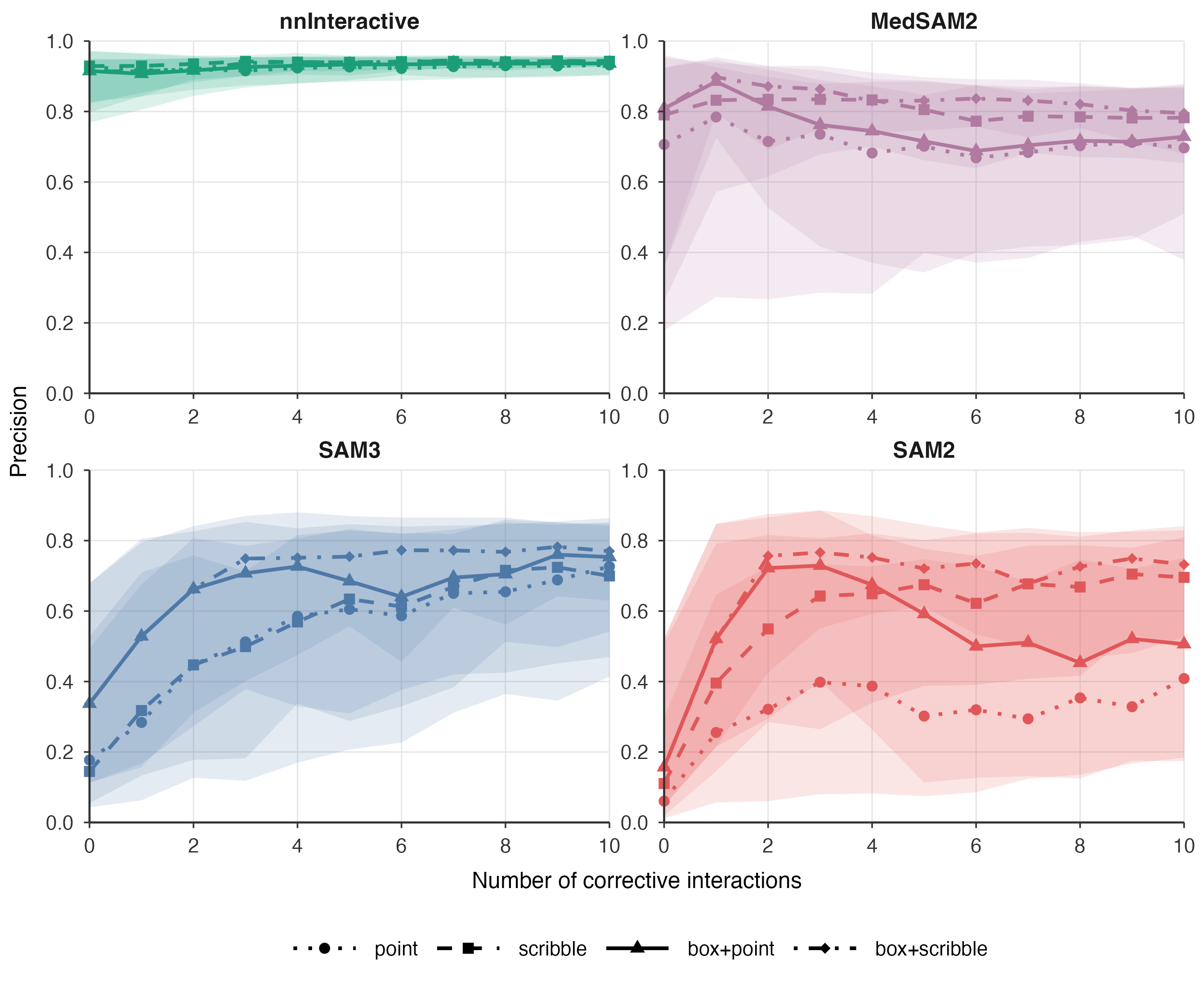}
\caption{Precision versus number of corrective interactions for four models and four prompt types}\label{sfig:2}\addcontentsline{toc}{subsection}{\figurename~\thefigure: Precision versus number of corrective interactions for four models and four prompt types}
\par\smallskip\begin{minipage}{\linewidth}\normalsize Interaction 0 is the initial prompt. Lines show the median of 100 cases; shaded bands show the IQR.\end{minipage}
\end{figure}
\begin{figure}[htbp]
\centering
\includegraphics[width=\textwidth]{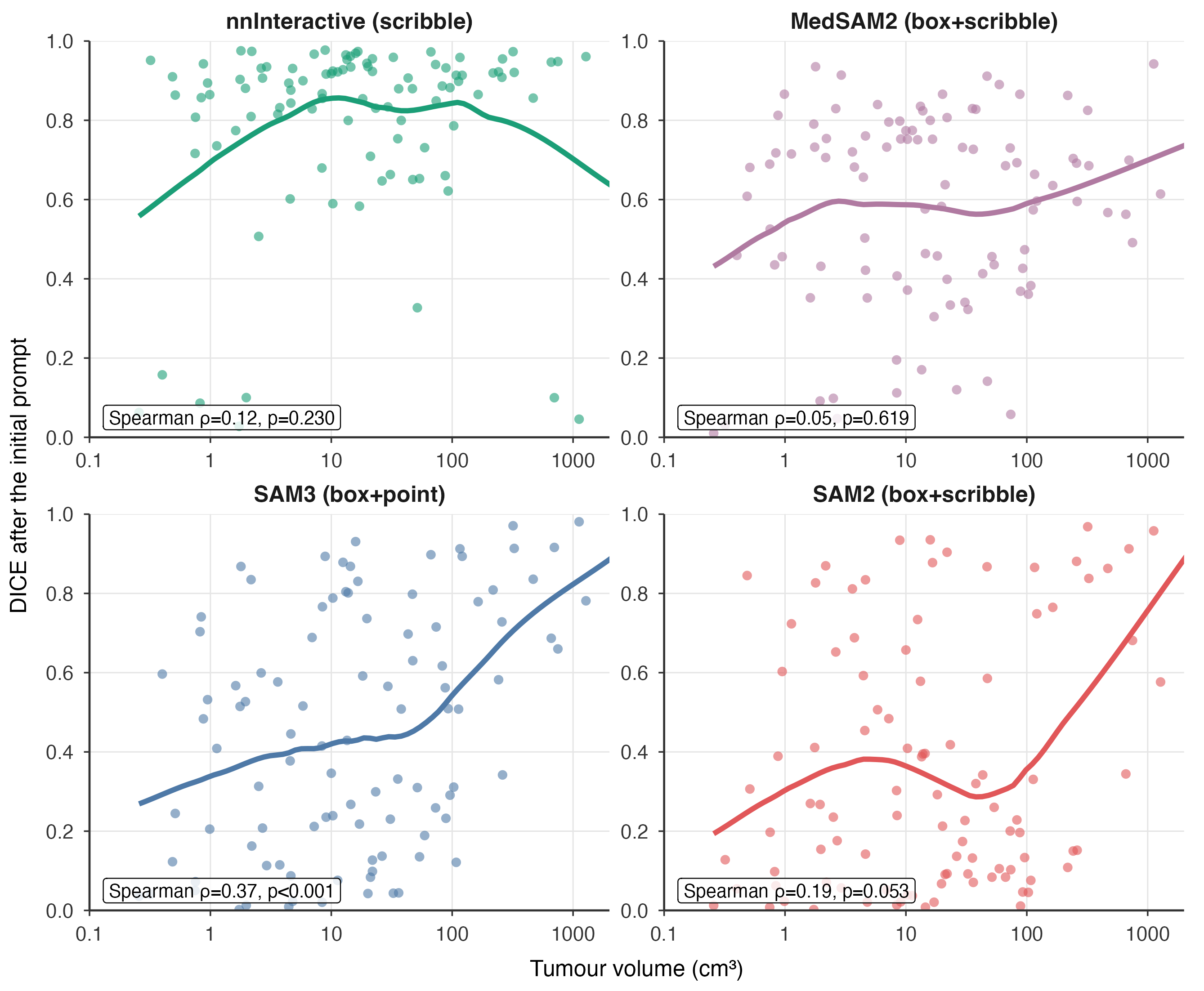}
\caption{Tumour volume versus DICE after the initial prompt for the best prompt type of each model}\label{sfig:3}\addcontentsline{toc}{subsection}{\figurename~\thefigure: Tumour volume versus DICE after the initial prompt for the best prompt type of each model}
\par\smallskip\begin{minipage}{\linewidth}\normalsize Each dot is one case (n=100); the x-axis is logarithmic. Lines are locally weighted regression fits. Spearman $\rho$ and p values are given per panel.\end{minipage}
\end{figure}
\begin{figure}[htbp]
\centering
\includegraphics[width=\textwidth]{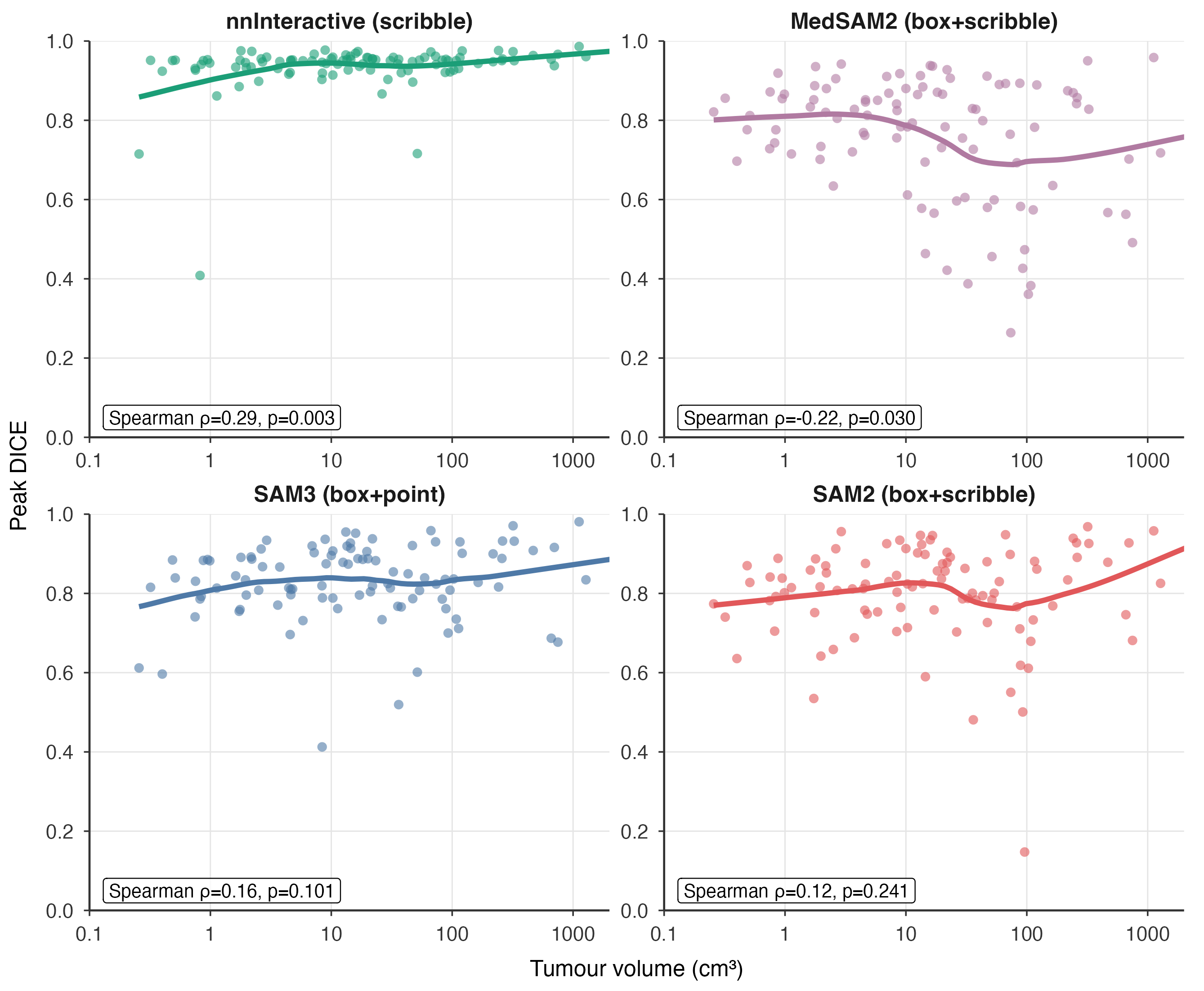}
\caption{Tumour volume versus peak DICE for the best prompt type of each model}\label{sfig:4}\addcontentsline{toc}{subsection}{\figurename~\thefigure: Tumour volume versus peak DICE for the best prompt type of each model}
\par\smallskip\begin{minipage}{\linewidth}\normalsize Each dot is one case (n=100); the x-axis is logarithmic. Lines are locally weighted regression fits. Spearman $\rho$ and p values are given per panel.\end{minipage}
\end{figure}
\begin{figure}[htbp]
\centering
\includegraphics[width=\textwidth]{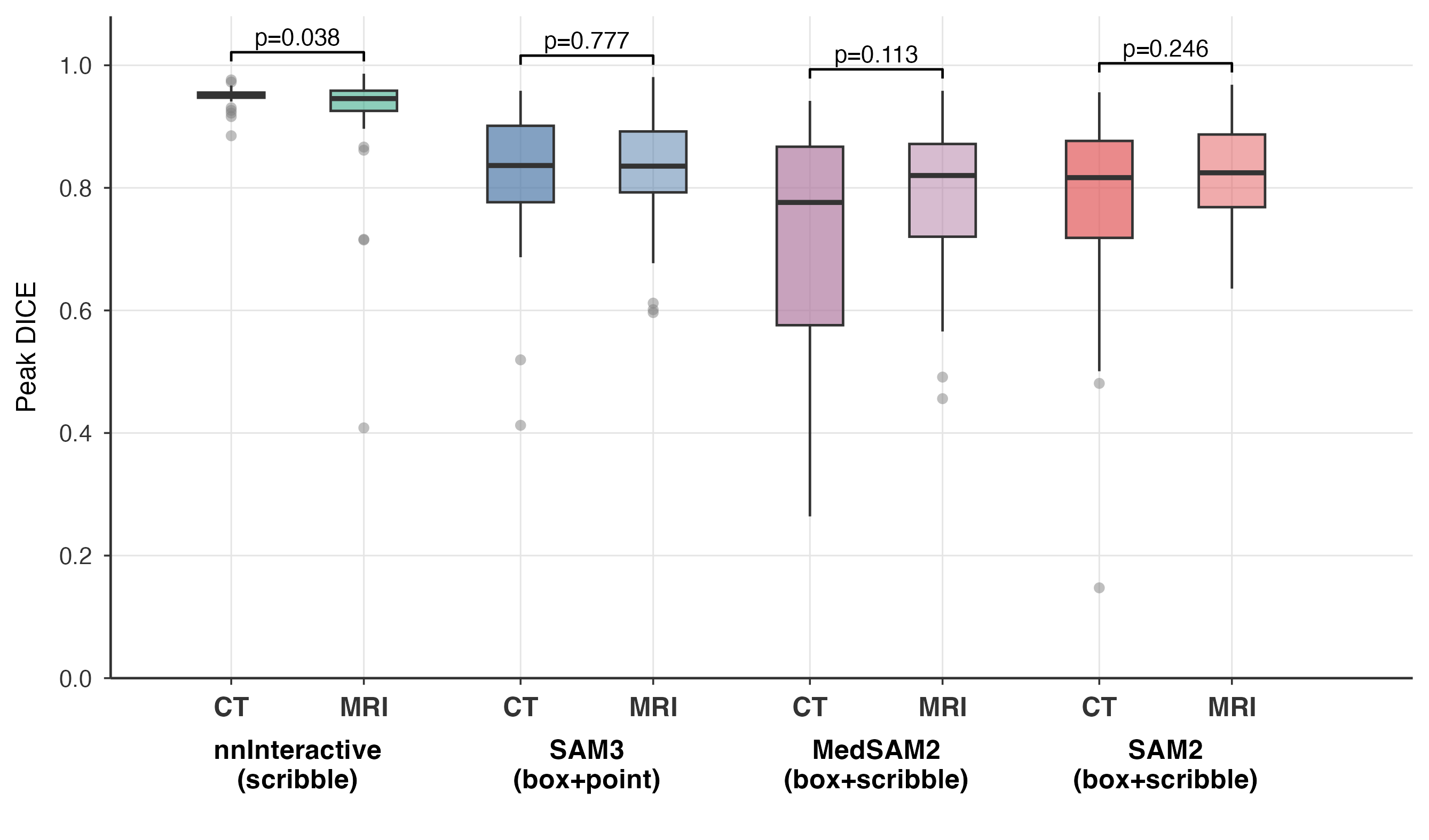}
\caption{Peak DICE on CT (n=39) versus MRI (n=61) for the best prompt type of each model}\label{sfig:5}\addcontentsline{toc}{subsection}{\figurename~\thefigure: Peak DICE on CT (n=39) versus MRI (n=61) for the best prompt type of each model}
\par\smallskip\begin{minipage}{\linewidth}\normalsize Boxes show the median and IQR, whiskers 1\textperiodcentered{}5$\times$IQR, dots outliers. p values are from Mann--Whitney U tests.\end{minipage}
\end{figure}
\begin{figure}[htbp]
\centering
\includegraphics[width=\textwidth]{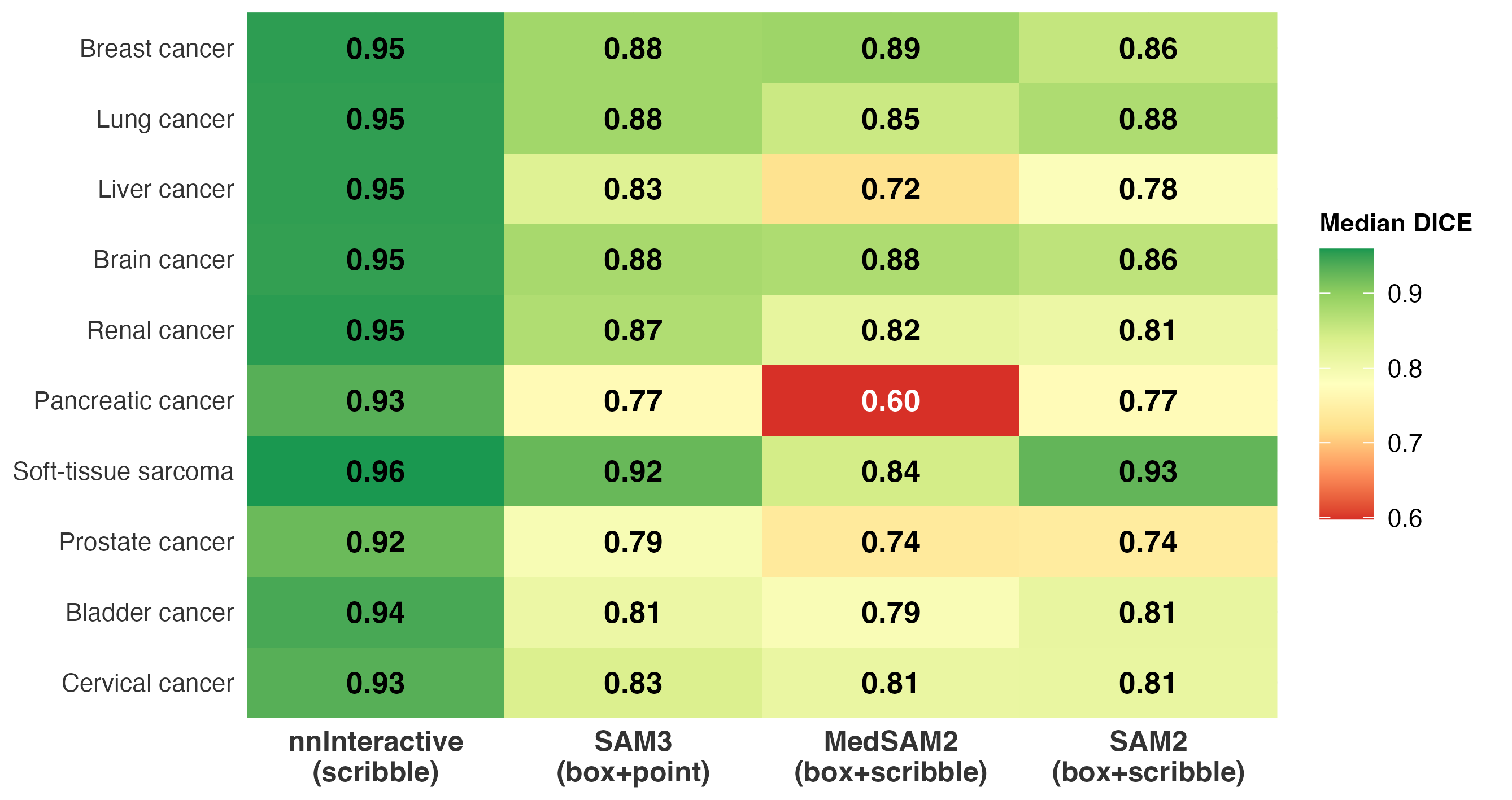}
\caption{Median peak DICE by tumour entity for the best prompt type of each model}\label{sfig:6}\addcontentsline{toc}{subsection}{\figurename~\thefigure: Median peak DICE by tumour entity for the best prompt type of each model}
\par\smallskip\begin{minipage}{\linewidth}\normalsize Each cell is the median of the 10 cases of one entity.\end{minipage}
\end{figure}
\begin{figure}[htbp]
\centering
\includegraphics[width=\textwidth]{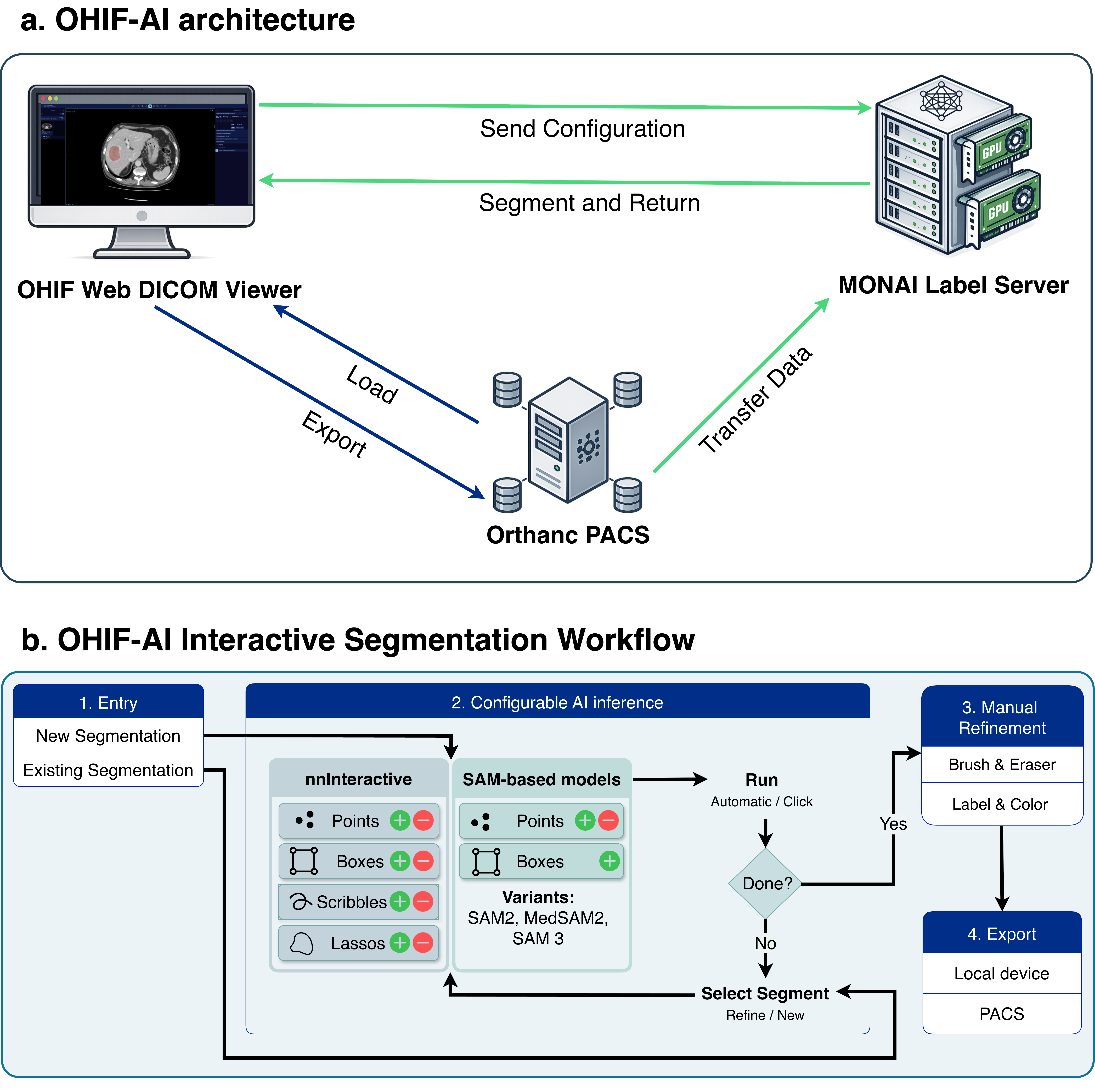}
\caption{OHIF-AI architecture and interactive segmentation workflow}\label{sfig:7}\addcontentsline{toc}{subsection}{\figurename~\thefigure: OHIF-AI architecture and interactive segmentation workflow}
\par\smallskip\begin{minipage}{\linewidth}\normalsize (a) The OHIF web viewer, an Orthanc PACS, and a MONAI Label inference server run as containers and exchange data through DICOMweb. (b) A new or existing segmentation is refined with model-specific prompts (nnInteractive: points, boxes, scribbles, lassos, each positive or negative; SAM-based models: points and boxes), inference runs automatically or on demand, the result can be edited manually, and segmentations are exported as DICOM-SEG to the local device or the PACS.\end{minipage}
\end{figure}
\begin{figure}[htbp]
\centering
\includegraphics[width=\textwidth]{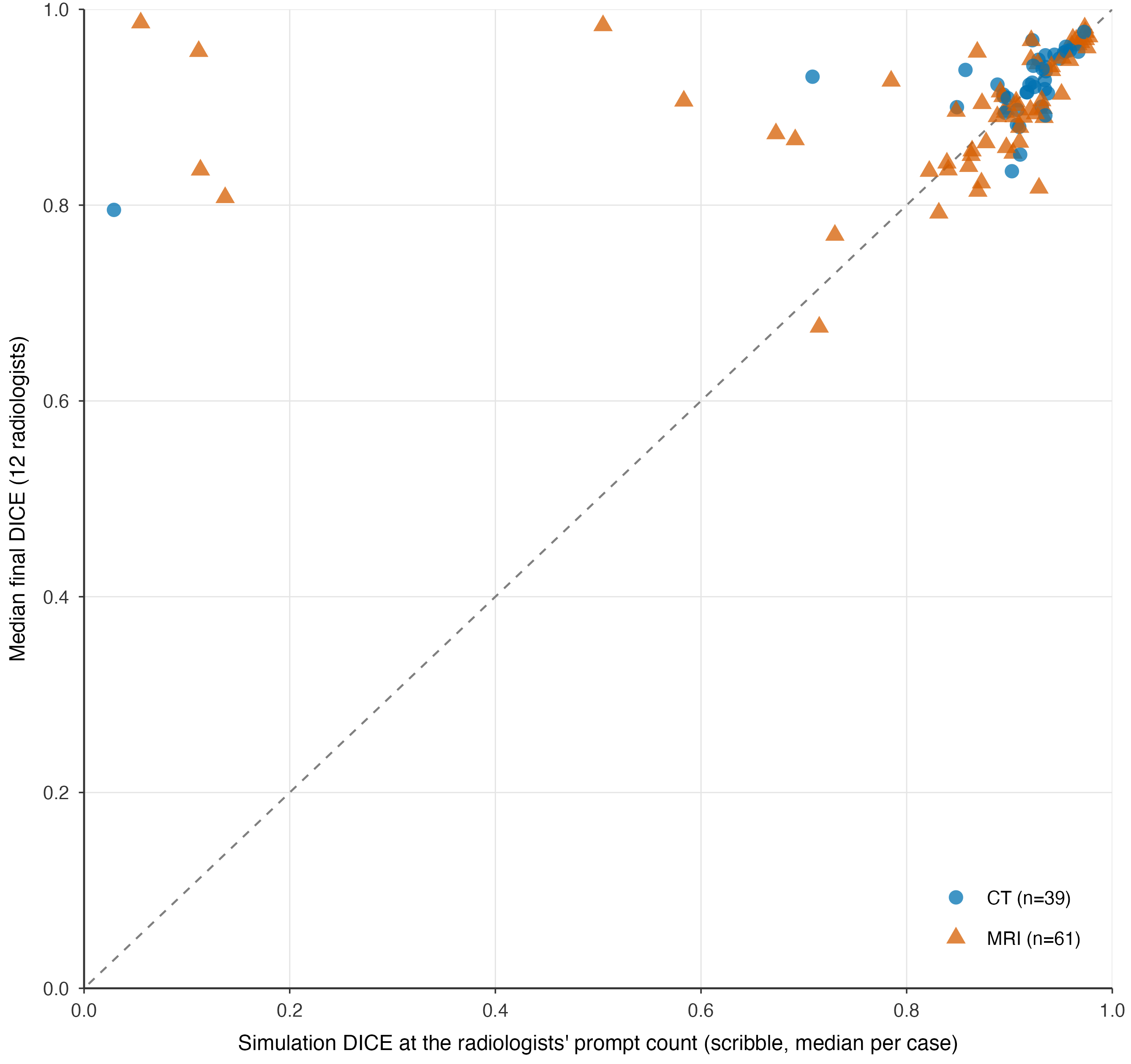}
\caption{Radiologists versus simulation, per case}\label{sfig:8}\addcontentsline{toc}{subsection}{\figurename~\thefigure: Radiologists versus simulation, per case}
\par\smallskip\begin{minipage}{\linewidth}\normalsize Each dot is one case (n=100): median final DICE of the 12 radiologists against the median simulation DICE (nnInteractive, scribble prompts) at the number of prompts each radiologist used on that case; CT and MRI are distinguished by colour and symbol. The dashed line is the line of identity.\end{minipage}
\end{figure}
\begin{figure}[htbp]
\centering
\includegraphics[width=\textwidth]{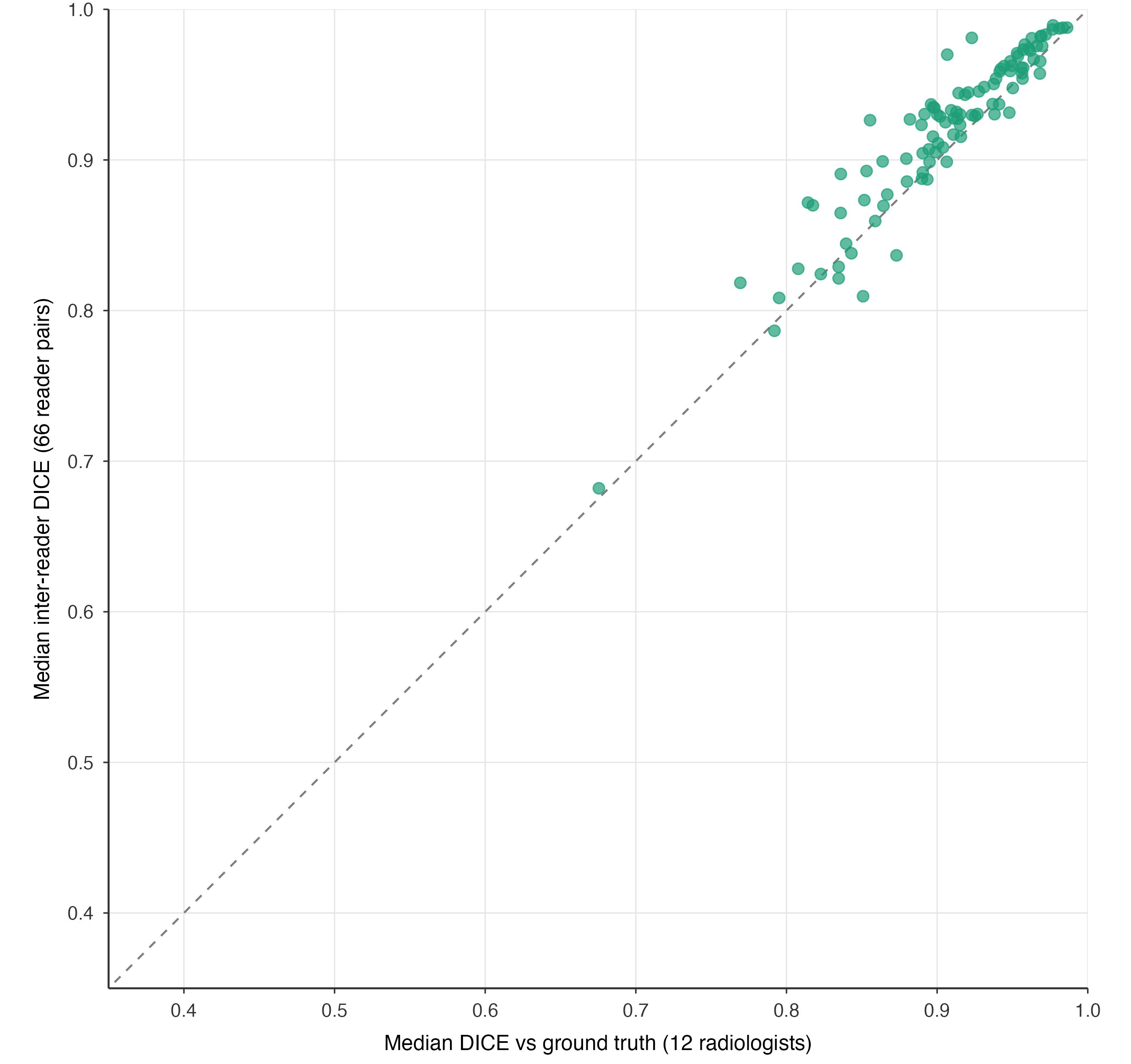}
\caption{Inter-reader agreement versus accuracy, per case}\label{sfig:9}\addcontentsline{toc}{subsection}{\figurename~\thefigure: Inter-reader agreement versus accuracy, per case}
\par\smallskip\begin{minipage}{\linewidth}\normalsize Each dot is one case (n=100): median inter-reader DICE of the 66 pairs of radiologists against median DICE of the 12 radiologists versus the ground truth. The dashed line is the line of identity; dots above it are cases in which the radiologists agreed more closely with each other than with the ground truth.\end{minipage}
\end{figure}

%% file: refs.bib
@article{eisenhauer2009recist,
  author  = {Eisenhauer, E A and Therasse, P and Bogaerts, J and Schwartz, L H and Sargent, D and Ford, R and others},
  title   = {New response evaluation criteria in solid tumours: revised {RECIST} guideline (version 1.1)},
  journal = {Eur J Cancer},
  volume  = {45},
  pages   = {228--247},
  year    = {2009}
}

@article{wen2023rano2,
  author  = {Wen, Patrick Y and van den Bent, Martin and Youssef, Gilbert and Cloughesy, Timothy F and Ellingson, Benjamin M and Weller, Michael and others},
  title   = {{RANO} 2.0: update to the Response Assessment in Neuro-Oncology criteria for high- and low-grade gliomas in adults},
  journal = {J Clin Oncol},
  volume  = {41},
  pages   = {5187--5199},
  year    = {2023}
}

@article{deverdier2024brats,
  author  = {de Verdier, Maria Correia and Saluja, Rachit and Gagnon, Louis and LaBella, Dominic and Baid, Ujjwall and Tahon, Nourel Hoda and others},
  title   = {[preprint] The 2024 {Brain Tumor Segmentation (BraTS)} challenge: glioma segmentation on post-treatment {MRI}},
  journal = {arXiv},
  year    = {2024},
  note    = {\url{https://arxiv.org/abs/2405.18368} (accessed Sept 2, 2026)}
}

@article{kickingereder2019,
  author  = {Kickingereder, Philipp and Isensee, Fabian and Tursunova, Irada and Petersen, Jens and Neuberger, Ulf and Bonekamp, David and others},
  title   = {Automated quantitative tumour response assessment of {MRI} in neuro-oncology with artificial neural networks: a multicentre, retrospective study},
  journal = {Lancet Oncol},
  volume  = {20},
  pages   = {728--740},
  year    = {2019}
}

@article{villanuevameyer2024airano1,
  author  = {Villanueva-Meyer, Javier E and Bakas, Spyridon and Tiwari, Pallavi and Lupo, Janine M and Calabrese, Evan and Davatzikos, Christos and others},
  title   = {Artificial Intelligence for Response Assessment in Neuro Oncology ({AI-RANO}), part 1: review of current advancements},
  journal = {Lancet Oncol},
  volume  = {25},
  pages   = {e581--e588},
  year    = {2024}
}

@article{bakas2024airano2,
  author  = {Bakas, Spyridon and Vollmuth, Philipp and Galldiks, Norbert and Booth, Thomas C and Aerts, Hugo J W L and Bi, Wenya Linda and others},
  title   = {Artificial Intelligence for Response Assessment in Neuro Oncology ({AI-RANO}), part 2: recommendations for standardisation, validation, and good clinical practice},
  journal = {Lancet Oncol},
  volume  = {25},
  pages   = {e589--e601},
  year    = {2024}
}

@article{garrucho2026mamamia,
  author  = {Garrucho, Lidia and Joshi, Smriti and Kushibar, Kaisar and Osuala, Richard and Bobowicz, Maciej and Bargall{\'o}, Xavier and others},
  title   = {[preprint] The {MAMA-MIA} Challenge: advancing generalizability and fairness in breast {MRI} tumor segmentation and treatment response prediction},
  journal = {arXiv},
  year    = {2026},
  note    = {\url{https://arxiv.org/abs/2603.01250} (accessed Sept 2, 2026)}
}

@article{bilic2023lits,
  author  = {Bilic, Patrick and Christ, Patrick and Li, Hongwei Bran and Vorontsov, Eugene and Ben-Cohen, Avi and Kaissis, Georgios and others},
  title   = {The {Liver Tumor Segmentation Benchmark (LiTS)}},
  journal = {Med Image Anal},
  volume  = {84},
  pages   = {102680},
  year    = {2023}
}

@article{sokol2025,
  author  = {Sokol, Kacper and Fackler, James and Vogt, Julia E},
  title   = {Artificial intelligence should genuinely support clinical reasoning and decision making to bridge the translational gap},
  journal = {NPJ Digit Med},
  volume  = {8},
  pages   = {345},
  year    = {2025}
}

@inproceedings{kirillov2023sam,
  author    = {Kirillov, Alexander and Mintun, Eric and Ravi, Nikhila and Mao, Hanzi and Rolland, Chloe and Gustafson, Laura and others},
  title     = {Segment Anything},
  booktitle = {Proceedings of the IEEE/CVF International Conference on Computer Vision (ICCV)},
  pages     = {4015--4026},
  year      = {2023}
}

@article{ravi2024sam2,
  author  = {Ravi, Nikhila and Gabeur, Valentin and Hu, Yuan-Ting and Hu, Ronghang and Ryali, Chaitanya and Ma, Tengyu and others},
  title   = {[preprint] {SAM 2}: Segment Anything in Images and Videos},
  journal = {arXiv},
  year    = {2024},
  note    = {\url{https://arxiv.org/abs/2408.00714} (accessed Sept 2, 2026)}
}

@article{carion2025sam3,
  author  = {Carion, Nicolas and Gustafson, Laura and Hu, Yuan-Ting and Debnath, Shoubhik and Hu, Ronghang and Suris, Didac and others},
  title   = {[preprint] {SAM 3}: Segment Anything with Concepts},
  journal = {arXiv},
  year    = {2025},
  note    = {\url{https://arxiv.org/abs/2511.16719} (accessed Sept 2, 2026)}
}

@article{ma2025medsam2,
  author  = {Ma, Jun and Yang, Zongxin and Kim, Sumin and Chen, Bihui and Baharoon, Mohammed and Fallahpour, Adibvafa and others},
  title   = {[preprint] {MedSAM2}: Segment Anything in {3D} Medical Images and Videos},
  journal = {arXiv},
  year    = {2025},
  note    = {\url{https://arxiv.org/abs/2504.03600} (accessed Sept 2, 2026)}
}

@article{isensee2025nninteractive,
  author  = {Isensee, Fabian and Rokuss, Maximilian and Kr{\"a}mer, Lars and Dinkelacker, Stefan and Ravindran, Ashis and Stritzke, Florian and others},
  title   = {[preprint] {nnInteractive}: redefining {3D} promptable segmentation},
  journal = {arXiv},
  year    = {2025},
  note    = {\url{https://arxiv.org/abs/2503.08373} (accessed Sept 2, 2026)}
}

@article{yushkevich2006itksnap,
  author  = {Yushkevich, Paul A and Piven, Joseph and Hazlett, Heather Cody and Smith, Rachel Gimpel and Ho, Sean and Gee, James C and others},
  title   = {User-guided {3D} active contour segmentation of anatomical structures: significantly improved efficiency and reliability},
  journal = {Neuroimage},
  volume  = {31},
  pages   = {1116--1128},
  year    = {2006}
}

@article{vollmuth2023neuroonc,
  author  = {Vollmuth, Philipp and Foltyn, Martha and Huang, Raymond Y and Galldiks, Norbert and Petersen, Jens and Isensee, Fabian and others},
  title   = {Artificial intelligence ({AI})-based decision support improves reproducibility of tumor response assessment in neuro-oncology: an international multi-reader study},
  journal = {Neuro Oncol},
  volume  = {25},
  pages   = {533--543},
  year    = {2023}
}

@article{isensee2021nnunet,
  author  = {Isensee, Fabian and Jaeger, Paul F and Kohl, Simon A A and Petersen, Jens and Maier-Hein, Klaus H},
  title   = {{nnU-Net}: a self-configuring method for deep learning-based biomedical image segmentation},
  journal = {Nat Methods},
  volume  = {18},
  pages   = {203--211},
  year    = {2021}
}

@article{wasserthal2023totalsegmentator,
  author  = {Wasserthal, Jakob and Breit, Hanns-Christian and Meyer, Manfred T and Pradella, Maurice and Hinck, Daniel and Sauter, Alexander W and others},
  title   = {{TotalSegmentator}: robust segmentation of 104 anatomic structures in {CT} images},
  journal = {Radiol Artif Intell},
  volume  = {5},
  pages   = {e230024},
  year    = {2023}
}

@article{ma2024medsam,
  author  = {Ma, Jun and He, Yuting and Li, Feifei and Han, Lin and You, Chenyu and Wang, Bo},
  title   = {Segment anything in medical images},
  journal = {Nat Commun},
  volume  = {15},
  pages   = {654},
  year    = {2024}
}

@article{mazurowski2023sam,
  author  = {Mazurowski, Maciej A and Dong, Haoyu and Gu, Hanxue and Yang, Jichen and Konz, Nicholas and Zhang, Yixin},
  title   = {Segment anything model for medical image analysis: an experimental study},
  journal = {Med Image Anal},
  volume  = {89},
  pages   = {102918},
  year    = {2023}
}

@article{huang2024sam,
  author  = {Huang, Yuhao and Yang, Xin and Liu, Lian and Zhou, Han and Chang, Ao and Zhou, Xinrui and others},
  title   = {Segment anything model for medical images?},
  journal = {Med Image Anal},
  volume  = {92},
  pages   = {103061},
  year    = {2024}
}

@article{diazpinto2024monailabel,
  author  = {Diaz-Pinto, Andres and Alle, Sachidanand and Nath, Vishwesh and Tang, Yucheng and Ihsani, Alvin and Asad, Muhammad and others},
  title   = {{MONAI Label}: a framework for {AI}-assisted interactive labeling of {3D} medical images},
  journal = {Med Image Anal},
  volume  = {95},
  pages   = {103207},
  year    = {2024}
}

@article{ziegler2020ohif,
  author  = {Ziegler, Erik and Urban, Trinity and Brown, Danny and Petts, James and Pieper, Steve D and Lewis, Rob and others},
  title   = {Open Health Imaging Foundation Viewer: an extensible open-source framework for building web-based imaging applications to support cancer research},
  journal = {JCO Clin Cancer Inform},
  volume  = {4},
  pages   = {336--345},
  year    = {2020}
}

@article{cardoso2022monai,
  author  = {Cardoso, M Jorge and Li, Wenqi and Brown, Richard and Ma, Nic and Kerfoot, Eric and Wang, Yiheng and others},
  title   = {[preprint] {MONAI}: an open-source framework for deep learning in healthcare},
  journal = {arXiv},
  year    = {2022},
  note    = {\url{https://arxiv.org/abs/2211.02701} (accessed Sept 3, 2026)}
}

@article{maierhein2024metrics,
  author  = {Maier-Hein, Lena and Reinke, Annika and Godau, Patrick and Tizabi, Minu D and Buettner, Florian and Christodoulou, Evangelia and others},
  title   = {Metrics reloaded: recommendations for image analysis validation},
  journal = {Nat Methods},
  volume  = {21},
  pages   = {195--212},
  year    = {2024}
}

@article{kelly2019bmcmed,
  author  = {Kelly, Christopher J and Karthikesalingam, Alan and Suleyman, Mustafa and Corrado, Greg and King, Dominic},
  title   = {Key challenges for delivering clinical impact with artificial intelligence},
  journal = {BMC Med},
  volume  = {17},
  pages   = {195},
  year    = {2019}
}

@article{grootlipman2026artimes,
  author  = {Groot Lipman, Kevin B W and Wittenberg, Rianne and de Oliveira Taveira, Mateus and Smesseim, Illaa and Schmitz, Alexander M Th and Boellaard, Thierry N and others},
  title   = {Development and validation of artificial intelligence-assisted volumetric response criteria in pleural mesothelioma ({ARTIMES}): a retrospective, multicohort, multicentre study},
  journal = {Lancet Oncol},
  volume  = {27},
  pages   = {879--892},
  year    = {2026}
}

@article{hayes2016ejrad,
  author  = {Hayes, S A and Pietanza, M C and O'Driscoll, D and Zheng, J and Moskowitz, C S and Kris, M G and others},
  title   = {Comparison of {CT} volumetric measurement with {RECIST} response in patients with lung cancer},
  journal = {Eur J Radiol},
  volume  = {85},
  pages   = {524--533},
  year    = {2016}
}

@article{xiao2015oncollett,
  author  = {Xiao, Jian and Tan, Yuting and Li, Wenyun and Gong, Jiaying and Zhou, Zhiyang and Huang, Yan and others},
  title   = {Tumor volume reduction rate is superior to {RECIST} for predicting the pathological response of rectal cancer treated with neoadjuvant chemoradiation: results from a prospective study},
  journal = {Oncol Lett},
  volume  = {9},
  pages   = {2680--2686},
  year    = {2015}
}

@article{isensee2026agent,
  author  = {Isensee, Fabian and Harsy, Constantin Ulrich and Rokuss, Maximilian and Hamm, Benjamin and Vollmuth, Philipp and Maier-Hein, Klaus H},
  title   = {[preprint] {nnInteractive Agent}: general-purpose {AI} agents as {3D} image annotators},
  journal = {arXiv},
  year    = {2026},
  note    = {\url{https://arxiv.org/abs/2610.31080} (accessed Nov 30, 2026)}
}

@article{du2024segvol,
  author    = {Du, Yuxin and Bai, Fan and Huang, Tiejun and Zhao, Bo},
  title     = {{SegVol}: universal and interactive volumetric medical image segmentation},
  journal   = {Advances in Neural Information Processing Systems 37 (NeurIPS 2024)},
  year      = {2024}
}

@article{he2025vista3d,
  author    = {He, Yufan and Guo, Pengfei and Tang, Yucheng and Myronenko, Andriy and Nath, Vishwesh and Xu, Ziyue and others},
  title     = {{VISTA3D}: a unified segmentation foundation model for {3D} medical imaging},
  journal   = {Proceedings of the IEEE/CVF Conference on Computer Vision and Pattern Recognition (CVPR)},
  year      = {2025}
}
